\documentclass[10pt]{article}
\ifdefined\tmlranonymous
  \usepackage{tmlr}
\else
  \usepackage[preprint]{tmlr}
\fi
\usepackage[T1]{fontenc}
\usepackage[utf8]{inputenc}
\usepackage{mathtools,amssymb,amsthm,etoolbox}
\providecommand\given{\MidSymbol[\vert]}

\newcommand\MidSymbol[1][]{%
\nonscript\:#1
\allowbreak
\nonscript\:
\mathopen{}}

\DeclareMathOperator{\opVar}{\mathrm{Var}}

\DeclarePairedDelimiterXPP{\Var}[2]{\opVar_{#1}}{[}{]}{}{%
    \renewcommand\given{\MidSymbol[\delimsize\vert]}
    \ifblank{#2}{\:\cdot\:}{#2}
}

\DeclarePairedDelimiterXPP{\implicitVar}[1]{\opVar}{[}{]}{}{%
    \renewcommand\given{\MidSymbol[\delimsize\vert]}
    \ifblank{#1}{\:\cdot\:}{#1}
}

\DeclareMathOperator{\opExpectation}{\mathbb{E}}

\DeclarePairedDelimiterXPP{\implicitE}[1]{\opExpectation}{[}{]}{}{%
    \renewcommand\given{\MidSymbol[\delimsize\vert]}
    \ifblank{#1}{\:\cdot\:}{#1}
}

\DeclarePairedDelimiterXPP{\E}[2]{\opExpectation_{#1}}{[}{]}{}{%
    \renewcommand\given{\MidSymbol[\delimsize\vert]}
    \ifblank{#2}{\:\cdot\:}{#2}
}

\DeclareMathOperator{\opCovariance}{\mathrm{Cov}}

\DeclarePairedDelimiterXPP{\implicitCov}[1]{\opCovariance}{[}{]}{}{%
    \renewcommand\given{\MidSymbol[\delimsize\vert]}
    \ifblank{#1}{\:\cdot\:}{#1}
}

\DeclarePairedDelimiterXPP{\Cov}[2]{\opCovariance_{#1}}{[}{]}{}{%
    \renewcommand\given{\MidSymbol[\delimsize\vert]}
    \ifblank{#2}{\:\cdot\:}{#2}
}

\DeclarePairedDelimiterXPP{\emCov}[2]{\widehat{\opCovariance}_{#1}}{[}{]}{}{%
    \renewcommand\given{\MidSymbol[\delimsize\vert]}
    \ifblank{#2}{\:\cdot\:}{#2}
}

\DeclarePairedDelimiterXPP{\indicator}[1]{\mathbb{1}}{\{}{\}}{}{%
    \ifblank{#1}{\:\cdot\:}{#1}
}

\DeclareMathOperator{\opInformationContent}{H}
\DeclarePairedDelimiterXPP{\ICof}[1]{\opInformationContent}{(}{)}{}{%
    \ifblank{#1}{\:\cdot\:}{#1}
}

\DeclareMathOperator{\opEntropy}{H}
\DeclarePairedDelimiterXPP{\Hof}[1]{\opEntropy}{[}{]}{}{%
    \renewcommand\given{\MidSymbol[\delimsize\vert]}
    \ifblank{#1}{\:\cdot\:}{#1}
}
\DeclarePairedDelimiterXPP{\xHof}[1]{\opEntropy}{(}{)}{}{%
    \ifblank{#1}{\:\cdot\:}{#1}
}

\DeclareMathOperator{\opMI}{I}
\DeclarePairedDelimiterXPP{\MIof}[1]{\opMI}{[}{]}{}{%
    \renewcommand\given{\MidSymbol[\delimsize\vert]}
    \ifblank{#1}{\:\cdot\:}{#1}
}

\DeclareMathOperator{\opTC}{TC}
\DeclarePairedDelimiterXPP{\TCof}[1]{\opTC}{[}{]}{}{%
    \renewcommand\given{\MidSymbol[\delimsize\vert]}
    \ifblank{#1}{\:\cdot\:}{#1}
}

\DeclarePairedDelimiterXPP{\CrossEntropy}[2]{\opEntropy}{(}{)}{}{%
    \ifblank{#1#2}{\:\cdot\: \MidSymbol[\delimsize\Vert] \:\cdot\:}{#1 \MidSymbol[\delimsize\Vert] #2}
}

\DeclareMathOperator{\opKale}{D_\mathrm{KL}}
\DeclarePairedDelimiterXPP{\Kale}[2]{\opKale}{(}{)}{}{%
    \ifblank{#1#2}{\:\cdot\: \MidSymbol[\delimsize\Vert] \:\cdot\:}{#1 \MidSymbol[\delimsize\Vert] #2}
}

\DeclareMathOperator{\opp}{p}
\DeclarePairedDelimiterXPP{\pof}[1]{\opp}{(}{)}{}{%
    \renewcommand\given{\MidSymbol[\delimsize\vert]}
    \ifblank{#1}{\:\cdot\:}{#1}
}

\DeclarePairedDelimiterXPP{\hpof}[1]{\hat{\opp}}{(}{)}{}{%
    \renewcommand\given{\MidSymbol[\delimsize\vert]}
    \ifblank{#1}{\:\cdot\:}{#1}
}

\DeclarePairedDelimiterXPP{\fpcof}[2]{\opp{#1}}{(}{)}{}{%
    \renewcommand\given{\MidSymbol[\delimsize\vert]}
    \ifblank{#2}{\:\cdot\:}{#2}
}

\DeclarePairedDelimiterXPP{\pcof}[2]{\opp_{#1}}{(}{)}{}{%
    \renewcommand\given{\MidSymbol[\delimsize\vert]}
    \ifblank{#2}{\:\cdot\:}{#2}
}

\DeclareMathOperator{\opP}{\mathbb{P}}
\DeclarePairedDelimiterXPP{\pfor}[1]{\opP}{\lbrack}{\rbrack}{}{%
    \renewcommand\given{\MidSymbol[\delimsize\vert]}
    \ifblank{#1}{\:\cdot\:}{#1}
}

\DeclarePairedDelimiterXPP{\pcfor}[2]{\opp_{#1}}{\lbrack}{\rbrack}{}{%
    \renewcommand\given{\MidSymbol[\delimsize\vert]}
    \ifblank{#2}{\:\cdot\:}{#2}
}

\DeclarePairedDelimiterXPP{\hpcof}[2]{\hat{\opp}_{#1}}{(}{)}{}{%
    \renewcommand\given{\MidSymbol[\delimsize\vert]}
    \ifblank{#2}{\:\cdot\:}{#2}
}

\DeclareMathOperator{\opq}{q}
\DeclarePairedDelimiterXPP{\qof}[1]{\opq}{(}{)}{}{%
    \renewcommand\given{\MidSymbol[\delimsize\vert]}
    \ifblank{#1}{\:\cdot\:}{#1}
}

\DeclarePairedDelimiterXPP{\qcof}[2]{\opq_{#1}}{(}{)}{}{%
    \renewcommand\given{\MidSymbol[\delimsize\vert]}
    \ifblank{#2}{\:\cdot\:}{#2}
}

\DeclarePairedDelimiterXPP{\qcpof}[2]{\opq'_{#1}}{(}{)}{}{%
    \renewcommand\given{\MidSymbol[\delimsize\vert]}
    \ifblank{#2}{\:\cdot\:}{#2}
}

\DeclarePairedDelimiterXPP{\varHof}[2]{\opEntropy_{\ifblank{#1}{\:\cdot\:}{#1}}}{[}{]}{}{%
    \renewcommand\given{\MidSymbol[\delimsize\vert]}
    \ifblank{#2}{\:\cdot\:}{#2}
}

\DeclarePairedDelimiterXPP{\xvarHof}[2]{\opEntropy_{\ifblank{#1}{\:\cdot\:}{#1}}}{(}{)}{}{%
    \renewcommand\given{\MidSymbol[\delimsize\vert]}
    \ifblank{#2}{\:\cdot\:}{#2}
}

\DeclarePairedDelimiterXPP{\varMIof}[2]{\opMI_{\ifblank{#1}{\:\cdot\:}{#1}}}{[}{]}{}{%
    \renewcommand\given{\MidSymbol[\delimsize\vert]}
    \ifblank{#2}{\:\cdot\:}{#2}
}

\DeclareMathOperator{\opmus}{\mu^*}
\DeclarePairedDelimiterXPP{\IMof}[1]{\opmus}{[}{]}{}{%
    \renewcommand\given{\MidSymbol[\delimsize\vert]}
    \ifblank{#1}{\:\cdot\:}{#1}
}

\DeclarePairedDelimiterXPP{\aICof}[1]{\hat \opInformationContent}{(}{)}{}{%
    \ifblank{#1}{\:\cdot\:}{#1}
}

\DeclarePairedDelimiterXPP{\aHof}[1]{\hat \opEntropy}{[}{]}{}{%
    \renewcommand\given{\MidSymbol[\delimsize\vert]}
    \ifblank{#1}{\:\cdot\:}{#1}
}
\DeclarePairedDelimiterXPP{\axHof}[1]{\hat \opEntropy}{(}{)}{}{%
    \ifblank{#1}{\:\cdot\:}{#1}
}

\DeclarePairedDelimiterXPP{\aMIof}[1]{\hat \opMI}{[}{]}{}{%
    \renewcommand\given{\MidSymbol[\delimsize\vert]}
    \ifblank{#1}{\:\cdot\:}{#1}
}

\DeclarePairedDelimiterXPP{\aCrossEntropy}[2]{\hat \opEntropy}{(}{)}{}{%
    \ifblank{#1#2}{\:\cdot\: \MidSymbol[\delimsize\Vert] \:\cdot\:}{#1 \MidSymbol[\delimsize\Vert] #2}
}

\DeclarePairedDelimiterXPP{\aKale}[2]{\hat \opKale}{(}{)}{}{%
    \ifblank{#1#2}{\:\cdot\: \MidSymbol[\delimsize\Vert] \:\cdot\:}{#1 \MidSymbol[\delimsize\Vert] #2}
}

\DeclarePairedDelimiterXPP{\HofHessian}[1]{\opEntropy''}{[}{]}{}{%
    \renewcommand\given{\MidSymbol[\delimsize\vert]}
    \ifblank{#1}{\:\cdot\:}{#1}
}

\DeclarePairedDelimiterXPP{\specialHofHessian}[2]{\opEntropy''#1}{[}{]}{}{%
    \renewcommand\given{\MidSymbol[\delimsize\vert]}
    \ifblank{#2}{\:\cdot\:}{#2}
}

\DeclarePairedDelimiterXPP{\HofJacobian}[1]{\opEntropy'}{[}{]}{}{%
    \renewcommand\given{\MidSymbol[\delimsize\vert]}
    \ifblank{#1}{\:\cdot\:}{#1}
}

\DeclarePairedDelimiterXPP{\specialHofJacobian}[2]{\opEntropy'#1}{[}{]}{}{%
    \renewcommand\given{\MidSymbol[\delimsize\vert]}
    \ifblank{#2}{\:\cdot\:}{#2}
}

\usepackage{graphicx,booktabs,tabularx,multirow}
\usepackage{microtype}
\usepackage{hyperref}
\usepackage[capitalise,noabbrev,nameinlink]{cleveref}

\newcommand{\sectioncrefformat}[1]{%
  \crefformat{#1}{##2\S##1##3}\Crefformat{#1}{##2\S##1##3}%
  \crefrangeformat{#1}{##3\S\S##1##4--##5##2##6}\Crefrangeformat{#1}{##3\S\S##1##4--##5##2##6}%
  \crefmultiformat{#1}{##2\S\S##1##3}{ and~##2##1##3}{, ##2##1##3}{ and~##2##1##3}%
  \Crefmultiformat{#1}{##2\S\S##1##3}{ and~##2##1##3}{, ##2##1##3}{ and~##2##1##3}}
\sectioncrefformat{section}\sectioncrefformat{subsection}\sectioncrefformat{subsubsection}
\sectioncrefformat{appendix}\sectioncrefformat{subappendix}\sectioncrefformat{subsubappendix}
\usepackage{url}
\usepackage{placeins}
\AtBeginEnvironment{figure}{\setlength{\abovecaptionskip}{4pt}}
\ifdefined\tmlranonymous
  \hypersetup{colorlinks=true,linkcolor=blue,citecolor=blue,urlcolor=blue,
    pdftitle={Self-Consistent Mixture Marginals for Lookahead Active Learning and Experimental Design},
    pdfauthor={},pdfsubject={Anonymous TMLR submission draft},pdfkeywords={}}
\else
  \hypersetup{colorlinks=true,linkcolor=blue,citecolor=blue,urlcolor=blue,
    pdftitle={Self-Consistent Mixture Marginals for Lookahead Active Learning and Experimental Design},
    pdfauthor={Andreas Kirsch},pdfsubject={Preprint},pdfkeywords={}}
\fi
\graphicspath{{figures/}}
\newcommand{\qbar}{\bar q}
\newcommand{\mi}{\mathrm{mix}}
\newcommand{\nv}{\mathrm{naive}}
\newcommand{\ci}[1]{\nobreak\kern0.08em\ensuremath{{\scriptstyle\pm\mkern1mu#1}}}
\newtheorem{proposition}{Proposition}

\title{Self-Consistent Mixture Marginals for Lookahead\\Active Learning and Experimental Design}
\ifdefined\tmlranonymous
  \author{Anonymous authors}
\else
  \author{\name Andreas Kirsch \email blackhc@gmail.com}
\fi
\begin{document}
\maketitle
\ifdefined\tmlranonymous\else\lhead{}\fi
\begingroup
\renewcommand\thefootnote{}%
\begin{NoHyper}%
\footnotetext{LLM disclosure: Large language models were used as assistive tools for writing experimental code, experimental analysis, and drafting and editing text; \ifdefined\tmlranonymous the authors directed the research and take \else the author directed the research and takes \fi full responsibility for all claims, code, and results.}%
\end{NoHyper}%
\endgroup

\begin{abstract}
When reweighting a fixed approximate posterior cannot capture how training will update a model, lookahead active learning methods simulate explicit hypothetical refits.
Like nested Monte Carlo (NMC) estimators in Bayesian experimental design, these methods score conditional distributions against a reference marginal.
Under exact Bayesian inference, lookahead conditionals average to the pre-update predictive, making it natural to plug in the current model, while NMC commonly estimates the marginal with a separate inner bank of samples.
However, when approximate refits break this identity, a separate reference introduces nonnegative marginal drift in expected-KL objectives and a signed offset in entropy-difference objectives that breaks equivalence with expected KL; under finite budgets, an independent marginal bank also splits available posterior draws.
We analyze when candidate-varying drift reverses acquisition rankings and evaluate self-consistent mixture scoring, which forms the marginal by averaging the scored conditionals at no extra refit cost.
In multi-round targeted image active learning, gene screening, and sequential Bayesian experimental design, this simple change prevents severe entropy-difference failures, recovers the benefit of lookahead refits when drift misaligns with target information, and improves sample efficiency through draw reuse and self-inclusion when budgets are tight.
Although self-consistency does not guarantee exact posteriors or universal gains, scoring lookahead conditionals against their own mixture is a straightforward, sound default.
\end{abstract}

\section{Introduction}
\label{sec:intro}

Standard active-learning acquisitions avoid nested model updating by evaluating information gain directly under a fixed approximate posterior rather than retraining: single-point BALD rewrites parameter information gain in label space using mutual-information symmetry, while multi-point and predictive acquisitions such as BatchBALD and EPIG condition via \emph{implicit updating} (likelihood-based reweighting).
Because every conditional is derived from the same posterior approximation, the tower property holds by construction, but implicit updating cannot capture how gradient training changes a model's predictions.
When practitioners instead simulate \emph{explicit} updates by fine-tuning or retraining \emph{lookahead refits} (\emph{fantasy} models) on imagined labels, or when nested Monte Carlo (NMC) estimates expected information gain in experimental design, each conditional distribution must be scored against a reference \emph{marginal}.

\begin{figure}[!t]
\centering
\includegraphics[width=.86\linewidth]{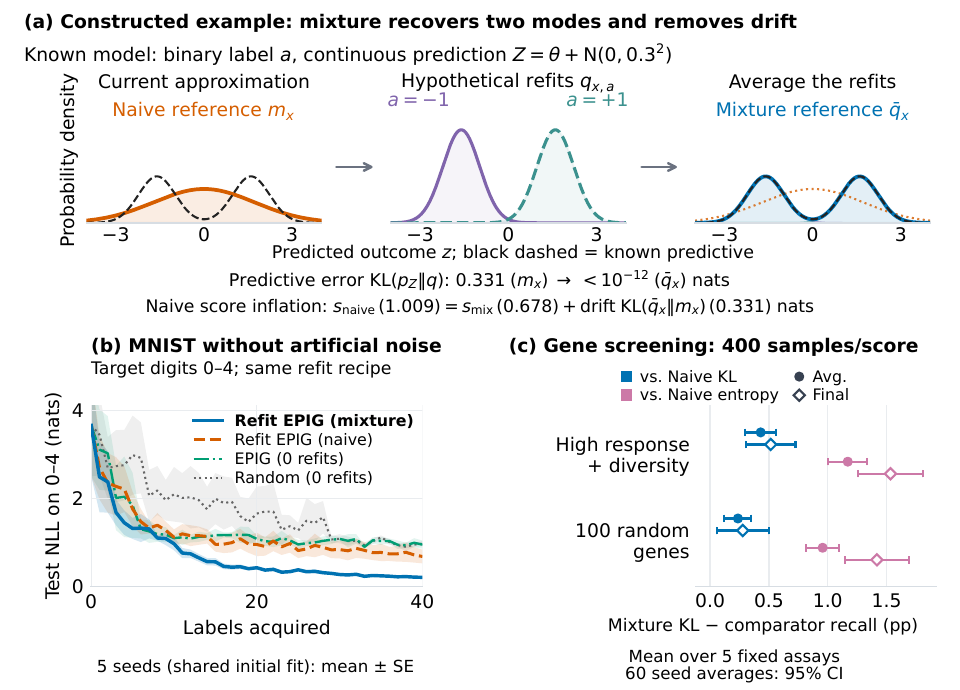}
\caption{\textbf{Scoring hypothetical conditionals against their own mixture removes marginal drift, recovers lookahead refit gains on MNIST, and raises gene-screening recall over naive KL and naive entropy.}
\textbf{(a)} \emph{Constructed bimodal model (no active learning)}: Gaussian conditionals $q_{x,a}$ average to a mixture $\qbar_x$ (blue) that recovers the known bimodal predictive $p_Z$ (dashed) missed by the current Gaussian fit $m_x$ (orange), removing 0.331 nats of $\Kale{\qbar_x}{m_x}$ drift (\cref{app:fitted-toy}).
\textbf{(b)} \emph{Target-side lookahead EPIG on custom MNIST without artificial noise}: test negative log-likelihood (NLL, nats, lower is better) on held-out digits 0--4 from one shared initial fit per seed (eight initial labels; pool of 1,000 digits 0--4 and 1,000 digits 5--9; mean $\pm1$ SE, five seeds).
Refit EPIG (mixture) and Refit EPIG (naive) use the same refit recipe, differing only in the marginal.
\textbf{(c)} \emph{Gene-screening top-1\% hit-recall gain (pp, positive favors mixture KL) at 400 samples/score}: mixture KL ($20\times20$ reused) minus naive KL (blue) or naive entropy (magenta), both $19\times20+20$ current samples, over 32--800 genes (circles) and at 800 (diamonds; paired 95\% $t$ CIs, 60 seed blocks, five fixed assays).}
\label{fig:overview}
\end{figure}

Because the pre-update model is already in memory and coincides with the marginal under exact Bayes by the tower property, plugging it into the textbook KL or entropy formula appears exact and free, while standard NMC estimates the intractable marginal with an independent inner sample bank.
Under approximate updates, however, the tower property breaks: a restricted current fit can miss posterior modes recovered by conditional refits (\cref{fig:overview}a), and gradient steps can shift predictions regardless of the imagined label (\cref{app:toy}).
In NMC, an independent inner bank instead introduces finite-sample mismatch and splits the draw budget.
Scoring conditionals against a separate reference (\emph{naive} scoring) can negate the benefit of lookahead refits or reduce sample efficiency, whereas scoring them against their own weighted average (\emph{mixture} scoring) restores estimator self-consistency at zero extra refit cost (\cref{fig:overview}b,c).

Supplying a separate reference marginal is widespread across acquisition families: Bayesian-optimization (BO) entropy search \citep{hernandezlobato2014,wang2017mes,moss2021gibbon}, lookahead expected error reduction (EER) \citep{roy2001,guo2007,mohamadi2022}, and genomic BAX \citep{lyle2023} evaluate current-marginal entropy reduction, while Laplace experimental design \citep{wu2023laplace,chowdhary2024roed}, VIME \citep{houthooft2016vime}, and independent-inner NMC \citep{rainforth2018,rainforth2024modern} use separate-reference KL, alongside domain-specific mixture estimators \citep{nguyen2022rmes,choudhury2026bedllm}.%
\footnote{Concurrent, independent work by \citet{reason2026coherence} derives \eqref{eq:identity} and \eqref{eq:entropy-offset} for candidate-side EPIG; we detail how our exact reversal analysis, multi-round large-pool refit loops, and fixed-budget allocation study complement theirs in \cref{sec:related}.}
Building on \citet{rainforth2018} and \citet{nielsen2021}, we analyze three mechanisms in fixed-conditionals and fixed-budget comparisons (\cref{app:estimator-map}):

\begin{enumerate}
 \item \textbf{Ranking reversals under expected-KL drift (\crefrange{sec:theory}{sec:estimators}, \cref{sec:image-results}).}
 From $s_{\nv}(x)=s_{\mi}(x)+\Delta_{\mathrm{KL}}(x)$ \citep{nielsen2021}, we derive the exact pairwise reversal condition in terms of $\Delta_{\mathrm{KL}}(x)=\Kale{\qbar_x}{m_x}$ (\cref{prop:ranking}).
 Using target-side refits (refitting on targets rather than candidates) to score full pools of 2,000--49,980 image candidates, we show that distractor drift degrades $s_{\nv}$ on MNIST (\cref{fig:overview}b) and scratch-refit CIFAR-10, while target-aligned warm-start drift stays benign.
 \item \textbf{Cost of target-side current-marginal entropy reduction (\cref{sec:entropy}, \crefrange{sec:image-results}{sec:genedisco-results}).}
 Substituting $m_x$ into $\xHof{m_x}-\sum_a w_x(a)\xHof{q_{x,a}}$ introduces the signed offset $\xHof{m_x}-\xHof{\qbar_x}$, breaking equivalence with expected KL.
 Even with exact class sums on CIFAR-10 or converged quadrature on 60-seed GeneDisco, this substantially degrades acquisition (\cref{fig:overview}c; \cref{tab:headline}).
 \item \textbf{Sample reuse, self-inclusion, and coherence boundaries (\crefrange{sec:genedisco-results}{sec:discussion}).}
 At fixed sample or posterior-draw budgets in GeneDisco and Bayesian experimental design, reusing conditional draws improves sample efficiency across several settings via larger banks and self-inclusion, alongside task-specific unresolved and adverse exceptions.
 Auxiliary diagnostics separate ranking distortion from value bias and global posterior accuracy.
\end{enumerate}

\section{Background}
\label{sec:background}

Let $\mathcal D$ be the labeled data, $x$ a candidate input, and $Y$ its unknown label.
Square brackets denote information quantities of random variables and parentheses probabilities and distribution functionals, following the notation of \citet{kirsch2023thesis}.
A posterior over model parameters $\Theta$ induces
\begin{equation}
 \pof{y\given x,\mathcal D}
 =\int \pof{y\given x,\theta}\,\pof{\theta\given\mathcal D}\,d\theta.
 \label{eq:predictive-background}
\end{equation}
Conditioning on a realized label $y$ gives a lookahead posterior $\pof{\theta\given\mathcal D\cup\{(x,y)\}}$ and lookahead predictions.
A \emph{lookahead refit} (\emph{fantasy} model) approximates this update by fine-tuning or retraining; unlike exact Bayes, its label-weighted average need not equal the pre-update predictive (breaking the tower property).
Under one coherent joint,
\begin{align}
 \MIof{Z;Y\given s}
 &=\Hof{Z\given s}-\E{\pof{y\given s}}{\Hof{Z\given y,s}}
 =\E{\pof{y\given s}}{\Kale{\pof{Z\given y,s}}{\pof{Z\given s}}},
 \label{eq:mi-background}
\end{align}
where $s$ collects fixed conditioning information and both forms rely on $\pof{z\given s}=\E{\pof{y\given s}}{\pof{z\given y,s}}$.
Information uses natural logarithms (nats); for distributions $r$ and $t$, $\xHof{r}$ is entropy, $\CrossEntropy{r}{t}=\E{z\sim r}{-\log t(z)}$ cross-entropy, and $\Kale{r}{t}=\CrossEntropy{r}{t}-\xHof{r}$.

BALD selects labels informative about the parameters \citep{houlsby2011}; expected predictive information gain (EPIG) targets predictions at inputs drawn from a specified $p_*(x_*)$ \citep{bickfordsmith2023}:
\begin{equation}
 a_{\mathrm{BALD}}(x)=\MIof{Y;\Theta\given x,\mathcal D},\qquad
 a_{\mathrm{EPIG}}(x)=\E{x_*\sim p_*}{\MIof{Y_*;Y\given x,x_*,\mathcal D}}.
 \label{eq:epig-background}
\end{equation}
Label dependence comes from averaging the \emph{same} parameter value: $\pof{y,y_*\given x,x_*,\mathcal D} =\int \pof{y\given x,\theta}\pof{y_*\given x_*,\theta} \pof{\theta\given\mathcal D}\,d\theta$.
Evaluating categorical BALD or EPIG on a fixed discrete posterior, whether equally weighted (MC dropout, deep ensembles) or importance-weighted (self-normalized importance sampling, SNIS), uses non-nested (Rao--Blackwellized) Monte Carlo without nested model updating \citep{rainforth2018,kirsch2019,bickfordsmith2023,rainforth2024modern}.
Single-point BALD relies on the symmetry $\MIof{Y;\Theta}=\MIof{\Theta;Y}$, whereas predictive acquisitions such as EPIG condition on hypothetical labels via \emph{implicit updating} through likelihood-based reweighting \citep{ryan2016,fong2021,kirsch2022online}; in both cases the tower property holds by construction within the fixed posterior (labeled \emph{EPIG (no refits)} in figures and tables).
\emph{Explicit updating} \citep{roy2001,guo2007,mohamadi2022} instead refits on augmented datasets and need not recover the current predictive; for EPIG, refits can be \emph{candidate-side} (refitting on each candidate label $(x,y)$ and evaluating at targets $x_*$) or, by mutual-information symmetry, \emph{target-side} (refitting on hypothetical labels at sampled targets $x_*$ and evaluating across all candidates $x$).

\begin{table}[!t]
\centering
\small
\setlength{\tabcolsep}{4pt}
\caption{\textbf{Mixture scoring improves budget-averaged performance in six of eight expected-KL comparisons and in all four entropy-reduction comparisons, while CIFAR warm-start accuracy and random-gene cluster coverage remain unresolved.}
``Avg.'' is normalized trapezoidal area over each block's additional-label range; ``Final'' is the endpoint.
Positive values favor mixture (NLL reduction in nats; accuracy, recall, or 20-cluster coverage gain in pp).
Upper blocks compare mixture KL against naive KL: image rows hold the refit recipe fixed and change only the marginal (five MNIST seeds, where artificial noise adds 240 randomly labeled noise training copies; ten warm-start or 70 scratch CIFAR seeds); gene rows fix 400 sampled predictions per score as in \cref{fig:overview}c (60 seed blocks, five fixed assays).
Bottom block compares mixture KL against naive entropy $s_{\nv}^H$ on CIFAR accuracy (ten seeds) and gene recall (60 blocks).
Brackets are paired, unadjusted 95\% $t$ intervals; bold marks intervals excluding zero and, in those rows, the better arm (final levels: \cref{tab:reference-context,tab:mnist-pairing-levels,tab:gene-matched-levels}).}
\label{tab:headline}
\begin{tabular}{lrrrr}
\toprule
Task / refit & Avg. naive & Avg. mixture & Avg. benefit [95\% CI] & Final benefit [95\% CI] \\
\midrule
\multicolumn{5}{l}{\textit{MNIST digits 0--4: test NLL (nats) $\downarrow$, 0--40 labels}} \\
Without artificial noise & 1.164 & \textbf{0.699} & $\boldsymbol{+0.465\,[+0.055, +0.874]}$ & $\boldsymbol{+0.473\,[+0.034, +0.912]}$ \\
With artificial noise & 0.810 & \textbf{0.424} & $\boldsymbol{+0.386\,[+0.142, +0.630]}$ & $\boldsymbol{+0.322\,[+0.175, +0.470]}$ \\
\addlinespace[3pt]
\multicolumn{5}{l}{\textit{CIFAR-10 cats, deer, dogs: accuracy (\%) $\uparrow$, 0--80 labels}} \\
Warm-start refits & 67.90 & 67.70 & $-0.20\,[-1.98, +1.58]$ & $-0.44\,[-1.59, +0.71]$ \\
Scratch refits & 65.82 & \textbf{67.95} & $\boldsymbol{+2.13\,[+1.19, +3.08]}$ & $\boldsymbol{+3.77\,[+2.82, +4.71]}$ \\
\addlinespace[3pt]
\multicolumn{5}{l}{\textit{Gene screening: hit recall, then cluster coverage (\%) $\uparrow$, 32--800 genes}} \\
High response + diversity & 4.57 & \textbf{5.00} & $\boldsymbol{+0.43\,[+0.30, +0.56]}$ & $\boldsymbol{+0.51\,[+0.30, +0.73]}$ \\
\quad cluster coverage & 28.47 & \textbf{30.35} & $\boldsymbol{+1.88\,[+1.12, +2.63]}$ & $\boldsymbol{+1.40\,[+0.45, +2.35]}$ \\
100 random genes & 4.72 & \textbf{4.95} & $\boldsymbol{+0.24\,[+0.12, +0.35]}$ & $\boldsymbol{+0.28\,[+0.06, +0.50]}$ \\
\quad cluster coverage & 29.34 & 29.95 & $+0.61\,[-0.05, +1.27]$ & $-0.52\,[-1.57, +0.53]$ \\
\midrule
\multicolumn{5}{l}{\textit{Score functional: mixture KL vs.\ naive entropy ($s_{\nv}^H$), \% $\uparrow$}} \\
CIFAR-10, warm start & 56.53 & \textbf{67.70} & $\boldsymbol{+11.17\,[+6.40, +15.95]}$ & $\boldsymbol{+14.45\,[+8.94, +19.97]}$ \\
CIFAR-10, scratch & 58.54 & \textbf{67.76} & $\boldsymbol{+9.22\,[+6.07, +12.36]}$ & $\boldsymbol{+12.88\,[+10.13, +15.64]}$ \\
High response + diversity & 3.83 & \textbf{5.00} & $\boldsymbol{+1.17\,[+1.00, +1.34]}$ & $\boldsymbol{+1.53\,[+1.26, +1.81]}$ \\
100 random genes & 4.00 & \textbf{4.95} & $\boldsymbol{+0.96\,[+0.81, +1.10]}$ & $\boldsymbol{+1.42\,[+1.15, +1.69]}$ \\
\bottomrule
\end{tabular}

\end{table}

\section{Marginal choice in lookahead scoring}
\label{sec:theory}

\subsection{Mixture and separate-reference scores}

For a candidate or design $x$, let $a$ index a hypothetical outcome or component, $w_x(a)$ be normalized nonnegative weights, and $q_{x,a}(z)$ be normalized distributions for a quantity $Z$ (for instance, $a$ a hypothetical label and $Z$ a target prediction in EPIG, or $a$ a parameter draw and $Z$ a simulated observation in experimental design).
Define
\begin{align}
 \qbar_x(z)&=\sum_a w_x(a)q_{x,a}(z), \label{eq:mixture}\\
 s_{\mi}(x)&=\sum_a w_x(a)\Kale{q_{x,a}}{\qbar_x}, &
 s_{\nv}(x)&=\sum_a w_x(a)\Kale{q_{x,a}}{m_x}. \label{eq:scores}
\end{align}
The reference $m_x$ may be a pre-update predictive, a cached approximation, or a second sample bank; ``separately supplied'' need not mean statistically independent.
Assuming finite divergences and omitting zero-weight terms, we call $s_{\mi}$ the \emph{mixture} (self-consistent) score and $s_{\nv}$ the \emph{naive} (separate-reference) score (or \emph{current-marginal KL} when $m_x$ is the pre-update predictive), matching our figure labels.
The \emph{conditioner} produces $q_{x,a}$ (by reweighting, fine-tuning or retraining); the \emph{marginal convention} chooses how to score them.
Two regimes arise.
Under approximate refits, $\qbar_x$ and $m_x$ can disagree structurally, so drawing more samples from $m_x$ refines $m_x$ without making it equal $\qbar_x$.
Under Monte Carlo estimators of a fixed posterior, both target the same predictive, so discrepancies reflect finite-sample mismatch and bank allocation.
In either regime, mixture scoring enforces self-consistency on $Q_x(a,z)=w_x(a)q_{x,a}(z)$ without making $q_{x,a}$ exact Bayesian conditionals or forcing $\qbar_x=m_x$.

\subsection{Marginal drift and ranking reversals}

The mixture score measures differences among the hypothetical predictions; comparing them with the current predictive also counts movement of their average, which approximate inference and inaccurate outcome weights can cause.
We call the latter \emph{marginal drift} and measure it as $\Delta_{\mathrm{KL}}$.
For other separately supplied references, the same term measures marginal mismatch rather than temporal movement.

\begin{proposition}[Information-radius decomposition]
\label{prop:identity}
For the distributions in \eqref{eq:scores},
\begin{equation}
 s_{\nv}(x)=s_{\mi}(x)+\Delta_{\mathrm{KL}}(x),\qquad \Delta_{\mathrm{KL}}(x)=\Kale{\qbar_x}{m_x}\geq0.
 \label{eq:identity}
\end{equation}
Moreover $s_{\mi}(x)=\MIof{Z;A}_{Q_x}$ for $Q_x(a,z)=w_x(a)q_{x,a}(z)$.
\end{proposition}
\begin{proof}
Insert $\qbar_x$ into the log ratio in $s_{\nv}(x)$.
The first term is $s_{\mi}(x)$.
The remaining term is $\sum_a w_x(a)\int q_{x,a}(z)\log[\qbar_x(z)/m_x(z)]\,dz =\Kale{\qbar_x}{m_x}$.
The marginals of $Q_x$ are $w_x$ and $\qbar_x$, giving the MI statement; the subscript on $\MIof{Z;A}_{Q_x}$ specifies its joint law.
\end{proof}

This classical identity \citep[Eqs.~56--61; applied concurrently to candidate-side EPIG by \citealp{reason2026coherence}]{nielsen2021} also holds after averaging over a common target-input distribution.
Equivalently, $s_{\nv}$ is a variational upper bound on the MI of $Q_x$ with exact gap $\Delta_{\mathrm{KL}}$ \citep[Eq.~1]{poole2019}; note that this bound applies to the constructed joint $Q_x$ and says nothing directly about the unknown Bayesian MI.
Whether $\qbar_x$ differs from $m_x$ because conditional fits recover modes that $m_x$ missed (\cref{fig:overview}a) or because gradient refits shift predictions independently of the hypothetical label (\cref{app:toy}), $\Delta_{\mathrm{KL}}(x)$ inflates $s_{\nv}(x)$: if all conditionals coincide at $q$, then $s_{\mi}(x)=0$ whereas $s_{\nv}(x)=\Kale{q}{m_x}$ can be strictly positive.
Mixture scoring isolates variation \emph{across} hypothetical outcomes; shared shifts of distinct conditionals need not cancel (\cref{app:proofs}).

\begin{proposition}[Pairwise reversal]
\label{prop:ranking}
If $s_{\mi}(x_i)>s_{\mi}(x_j)$, naive scoring strictly reverses the pair iff
\begin{equation}
 \Delta_{\mathrm{KL}}(x_j)-\Delta_{\mathrm{KL}}(x_i)>s_{\mi}(x_i)-s_{\mi}(x_j).
 \label{eq:flip}
\end{equation}
Equality produces a tie.
In particular, a candidate-independent $\Delta_{\mathrm{KL}}$ preserves every strict ranking regardless of its magnitude.
\end{proposition}
The proof follows by subtracting the two scores (refining the sufficient top-margin condition in concurrent \citealp[Appendix~A.2]{reason2026coherence}).
Consequently the mixture-score loss of the naive choice is at most the range of $\Delta_{\mathrm{KL}}$ over candidates (\cref{app:proofs}, Eq.~\ref{eq:regret}), again measured relative to the constructed score.
Harm therefore depends on how $\Delta_{\mathrm{KL}}$ varies across candidates relative to $s_{\mi}$ gaps.
When drift is larger on uninformative distractors, naive scoring can select distractors even when $\Delta_{\mathrm{KL}}$ and $s_{\mi}$ correlate positively across the pool; when drift aligns closely with target information, rankings are largely preserved.

\subsection{Entropy-difference scoring}
\label{sec:entropy}

Entropy reduction and expected KL are equivalent ways to compute MI from one joint, including an approximate or finite-sample joint; standard BALD and implicit-updating EPIG rely on this equivalence.
For our constructed joint, with finite entropies, $s_{\mi}(x)=\xHof{\qbar_x}-\sum_a w_x(a)\xHof{q_{x,a}}$.
Bayesian-optimization entropy search \citep{hernandezlobato2014,wang2017mes,moss2021gibbon}, lookahead expected error reduction \citep{roy2001,guo2007,mohamadi2022} and DiscoBAX-style gene-screening scores \citep{lyle2023} all use entropy reduction against a separately supplied marginal $m_x$ (often calling the result mutual information, which holds only when $\qbar_x=m_x$; compare \citealp{nguyen2022rmes}):
\begin{equation}
 s_{\nv}^{H}(x)=\xHof{m_x}-\sum_a w_x(a)\xHof{q_{x,a}}=s_{\mi}(x)+\Delta_H(x),\qquad
 \Delta_H(x)=\xHof{m_x}-\xHof{\qbar_x}.
 \label{eq:entropy-offset}
\end{equation}
This differs fundamentally from replacing the reference inside expected KL: expanding $\Kale{q_{x,a}}{m_x}=\CrossEntropy{q_{x,a}}{m_x}-\xHof{q_{x,a}}$ and summing over $a$ yields $s_{\nv}(x)=\CrossEntropy{\qbar_x}{m_x}-\sum_a w_x(a)\xHof{q_{x,a}}$, which replaces $\xHof{\qbar_x}$ by $\CrossEntropy{\qbar_x}{m_x}$ rather than $\xHof{m_x}$.
Unlike $\Kale{q_{x,a}}{m_x}$, $\xHof{m_x}-\xHof{q_{x,a}}$ compares scalar entropies without checking whether predictions actually differ across hypothetical outcomes $a$.
Any candidate where $m_x$ is uncertain and refitting sharpens $q_{x,a}$ identically for every $a$ therefore receives a large positive score despite $s_{\mi}(x)=0$, while candidates where refits broaden uncertainty receive negative offsets ($\Delta_H<0$).
Setting $m_x=\qbar_x$ restores exact equality between entropy reduction and expected KL; the identity breaks only when the reference marginal differs from $\qbar_x$, not because the conditionals are approximate.
Approximating continuous mixture entropies by evaluating $-\log g$ only at the predicted component means rather than integrating over observation noise adds numerical error (as in the released DiscoBAX code), but converged integration removes only that proxy error and still yields $s_{\nv}^{H}$ rather than $s_{\nv}$; our image scores use exact class sums and our gene scores use converged quadrature (\cref{app:gene-integration}).

\section{Implications for acquisition estimators}
\label{sec:estimators}

\textbf{Fixed-posterior BALD and implicit-updating EPIG.}
On a single fixed posterior sample bank, the tower property holds identically ($\Delta_{\mathrm{KL}}=0$); discrepancy arises only when a separate sample bank $B$ supplies the reference marginal $m$ while bank $A$ forms the conditionals.
For BALD, $a$ indexes posterior samples and $q_{x,a}$ is the label predictive at $x$, so a second bank gives a candidate-varying $\Delta_{\mathrm{KL}}(x)$ (and opposite-signed value bias; \cref{fig:value-bias}a).
For candidate-side implicit-updating EPIG ($a=c$ a hypothetical label at $x$, $Z$ the label at target $x_*$), likelihood reweighting of bank $A$ averages back to bank $A$'s pre-update predictive at $x_*$, independent of $x$ (\cref{app:particle-conditioning}); if banks $A,B$ and the target set are shared across candidates, then $\Delta_{\mathrm{KL}}$ is constant across $x$, biasing score values (\cref{fig:value-bias}b) while preserving rankings identically (\cref{prop:ranking}), whereas per-candidate resampling breaks this invariance.
Consistent MC dropout \citep{kirsch2019} couples each sample index across inputs.

\textbf{Explicit refits and target-side evaluation.}
\label{sec:target-side}
By contrast, explicit approximate refits break $\sum_c w_x(c)q_{x,c}=p_0$ structurally without any second sample bank; \cref{prop:identity} applies to their normalized predictions without assuming exact inference.
With pool size $|\mathcal X|$, $C$ classes, and $R$ refit repeats per hypothetical label, conventional candidate-side refits require $|\mathcal X|CR$ refits per round (nearly $5\times 10^5 R$ on CIFAR-10), forcing coarse candidate subsampling on large pools, whereas target-side refits run $TCR$ refits at $T$ sampled targets and score the full pool in forward passes; the two orientations agree for one coherent joint, though independently constructed approximate refits need not.
Orientation also governs how current-marginal entropy reduction (\cref{sec:entropy}) distorts rankings: under candidate-side refits (as in lookahead error reduction and \citealp{reason2026coherence}), $m=p_0(Y_*\mid x_*,\mathcal D)$ is evaluated at fixed targets, so $\xHof{m}$ is constant across candidates and $\Delta_H(x)$ acts solely through $-\xHof{\qbar_x}$; under target-side refits (our CIFAR and gene-screening loops), $m_x=p_0(Y\mid x,\mathcal D)$ is evaluated at candidate $x$, so $\xHof{m_x}$ varies directly with $x$ and pulls $s_{\nv}^H$ toward high-entropy points.
Our image comparisons hold this target-side recipe fixed, average probabilities across refit repeats before scoring, form a separate mixture per target, and average scores across targets (\cref{app:estimator-map}, Eq.~\ref{eq:target-side-score}).
Averaging refit conditionals can also represent multi-input or parameter distributions outside the refits' own family without guaranteeing posterior accuracy (\cref{app:mixture-family}).

\textbf{Nested Monte Carlo for Bayesian design.}
\label{sec:boed-estimator}
With a tractable likelihood and posterior samples $\theta_{1:N}$, nested Monte Carlo avoids forming posterior updates $\pof{\theta\given y,\xi}$ explicitly \citep{rainforth2018,rainforth2024modern} and estimates expected information gain (EIG) at design $\xi$ by
\begin{equation}
 \widehat U(\xi)=\frac1N\sum_{n=1}^N
 \log\frac{\pof{y_n\given\theta_n,\xi}}{\widehat m_n(y_n\mid\xi)},
 \qquad y_n\sim \pof{\cdot\given\theta_n,\xi}.
 \label{eq:nmc}
\end{equation}
Here $a=n$ indexes outer draws $\theta_n$ with $w(n)=1/N$ and $q_n=\pof{\cdot\given\theta_n,\xi}$, so the mixture denominator reuses all $N$ outer samples, as in \citet[Section~2.3 and Appendix~B]{huan2013}.
Naive nested Monte Carlo uses $M$ independent parameter samples; prior contrastive estimation (PCE) includes the generating $\theta_n$ plus $M-1$ independent samples \citep{foster2020}.
Our independent-bank PCE baseline keeps only the generating component from the outer bank; PCE that uses the other outer samples as contrasts is the mixture estimator itself \citep{poole2019}.
After observations have been acquired, ``prior'' refers to the current posterior approximation.
For independent draws from one fixed distribution, independent-inner estimation upper-bounds MI in expectation, whereas self-inclusive mixture and PCE lower-bound it (\citealp[Eqs.~12--13]{poole2019}; \citealp[Theorem~1]{foster2020}); the reused estimate is capped at $\log N$ (\cref{app:boed}).
\section{Experimental setup}
\label{sec:experiments}

The experiments address two distinct regimes.
\emph{Fixed-conditionals} comparisons hold the conditioner recipe, sample count, and weights fixed while changing only the scoring marginal (image tasks, synthetic diagnostics, and a gene-screening control).
\emph{Allocation} comparisons fix total model samples or posterior draws per score and compare reusing them as the marginal against reserving draws for a separate marginal (the primary gene study and Bayesian design).
Full protocols and domain details are in \crefrange{app:protocols}{app:boed}.

\textbf{Targeted image active learning.}
Both learners output ten class probabilities.
Custom MNIST evaluates a dropout CNN by ten-class negative log-likelihood (NLL) on 1,000 held-out digits 0--4 over five seeds and 40 single-label acquisitions; the pool holds 1,000 digits 0--4, 1,000 digits 5--9, and 20 fixed random-pixel images, starting from eight target digits plus 240 randomly labeled noise copies (or eight target digits alone without artificial noise).
CIFAR-10 evaluates accuracy on cats, deer, and dogs with a dropout head on frozen ResNet18 features over ten seeds (70 for scratch-refit mixture and naive), starting from 20 labels and acquiring 80 from 49,980 candidates.
Each round samples unlabeled targets from a disjoint reservoir: target-side refits condition on 20 targets on MNIST (three 300-step warm starts per label) or 50 on CIFAR-10 (four 50-step warm starts or one 600-step scratch fit), whereas no-refit EPIG and candidate-side refits average over 200 targets.
All MNIST arms share one saved initial fit per seed, and paired arms share data, targets, and random streams.
Zero-refit baselines are random, BALD, and no-refit EPIG, plus predictive entropy on CIFAR-10.
To motivate full-pool target-side refitting, CIFAR-10 also includes ``Candidate refits (20)'', conventional mixture-scored candidate-side warm-start EPIG restricted to 20 random candidates per round because refitting all 49,980 candidates is intractable, alongside controls for current-marginal entropy, drift alone, and null-refit KL (continuing training on observed labels without an imagined label; \cref{app:refit-entropy,app:cifar-drift}).

\textbf{Gene screening.}
Five fixed GeneDisco assays \citep{mehrjou2022} use 60 seeds, 32 initial genes and 25 batches of 32, retraining an 808--8--1 MC-dropout MLP each cycle.
Fantasy datasets follow DiscoBAX's noisy expected-maximum rule (``High response + diversity'', following their noise approximation; \cref{app:gene-method}) or condition jointly on 100 random unlabeled genes (``100 random genes'').
Unit-variance Gaussian mixtures over sampled means are integrated by 128-node quadrature (checked at 256; \cref{app:gene-integration}).
Every score uses 400 density samples per candidate: mixture KL reuses $20\times20$ refit samples, naive KL uses $19\times20+20$ or $10\times20+200$ current-model samples, and naive entropy uses $19\times20+20$ with \eqref{eq:entropy-offset}; a 20-refit control with 400 extra current samples isolates the marginal (\cref{app:gene-method,app:gene-control}).
Outcomes are top-1\% hit recall and 20-cluster coverage (\%).

\textbf{Bayesian experimental design (BOED).}
Source location, pharmacokinetics (PK) and susceptible--infected--recovered (SIR) models \citep{foster2019,foster2021,ivanova2021} select eight observations under SNIS, anchored ensembles or Laplace approximations at $B=100$ posterior draws per acquisition ($B=200$ sensitivity check).
Mixture reuses all $B$ draws as outer samples and denominator components; independent-bank naive and PCE split $B$ 50/50 (or 80/20), with PCE adding the generating draw.
We evaluate sequential PCE \citep[sPCE;][]{foster2021} over 80 trajectories per model at budgets 0--8; its expectation lower-bounds total policy information (\cref{app:boed}).

\textbf{Statistical reporting.}
Our primary summary is the normalized trapezoidal average (area under the learning curve) over the shared observed acquisition range.
Ranges exclude initial labels: 0--40 (MNIST), 0--80 (CIFAR), 32--800 (genes, where the initial metric is unrecorded) and 0--8 (design, from zero sPCE); final-budget endpoints are reported alongside averages.
Within-run summaries are computed before forming paired, unadjusted 95\% Student-$t$ intervals over seeds or design trajectories, written $[L,U]$ in tables and $\hat\delta\ci{\Delta}$ for $[\hat\delta-\Delta,\hat\delta+\Delta]$ in text when not already in \cref{tab:headline} or \cref{fig:boed}; rounds are not treated as independent replications.
Gene seeds first average the five fixed assays (without modeling a population of tasks), design intervals condition on the fixed evaluation bank, and ``unresolved'' denotes an interval including zero rather than equivalence.
Sample-size expansions and exploratory controls are noted in \cref{app:additional-protocol-details}.

\textbf{Compute and code.}
All experiments ran on a single workstation with an NVIDIA RTX 4090 GPU and 128\,GB of RAM.
Target-side refit policies use 100,000--300,000 hypothetical training member-steps per acquisition, compared with zero for random, BALD, and no-refit EPIG; member-steps are not FLOPs or wall-clock runtime (\cref{app:reference-context}), and we claim no equal-compute superiority over zero-refit baselines.
Relative to naive scoring, mixture scoring adds no additional refits.
Code, seeds, tests, and compact paper inputs are in the supplement (raw datasets and model caches omitted).
\section{Results}
\label{sec:results}

\subsection{Targeted image active learning}
\label{sec:image-results}

\begin{figure}[!t]
\centering
\includegraphics[width=.94\linewidth]{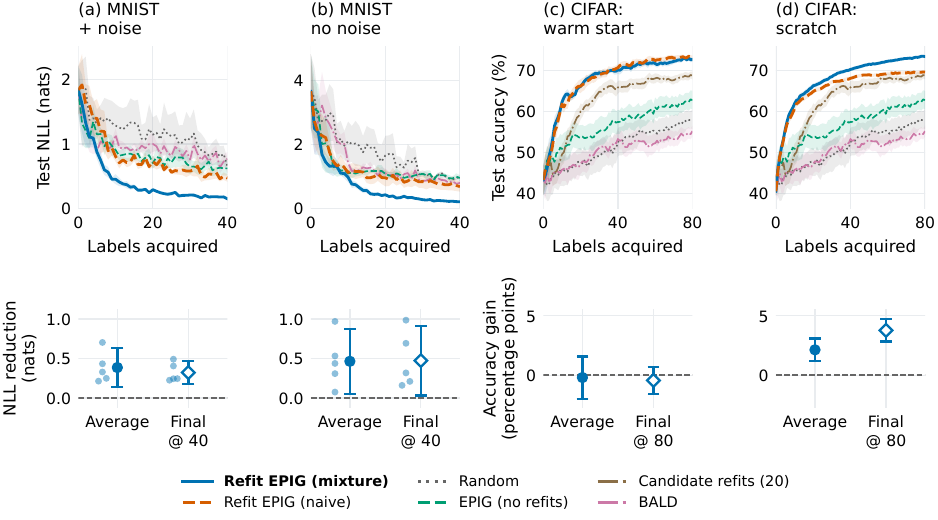}
\caption{\textbf{Mixture scoring lowers MNIST test NLL below all baselines and raises CIFAR-10 accuracy under scratch refits, while warm-start CIFAR KL remains unresolved.}
Top: target-side EPIG on MNIST digits 0--4 (test NLL, nats, $\downarrow$) and CIFAR-10 cats, deer, and dogs (accuracy, \%, $\uparrow$).
\textbf{(a,b)} \emph{MNIST}: with and without artificial-noise pool and training images; \textbf{(c,d)} \emph{CIFAR-10}: warm-start or scratch lookahead refits (\cref{sec:experiments}).
Within each panel, Refit EPIG (mixture) and Refit EPIG (naive) use the same refit recipe and differ \emph{only} in the marginal; on each MNIST task all five arms share one initial fit per seed, and both CIFAR panels share the ten-seed baselines (``Candidate refits (20)'': mixture-scored candidate-side warm-start EPIG on 20 random candidates/round).
Seeds: five (MNIST), ten (CIFAR) or 70 (mixture and naive in d); bands show mean $\pm1$ SE.
Bottom: paired mixture-minus-naive benefits (nats or pp, positive favors mixture) over 0--40 or 0--80 labels (``Average'', circles) and endpoint (``Final'', diamonds) with 95\% $t$ CIs and individual MNIST seeds (\cref{app:mnist-pairing}).}
\label{fig:images}
\end{figure}

Holding the refit recipe fixed and replacing only $m_x$ with $\qbar_x$ lowers mean test NLL over 0--40 MNIST acquisitions by 0.386 nats with artificial noise and 0.465 without, favoring mixture on every NLL and accuracy summary across all five seeds (\cref{tab:headline}; \cref{fig:images}a,b; note that initial training sizes also differ between the two tasks).
Against zero-refit random, BALD and no-refit EPIG, mixture cuts mean NLL by 0.417--1.033 nats across all six comparisons (\cref{tab:mnist-pairing-effects}).
By contrast, naive resolves no mean-NLL gain over any zero-refit baseline, beating BALD only at 40 labels with noise (\cref{tab:mnist-pairing-effects}); the 600 hypothetical refits (180,000 gradient steps) per round therefore improve performance only under mixture scoring (refit and non-refit compute are not matched; \cref{app:mnist-pairing}).

On CIFAR-10, ten-seed warm-start refits reach 67.70\% (mixture) vs.\ 67.90\% (naive) and are unresolved ($-0.20$ mean, $-0.44$ final; \cref{tab:headline}, \cref{fig:images}c).
Under scratch refits (70 seeds), naive degrades to 65.82\% mean accuracy, while mixture retains warm-start accuracy at 67.95\%, a $+2.13$ percentage-point gain (52/70 seeds; $+3.77$ final, 60/70; \cref{tab:headline}) accompanied by NLL reductions of 0.055\ci{0.033} (mean) and 0.086\ci{0.033} nats (final; \cref{tab:refit-entropy-levels}, \cref{fig:refit-entropy-cifar}d).
Subsampled ``Candidate refits (20)'' improves on no-refit EPIG (62.38\% vs.\ 56.56\%) yet trails full-pool target-side mixture by 5.33\ci{2.50} (warm) and 5.38\ci{3.00} points (scratch; \cref{tab:reference-contrasts}), motivating target-side refits for full-pool scoring (subsample size and refit steps both differ).

\begin{figure}[!t]
\centering
\includegraphics[width=.94\linewidth]{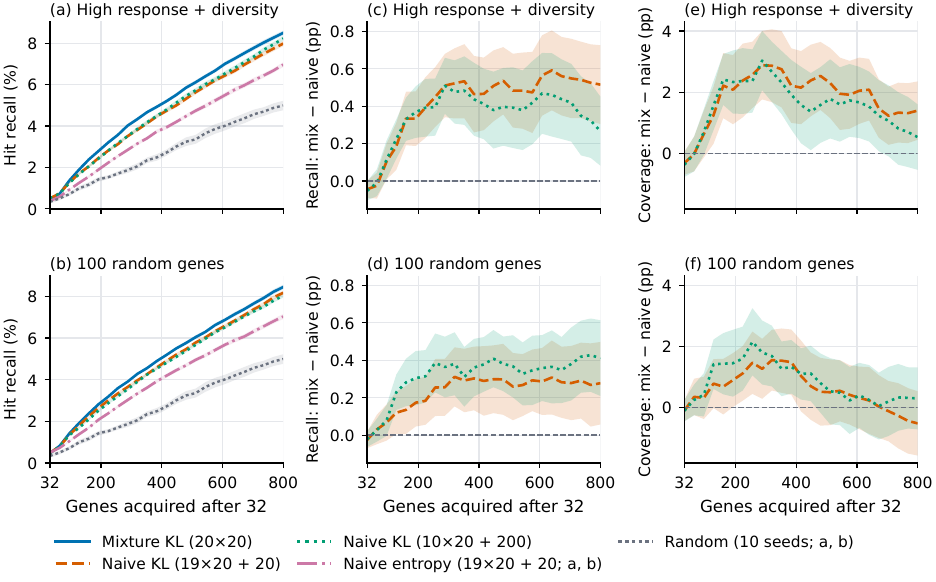}
\caption{\textbf{At 400 sampled predictions per score, mixture KL improves hit recall over both naive-KL splits and outperforms naive entropy under both refit constructions.}
\textbf{(a,b)} \emph{Hit-recall curves}: top-1\% hit recall in percent (higher is better) after 32 initial labels; lines and bands show mean $\pm1$ SE over 60 seeds averaging five fixed assays (dotted gray: random acquisition over ten seed blocks; \cref{app:gene-context}).
Mixture KL reuses 20 refits $\times$ 20 samples as conditionals and marginal; naive arms use $19\times20+20$ or $10\times20+200$, scored by expected KL or entropy reduction.
\textbf{(c--f)} \emph{Paired gains}: mixture KL minus each naive-KL arm (pp, positive favors mixture) for hit recall (c,d) and 20-cluster coverage (e,f), with pointwise paired 95\% $t$ CIs over 60 seed blocks (\cref{app:gene-matched}).}
\label{fig:gene-curves}
\end{figure}

\textbf{Drift alignment on MNIST and CIFAR-10.}
Saved-state diagnostics explain both regimes via \cref{prop:ranking}.
Across the 400 saved clean-MNIST states (200 per policy history; \cref{tab:mnist-drift}), 300-step refits shift predictions 1.5--2$\times$ as much on distractor digits 5--9 (0.15 nats) as on target digits 0--4 (0.07--0.10 nats), and the pool range of $\Delta_{\mathrm{KL}}$ (1.04--1.05 nats) is roughly two orders of magnitude larger than the top-two gap in $s_{\mi}$ (0.005--0.006 nats).
Despite positive global rank correlation with $s_{\mi}$ (0.79--0.82), naive scoring selects the pure drift maximizer in 89--90\% of states and the mixture maximizer in only 1.0--1.5\%, acquiring 20.8 vs.\ 28.8 target digits of 40 (and 40.7 vs.\ 54.9 of 80 on scratch CIFAR-10).
Conversely, 50-step warm starts on frozen ResNet18 features keep updates localized to target-similar inputs: on initial CIFAR-10 states, $\Delta_{\mathrm{KL}}$ correlates $0.93\pm0.02$ with $s_{\mi}$ (five seeds), and acquiring by $\Delta_{\mathrm{KL}}$ alone beats random by 13.06\ci{5.64} points while trailing mixture by 3.36\ci{2.01} (null-refit KL is unresolved at $-0.37$\ci{2.85}; \cref{app:cifar-drift}).

\textbf{Current-marginal entropy reduction on CIFAR-10.}
Under exact ten-class sums, $s_{\nv}^{H}$ (\cref{sec:entropy}) lowers mean CIFAR accuracy relative to mixture by 11.17 percentage points (warm) and 9.22 points (scratch), losing to both KL scores in all ten seeds and ending at 58.15\% and 60.29\%, below no-refit EPIG (62.72\%; \cref{tab:headline,tab:reference-context,tab:refit-entropy-levels}; \cref{app:refit-entropy}).

\subsection{Gene screening}
\label{sec:genedisco-results}

Across the five fixed GeneDisco assays, random acquisition reaches 2.75\% mean top-1\% hit recall over 32--800 acquired genes (4.99\% at 800; \cref{app:gene-context}).
At 400 sampled predictions per score over 60 seed blocks, mixture KL reaches 5.00\% mean recall (8.50\% final) with high-response/diversity refits and 4.95\% (8.45\% final) with 100-random-gene refits (\cref{fig:gene-curves}a,b; \cref{tab:gene-matched-levels}).
This improves mean recall over the 19-refit naive-KL split by 0.43 percentage points (nearly a fifth of the gain over random) and 0.24 points across the two constructions (\cref{tab:headline}; \cref{fig:gene-curves}c,d), and by 0.36\ci{0.13} and 0.32\ci{0.11} points over the 10-refit split; all four 800-gene endpoints also favor mixture (\cref{tab:gene-matched-effects}).
Cluster-coverage gains peak near 300 genes and resolve in four of eight naive-KL contrasts, all favoring mixture (\cref{fig:gene-curves}e,f; \cref{tab:headline}; random-gene 19-refit coverage is unresolved).
Per assay, mean recall vs.\ 19-refit naive rises on IFN-$\gamma$, IL-2, and tau, is unresolved on NK killing, and reverses on SARS-CoV-2 by 0.22\ci{0.20} and 0.26\ci{0.20} points, the sole assay favoring naive (\cref{app:gene-matched}).

\begin{figure}[!t]
\centering
\includegraphics[width=.82\linewidth]{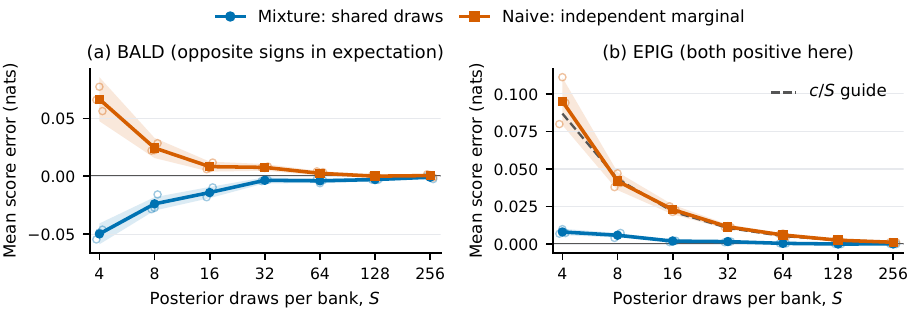}
\caption{\textbf{Mixture scoring cuts EPIG value error tenfold while leaving candidate rankings identical in the shared-bank posterior-draw control.}
Signed score error in nats vs.\ a 200,000-draw reference across 45 candidates per problem (zero is exact).
\textbf{(a)} \emph{BALD} and \textbf{(b)} \emph{EPIG}: mixture on one $S$-draw bank vs.\ naive with an extra independent $S$-draw marginal (unequal budgets), over three problems $\times$ 20 replicates at $S=4,\ldots,256$ (bands: 95\% MC intervals; faint points: problem means; dashed $c/S$ guide anchored at $S=4$).
Constant $\Delta_{\mathrm{KL}}$ preserves all 420 EPIG rankings.}
\label{fig:value-bias}
\end{figure}

\textbf{Naive entropy and fixed-refit controls.}
With the same $19\times20+20$ samples, naive entropy drops to 3.83\% and 4.00\% mean recall, losing roughly half the gain over random.
It trails mixture KL by 1.17 and 0.96 recall points (\cref{tab:headline}; 6.67\ci{0.89} and 5.22\ci{0.76} coverage points) and naive KL by 0.74\ci{0.19} and 0.72\ci{0.16} recall points; all pooled contrasts resolve (\cref{tab:gene-matched-effects}), while SARS-CoV-2 random-gene recall favors entropy.
A 24-state pilot confirms that functional mismatch rather than quadrature error drives this gap: 256-node integration correlates $\geq0.997$ with the component-mean proxy, whereas integrated naive KL and naive entropy correlate $-0.065$ and $0.196$ (\cref{app:gene-integration}).
When naive KL keeps all 20 refits plus 400 extra current samples (800 vs.\ 400; 20 seeds), mixture KL still leads by 0.17\ci{0.15} and 0.29\ci{0.22} recall points while coverage is unresolved, and in a ten-seed single-stream loop mixture KL also exceeds released DiscoBAX by 0.89\ci{0.84} mean-recall points (\cref{app:gene-control}).

\subsection{Value-bias and posterior-accuracy diagnostics}
\label{sec:value-bias}

Resampling $S$ posterior draws from a 200,000-draw random-Fourier-feature (RFF) reference without refitting (\cref{fig:value-bias}) brackets BALD in expectation (\cref{app:value-bias}) and cuts empirical EPIG value error roughly tenfold, yet yields \emph{identical} EPIG rankings across 420 replicates since shared-bank target $\Delta_{\mathrm{KL}}$ is candidate-constant (\cref{sec:estimators}).
Across 120 synthetic candidates (five seeds), mixture scoring raises reference-EPIG rank correlation for MLP dropout by $+0.290$\ci{0.192}, while RFF ensemble ($+0.016$\ci{0.025}), RFF dropout ($+0.103$\ci{0.115}), and anchored MLP ($-0.188$\ci{0.387}) are unresolved (\cref{tab:synthetic}).

\begin{figure}[!t]
\centering
\includegraphics[width=.94\linewidth]{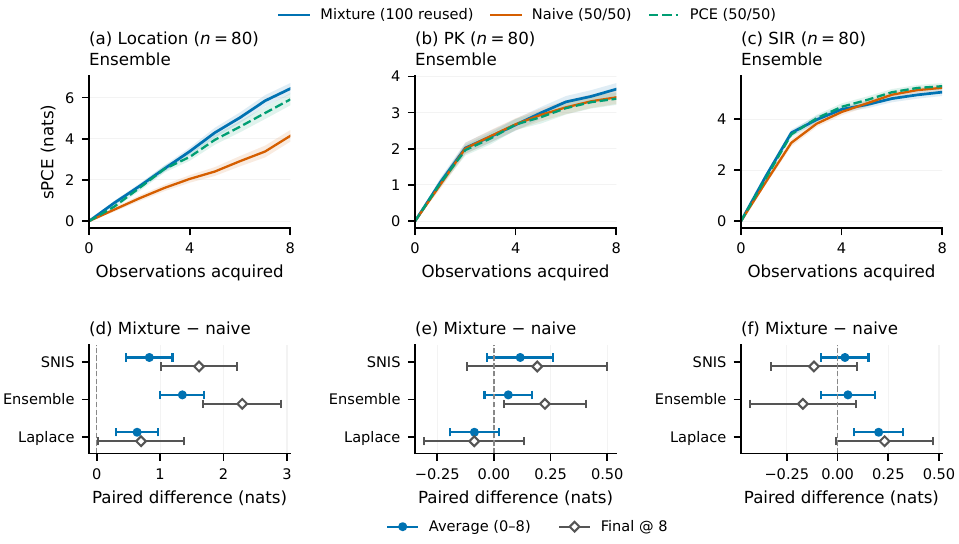}
\caption{\textbf{At 100 posterior draws per acquisition, reusing all draws (mixture) improves mean sPCE over 50/50 independent-bank naive scoring on source location across all three posteriors and on Laplace SIR, while PK and SNIS/ensemble SIR averages are unresolved.}
Columns: location, PK and SIR by sPCE (nats, higher is better; 100,000-draw bank).
\textbf{(a--c)} \emph{Anchored-ensemble curves (mean $\pm1$ SE)}: mixture reuses 100 draws; naive and PCE split 50 outer and 50 independent marginal draws (PCE keeps the generating draw).
\textbf{(d--f)} \emph{Paired mixture-minus-naive gains for SNIS, ensembles and Laplace}: over 0--8 observations (``Average'', circles) and at 8 (``Final @ 8'', diamonds); unadjusted 95\% $t$ CIs over 80 trajectories per model (sample efficiency, not equal compute; \cref{app:boed-draw-budget}).}
\label{fig:boed}
\end{figure}

Nor do gains come from global posterior accuracy: at 588,000 member-steps, a 392-member current RFF ensemble has twentyfold lower candidate--target joint KL than an eight-member refit mixture (0.00200 vs.\ 0.03933 nats) yet \emph{lower} EPIG rank correlation (0.857 vs.\ 0.961; top-one regret unresolved; \cref{app:joint-accuracy}).
Together, these diagnostics indicate that acquisition gains arise from removing candidate-varying score distortion rather than from lower global approximation error.

\subsection{Sequential Bayesian experimental design}
\label{sec:boed-results}

At 100 draws per acquisition (80 trajectories per model; \cref{fig:boed}d--f, \cref{tab:boed-draw100}), reusing all 100 draws raises mean sPCE over 50/50 naive on source location across all three posteriors, by 1.350 nats (ensembles), 0.830 (SNIS), and 0.638 (Laplace), and on SIR with Laplace by 0.203; PK and SNIS/ensemble SIR averages are unresolved (PK ensembles resolve at step 8), and no cell is adverse.
Under exact likelihoods, two mechanisms account for this gain.
First, \emph{self-inclusion} prevents concentration underflow: 50/50 PCE beats 50/50 naive by 1.076\ci{0.385} nats on location ensembles, leaving 7/9 mixture-vs.-PCE contrasts unresolved, while the larger reused bank (100 vs.\ 50 and 51) still beats 50/50 PCE on location and PK SNIS ($+0.279$\ci{0.240} and $+0.126$\ci{0.115} nats; \cref{tab:boed-draw100}).
Second, \emph{marginal count} explains the remaining gap: 100+100 naive draws (\cref{app:boed-denominator}) leave all nine mean contrasts unresolved, with PK saturating by 20--50 draws.

Sensitivity checks confirm the same pattern (\cref{app:boed-draw-budget}).
At 80/20 splits, SIR ensemble naive drops 0.177\ci{0.119} nats (the sole resolved within-method shift), mixture beats 80/20 naive in all six location/SIR cells and 80/20 PCE in three, and PK stays unresolved.
At 200 draws, all three location gains over 50/50 naive persist ($0.361$--$0.544$ nats), while PK Laplace favors 80/20 naive ($0.168$\ci{0.137}) and PCE ($0.130$\ci{0.128}; \cref{tab:boed-draw200}; \cref{app:boed-draw-budget} notes the few location prefixes approaching the evaluation-bank ceiling).

\section{Related work}
\label{sec:related}

\textbf{Implicit updating and separate-reference scoring.}
Non-nested BALD avoids nested updating by mutual-information symmetry, while BatchBALD and categorical EPIG avoid it via implicit likelihood reweighting \citep{houlsby2011,ryan2016,kirsch2019,fong2021,kirsch2022online,bickfordsmith2023,rainforth2024modern}.
Both satisfy the tower property by construction, with consistent dropout masks coupling cross-input joints \citep{kirsch2019} since marginal accuracy alone need not imply accurate joint predictions \citep{wen2022predictions,osband2022neural}.
Explicit non-Bayesian updates \citep{roy2001,guo2007,mohamadi2022} break this guarantee, and separate references are widespread, see \cref{tab:estimator-map}.
Current-marginal entropy ($s_{\nv}^H$) appears in BO entropy search \citep{hernandezlobato2014,wang2017mes,moss2021gibbon}, lookahead EER \citep{roy2001,guo2007,mohamadi2022}, and DiscoBAX \citep[extending \citealp{neiswanger2021}]{lyle2023}, whereas FITBO \citep{ru2018fitbo} mixes by construction and Rectified MES \citep{nguyen2022rmes} adds a mixture and noise correction.
Separate-reference KL ($s_{\nv}$) appears in Laplace design \citep{wu2023laplace,chowdhary2024roed}, VIME \citep{houthooft2016vime}, and independent-inner NMC \citep{rainforth2018}, whereas outer reuse, contrastive bounds, and BED-LLM retain self-consistent or self-inclusive marginals \citep{huan2013,poole2019,foster2019,foster2020,foster2021,ivanova2021,choudhury2026bedllm}.
Our analysis spans these families, while our experiments evaluate refit EPIG, gene screening, and BOED.

\textbf{Concurrent work on predictive coherence.}
\citet{reason2026coherence} concurrently define the update-induced joint and derive \eqref{eq:identity} and \eqref{eq:entropy-offset} for candidate-side EPIG ($\qbar_x=Q_Y$, $s_{\mi}=\mathrm{EMI}$, $s_{\nv}=\mathrm{EPIG}_{\mathrm{KL}}$, $s_{\nv}^H=\mathrm{EPIG}_H$), pairing them with gap expansions, a top-margin bound, MMD coherence tests, a closed-form linear-regression loop ($\mathrm{EMI}$, $\mathrm{EPIG}_H$, predictive coherentisation), and one-step choices among ten five-point neural-testbed batches, suggesting $s_{\nv}$ as a tractable substitute without testing multi-round cost.

Our study complements theirs in four respects.
First, \cref{prop:ranking} explains why expected-KL drift matters more on large pools: whereas \citet{reason2026coherence} choose among ten batches, scoring 2,000--49,980 image candidates without coarse subsampling (our ``Candidate refits (20)'') uses target-side refits, where pool-wide distractor drift and larger updates enter $\Delta_{\mathrm{KL}}(x)$ directly (matching their Table~10, where continued training has the largest KL disagreement).
Second, forming $\qbar_x$ via class sums (images), 1D quadrature (genes), or reused draws (BOED) adds no refits and negligible forward passes, confining their tractability concern to high-dimensional continuous targets.
Third, target-side $s_{\nv}^H$ losses complement candidate-side $\mathrm{EPIG}_H$ failure (\cref{sec:entropy}), and both studies find that coherence does not guarantee accuracy (their low-noise $\mathrm{EMI}$ failure parallels our adverse PK/Laplace cell and joint-accuracy diagnostic).
Fourth, fixed-budget bank allocation lies outside their framework, while linear-Gaussian coherentisation is orthogonal future work (\citealp{alemi2023variational,fong2023,falck2024martingale}; \cref{app:predictive-connections}).

\section{Discussion}
\label{sec:discussion}

\textbf{Practical guidance.}
Our experiments suggest straightforward defaults when implementing lookahead estimators.
A separate reference marginal should not be substituted into an entropy difference ($s_{\nv}^{H}$), as its signed offset $\xHof{m_x}-\xHof{\qbar_x}$ ignores across-label variation and substantially degrades CIFAR-10 and GeneDisco acquisition.
When scoring approximate lookahead refits in expected-KL form, using the mixture marginal $\qbar_x$ removes distractor drift on MNIST and scratch CIFAR-10 with no extra refits, negligible forward passes, and no resolved penalty on warm-start CIFAR-10.
Similarly, under fixed sample or posterior-draw budgets, reusing conditional draws as the reference marginal enlarges the marginal bank and provides self-inclusion against concentration underflow.

\textbf{Scope and limitations.}
Self-consistency of $Q_x(a,z)=w_x(a)q_{x,a}(z)$ removes candidate-varying score distortion without making approximate refits exact posteriors (\cref{fig:overview}a; \cref{sec:value-bias}, \cref{app:joint-accuracy}).
Empirically, our image loops evaluate targeted splits (frozen CIFAR-10 features) without matching refit and non-refit runtime; gene screening isolates scoring and sample allocation on a fixed MLP across five assays, where SARS-CoV-2 favors naive scoring and cluster coverage is noisier than recall; and BOED compares equal draw budgets rather than equal runtime on three low-dimensional simulators, where gains diminish once marginal banks saturate (as in PK) or once self-inclusive PCE prevents underflow.
Extending mixture scoring to high-dimensional continuous targets remains open.

\section{Conclusion}
\label{sec:conclusion}

When approximate lookahead conditionals are scored against a reference marginal, the choice of that marginal directly affects acquisition performance.
Using the mixture marginal $\qbar_x$ in place of a separate reference $m_x$ aligns entropy reduction with expected KL on a coherent local joint, removes nonnegative drift $\Kale{\qbar_x}{m_x}$ with no extra refits, and reuses every draw at fixed budgets.
Across our image, gene-screening, and BOED studies, this prevents severe current-marginal entropy losses, recovers lookahead refit gains on MNIST and improves scratch CIFAR-10, improves mean GeneDisco hit recall (with one assay reversed), and raises 100-draw sPCE on source location and Laplace SIR, while leaving regimes with target-aligned drift or saturated banks unresolved.
Self-consistency does not guarantee accurate posteriors or universal gains, and whether explicit refits justify their cost over implicit updating remains a separate modeling decision.
Once hypothetical conditionals have been computed, however, scoring them against their own mixture removes avoidable marginal distortion and uses finite sample budgets fully at negligible extra cost.
\FloatBarrier
\bibliography{references}
\bibliographystyle{tmlr}
\clearpage
\appendix
\section{Algebra and conditioning details}
\label{app:proofs}

\subsection{Selection sensitivity and non-cancellation}
Under the KL gap identity $s_{\nv}(x)=s_{\mi}(x)+\Delta_{\mathrm{KL}}(x)$ \eqref{eq:identity}, let $i^*\in\arg\max_i s_{\mi}(x_i)$ and $j^*\in\arg\max_i s_{\nv}(x_i)$.
Then the ranking-reversal bound (\cref{prop:ranking}) controls selection loss \emph{relative to the constructed mixture score}:
\begin{equation}
 0\leq s_{\mi}(x_{i^*})-s_{\mi}(x_{j^*})
 \leq \Delta_{\mathrm{KL}}(x_{j^*})-\Delta_{\mathrm{KL}}(x_{i^*})
 \leq \max_i \Delta_{\mathrm{KL}}(x_i)-\min_i \Delta_{\mathrm{KL}}(x_i),
 \label{eq:regret}
\end{equation}
since $s_{\mi}(x_{j^*})+\Delta_{\mathrm{KL}}(x_{j^*})\geq s_{\mi}(x_{i^*})+\Delta_{\mathrm{KL}}(x_{i^*})$ by maximality of $j^*$ under $s_{\nv}=s_{\mi}+\Delta_{\mathrm{KL}}$.
This bounds constructed-score loss rather than true information: a large constant $\Delta_{\mathrm{KL}}$ is harmless, whereas a small candidate-varying drift can flip a nearly tied winner unless the unique maximizer's margin exceeds $\max_i\Delta_{\mathrm{KL}}(x_i)-\min_i\Delta_{\mathrm{KL}}(x_i)$.
The same inequality holds when $\Delta_{\mathrm{KL}}$ is replaced by the signed entropy offset $\Delta_H$.

While $s_{\mi}(x)=0$ whenever all conditionals coincide at $q$, a shared shift of \emph{distinct} conditionals need not cancel.
For equal-weight binary conditionals $(0.1,0.9)$ and $(0.4,0.6)$ shifted by $(\varepsilon,-\varepsilon)$ with binary entropy $h$,
\begin{equation}
 s_{\mi}(\varepsilon)=h(0.25+\varepsilon)-\tfrac12 h(0.1+\varepsilon)-\tfrac12 h(0.4+\varepsilon)
\end{equation}
has derivative $-\tfrac12\log(1.5)\approx-0.20273$ at $\varepsilon=0$.

\subsection{Expectation bounds for BALD}
\label{app:value-bias}
Fix a finite reference posterior and one candidate with predictive $p$, mean conditional entropy $h$, and BALD value $I=\xHof{p}-h$.
Let $A$ and $B$ be i.i.d.\ sample banks of $S$ posterior draws each, with empirical predictives $\hat p_A,\hat p_B$ and unbiased conditional-entropy sample mean $\hat h_A$, giving $s_{\mi}=\xHof{\hat p_A}-\hat h_A$ and $s_{\nv}=\CrossEntropy{\hat p_A}{\hat p_B}-\hat h_A$.
Since $\E{A}{\hat p_A}=p$ and $\E{A}{\hat h_A}=h$,
\begin{align}
 \E{A}{s_{\mi}}-I&=-\E{A}{\Kale{\hat p_A}{p}}\leq 0, &
 \E{A,B}{s_{\nv}}-I&=\E{B}{\Kale{p}{\hat p_B}}\geq 0.
\end{align}
Because forward and reverse KL differ in general, $(s_{\mi}+s_{\nv})/2$ is not unbiased and individual realizations need not bracket $I$.
EPIG has no analogous universal positive plug-in bias: with a single posterior draw ($S=1$), its empirical joint factorizes so $s_{\mi}=0$ even when reference EPIG is positive.

\subsection{Illustrative binary example}
\label{app:toy}
\begin{figure}[htbp]
\centering
\includegraphics[width=.88\linewidth]{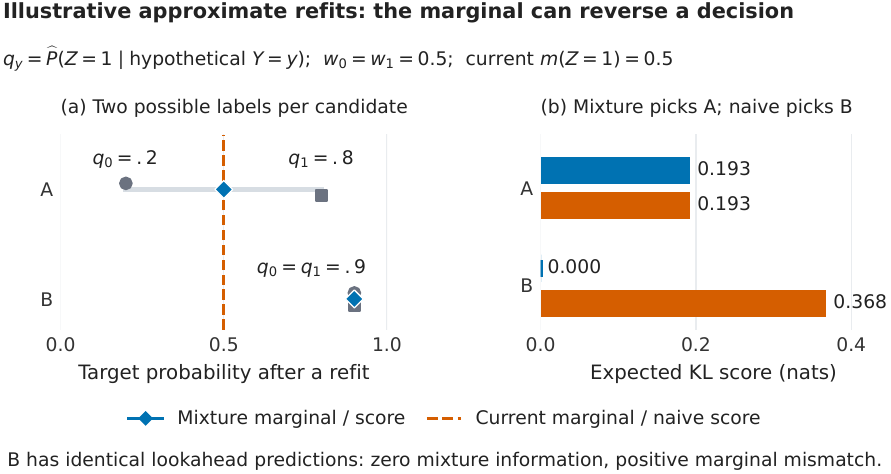}
\caption{\textbf{Mixture and naive scoring reverse the ranking of two candidates.}
Exact evaluation of a constructed binary example.
\textbf{(a)} \emph{Conditional predictions}: probability of $Z=1$ after equiprobable hypothetical labels $Y=0$ and $Y=1$.
\textbf{(b)} \emph{Expected-KL acquisition score (nats, higher is selected)}: mixture compares each candidate's conditionals against their own average (preferring A), whereas naive compares both against the pre-update prediction $\Pr(Z=1)=0.5$ (preferring B due to outcome-independent refit drift).}
\label{fig:toy}
\end{figure}

Let $Y\in\{0,1\}$ be an equiprobable hypothetical label ($w_x(0)=w_x(1)=1/2$) and $Z\in\{0,1\}$ a target binary prediction with current marginal $\Pr(Z=1)=0.5$.
Suppose approximate refits yield $\Pr(Z=1\mid Y=0)=0.2$ and $\Pr(Z=1\mid Y=1)=0.8$ at candidate A, versus $0.9$ under \emph{both} hypothetical labels at candidate B (\cref{fig:toy}a; bars show the same event $Z=1$ across hypothetical labels, not two classes of one distribution).
Mixture scoring gives $s_{\mi}(\mathrm{A})=0.193$ nats and $s_{\mi}(\mathrm{B})=0$, since B's conditionals are identical across $Y$; naive KL against $0.5$ gives $s_{\nv}(\mathrm{A})=0.193$ and $s_{\nv}(\mathrm{B})=0.368$ nats (\cref{fig:toy}b), purely from the $0.368$-nat drift between B's $0.9$ average and the $0.5$ pre-update predictive.

\subsection{Mixture expressivity and posterior accuracy}
\label{app:mixture-family}
Suppose a current parameter approximation $r_0(\theta)$ and outcome-conditioned refits $r_{x,a}(\theta)\in\mathcal R$ share an observation kernel $\ell(z\mid\theta)$:
\begin{equation}
 q_{x,a}(z)=\int\ell(z\mid\theta)r_{x,a}(\theta)\,d\theta,
 \qquad
 \bar r_x(\theta)=\sum_a w_x(a)r_{x,a}(\theta),
\end{equation}
so $\qbar_x$ is the predictive under $\bar r_x$.
Although categorical predictives at a \emph{single} input already lie in a convex simplex, an approximate parameter-posterior family $\mathcal R$ (single Gaussians, local dropout around one mode, or size-$S$ ensembles) is generally not closed under mixtures, and reweighting $S$ fixed posterior draws restricts candidate--target joints to convex combinations of those $S$ product factors until refits introduce new functions.
When a multimodal posterior splits into unimodal outcome-conditioned posteriors, $\bar r_x$ can therefore approximate the current posterior more closely than $r_0\in\mathcal R$, while \cref{prop:identity} removes outcome-independent drift whether or not $\bar r_x$ expands the family.

Concretely, for $b>\sigma>0$ and $a\in\{-1,+1\}$, the bimodal posterior and sigmoid likelihood
\begin{align}
 \pi_0(\theta)&=\tfrac12\mathcal N(\theta;-b,\sigma^2)
                    +\tfrac12\mathcal N(\theta;b,\sigma^2),\qquad
 \pof{A=+1\given\theta}=\frac{1}{1+\exp(-2b\theta/\sigma^2)},\notag\\
 \pi_a(\theta)&=\mathcal N(\theta;ab,\sigma^2),\qquad p_a=\tfrac12,
\end{align}
give exact Gaussian conditionals $\pi_a$, while the moment-matched Gaussian $r_0=\mathcal N(0,b^2+\sigma^2)$ misses bimodality yet preserves the exact weights $w_x(a)=1/2$.
Gaussian refits recovering $\pi_a$ then mix back to $\pi_0$ exactly.
More generally, for exact posterior $\pi_0=\sum_a p_a\pi_a$, data processing on $w_x(a)r_{x,a}(\theta)$ and $p_a\pi_a(\theta)$ gives (when finite)
\begin{equation}
 \Kale{\bar r_x}{\pi_0}
 \leq \Kale{w_x}{p}
      +\sum_a w_x(a)\Kale{r_{x,a}}{\pi_a}.
 \label{eq:mixture-accuracy}
\end{equation}
This bounds error when both weights and conditionals are accurate, without guaranteeing $\Kale{\bar r_x}{\pi_0}\leq\Kale{r_0}{\pi_0}$, candidate-invariance of $\bar r_x$, or compatibility of $w_x(a)r_{x,a}(\theta)/\bar r_x(\theta)$ with the true likelihood.
Finally, when refits use randomized repeats $r=1,\ldots,R$, we average their predictions \emph{within} each outcome $a$ before scoring; indexing by $(a,r)$ would add $\MIof{Z;R\given A}$ by the chain rule, scoring optimizer randomness alongside label information.

\subsection{Fitted diagnostic with known truth}
\label{app:fitted-toy}
\cref{fig:overview}a instantiates the construction above at $b=1.6$, $\sigma=0.55$ by minimizing forward KL $\Kale{\pi}{r}$ to a Gaussian for $\pi_0$ ($r_0=\mathcal N(0,1.6919^2)$, giving $w_x(\pm1)=1/2$) and for each conditional $\pi_a$ (recovering $\mathcal N(\pm1.6,0.55^2)$).
Under $Z\mid\theta\sim\mathcal N(\theta,0.3^2)$, mixing cuts predictive forward KL from $0.33060$ to $<10^{-12}$ nats (parameter KL from $0.43568$ to $<10^{-12}$) and removes the $0.33060$-nat drift that pushes $s_{\nv}=1.00894$ nats past a binary label's $\ln2\approx0.693$-nat bound ($s_{\mi}=0.67834$ nats).

To probe failure modes, we vary component weight $\alpha$ and likelihood slope $\lambda$:
\begin{align}
 \pi_0(\theta)&=(1-\alpha)\mathcal N(\theta;-b,\sigma^2)
             +\alpha\mathcal N(\theta;b,\sigma^2), &
 \pof{A=+1\given\theta}
   &=\operatorname{sigmoid}\!\left[\lambda\left(
      \log\frac{\alpha}{1-\alpha}+\frac{2b\theta}{\sigma^2}\right)\right],
\end{align}
fitting Gaussian approximations by forward KL (moment matching) or reverse KL (numerical optimization via 1D quadrature) while computing outcome weights $w_x(a)$ under $r_0$.
At $\lambda=1$, both objectives recover the Gaussian conditionals, but asymmetric forward KL and mode-seeking reverse KL misweight them unless exact weights are substituted (\cref{tab:fitted-toy}), showing that accurate conditional fits alone cannot compensate for inaccurate outcome weights.

\begin{table}[t]
\centering
\small
\caption{\textbf{Accurate conditional fits do not compensate for inaccurate outcome weights.}
Deterministic quadrature diagnostic on the bimodal Gaussian construction at $b=1.6$, $\sigma=0.55$, $\lambda=1$, varying the parameter-space fit objective (forward or reverse KL) and true weight $\alpha$.
Error columns report $\Kale{p_Z}{q}$ in nats (lower is better) for the fitted current Gaussian $r_0$ and for the $w_x$-weighted mixture of its conditional refits.}
\label{tab:fitted-toy}
\begin{tabular}{llrrr}
\toprule
Fit objective & $\alpha$ & $w(+1)$ & Current predictive KL & Mixture predictive KL \\
\midrule
Forward KL & $0.5$ & $0.500$ & $0.331$ & $<10^{-12}$ \\
Reverse KL & $0.5$ & $0.004$ & $5.495$ & $2.015$ \\
Forward KL & $0.8$ & $0.782$ & $0.333$ & $0.001$ \\
Reverse KL & $0.8$ & $0.998$ & $2.056$ & $0.743$ \\
\bottomrule
\end{tabular}

\end{table}

\subsection{Predictive accuracy and sequential coherence}
\label{app:predictive-connections}
For $p_Z(z)=\int\ell(z\mid\theta)\pi_0(\theta)\,d\theta$, data processing gives $\Kale{\qbar_x}{p_Z}\leq\Kale{\bar r_x}{\pi_0}$ \citep{kirsch2024bridging}, so predictive accuracy can coexist with parameter error, though single-input predictive accuracy does not imply accurate cross-input joints \citep{wen2022predictions,osband2022neural}.
Related frameworks target stronger global coherence than our fixed-conditionals scoring rule: \citet{alemi2023variational} jointly optimize predictive and augmented-posterior approximations, while predictive resampling \citep{fong2023} and martingale diagnostics \citep{falck2024martingale} study sequential imputation.
When $m_x$ is the pre-update predictive and $w_x$ its outcome law, $\qbar_x-m_x$ is a one-step martingale discrepancy; normalizing $Q_x(a,z)=w_x(a)q_{x,a}(z)$ enforces local self-consistency for scoring without forcing $\qbar_x=m_x$ or multi-step martingale coherence.

\subsection{Implicit updating}
\label{app:particle-conditioning}
Given posterior samples $\{\theta_s\}_{s=1}^S$ with nonnegative normalized weights $\sum_{s=1}^S v_s=1$ (for instance $v_s=1/S$ for unweighted ensemble or dropout draws, or normalized importance weights), implicit updating (likelihood-based reweighting; \citealp{ryan2016,fong2021,kirsch2022online}) at candidate $x$ reweights the fixed bank to predict at target input $x_*$:
\begin{align}
 w_x(c)&=\sum_s v_s \pof{c\given x,\theta_s}, &
 q_{x,c}(z\mid x_*)&=
 \frac{\sum_s v_s \pof{c\given x,\theta_s}\pof{z\given x_*,\theta_s}}{w_x(c)}.
 \label{eq:reweight}
\end{align}
For $w_x(c)>0$, summing over $c$ recovers $\qbar_x(z\mid x_*)=\sum_s v_s \pof{z\given x_*,\theta_s}$ independently of $x$.
When targets and both sample banks are shared across candidates (with consistent dropout masks coupling $x$ and $x_*$), target-averaged $\Delta_{\mathrm{KL}}(x)$ is candidate-constant and preserves rankings (\cref{prop:ranking}); per-candidate resampling or target-side conditioning removes this invariance, while sharing one bank across all terms keeps a coherent joint in either orientation.

\FloatBarrier
\section{Estimator taxonomy, protocols, and synthetic diagnostics}
\label{app:protocols}

\subsection{Conditioners and reference marginals}
\label{app:estimator-map}
\cref{tab:estimator-map} classifies published objectives alongside the lookahead estimators studied here.
For candidate-side refits, $a=c$ is the hypothetical candidate label, $w_x(c)=p_0(c\mid x)$, and $q_{x,c}(z\mid t)$ is the repeat-averaged predictive at target $t$ after refitting on $(x,c)$; the expected-KL scores \eqref{eq:scores} are evaluated per target and averaged across targets.
Target-side image refits reverse which input is refitted while keeping this per-target mixture order: at targets $t_1,\ldots,t_T$, with $w_j(c)=p_0(c\mid t_j)$ and repeat-averaged conditionals $q_{j,c}(z\mid x)=R^{-1}\sum_{r=1}^R p_{j,c,r}(z\mid x)$ from refitting on $\mathcal D\cup\{(t_j,c)\}$,
\begin{align}
 \qbar_j(z\mid x)&=\sum_c w_j(c)q_{j,c}(z\mid x),\notag\\
 s_k(x)&=\frac1T\sum_{j=1}^T\sum_c w_j(c)
          \Kale{q_{j,c}(\cdot\mid x)}{m_{k,j}(\cdot\mid x)},
 \quad k\in\{\mi,\nv\}, \label{eq:target-side-score}\\
 m_{\mi,j}(\cdot\mid x)&=\qbar_j(\cdot\mid x),\qquad
 m_{\nv,j}(\cdot\mid x)=p_0(\cdot\mid x).\notag
\end{align}
Different targets are never pooled into one mixture.
For gene fantasies, $a$ indexes $J$ joint hypothetical datasets ($w(a)=1/J$) and $q_{x,a}$ is a 20-component Gaussian predictive at gene $x$: mixture KL uses $J=20$ (400 components), equal-sample naive arms use $J\in\{19,10\}$ against 20- or 200-component current predictives, and the fixed-refit control (\cref{app:gene-control}) keeps $J=20$ against a separate 400-component current predictive.
For experimental design, $a=n$, $w(n)=1/N$, and $q_n$ is the observation likelihood under $\theta_n$ in the nested Monte Carlo estimator \eqref{eq:nmc}.

\begin{table}[t]
\centering\small
\caption{Conditioning computations and reference marginals across published objectives and the lookahead estimators studied here.
``Conventions coincide'' denotes algebraic equality within the represented empirical joint; entropy differences and expected KL diverge whenever their reference marginals are incompatible.}
\label{tab:estimator-map}
\begin{tabularx}{\linewidth}{l >{\raggedright\arraybackslash}X >{\raggedright\arraybackslash}X}
\toprule
Estimator & Conditioning computation & Reference marginal\\
\midrule
Non-nested BALD / EPIG (no-refit baselines) & Non-nested MC on fixed posterior samples (MI symmetry for BALD; implicit likelihood reweighting for EPIG) & Same sample-bank marginal; tower property holds and conventions coincide \citep{houlsby2011,ryan2016,rainforth2018,kirsch2019,fong2021,kirsch2022online,bickfordsmith2023}\\
BO entropy search (PES, MES, GIBBON) & Approximate conditioned predictives given $x_*$ or $f_*$ & Exact GP current-marginal entropy ($s_{\nv}^H$) \citep{hernandezlobato2014,wang2017mes,moss2021gibbon}\\
FITBO / Rectified MES / BED-LLM & Parabolic GP, truncated-mixture or hypothesis likelihoods & Mixture of the scored conditionals ($s_{\mi}$) \citep{ru2018fitbo,nguyen2022rmes,choudhury2026bedllm}\\
Lookahead error reduction (EER) & Incremental, Newton or NTK hypothetical refits & Current-model entropy ($s_{\nv}^H$, up to constant) \citep{roy2001,guo2007,mohamadi2022}\\
DiscoBAX-style fantasy entropy & Approximate fantasy refits (extending \citealp{neiswanger2021}) & Current-model entropy ($s_{\nv}^H$) \citep{lyle2023}\\
Laplace BOED / VIME & Per-observation Laplace or variational update & Prior or pre-update posterior inside expected KL ($s_{\nv}$) \citep{wu2023laplace,chowdhary2024roed,houthooft2016vime}\\
Candidate-side EPIG \citep{reason2026coherence} & Candidate-side mean-field refit, Laplace, VCL, continued training or in-context append & Update-induced mixture ($s_{\mi}$ / EMI), current-model KL ($s_{\nv}$ / $\mathrm{EPIG}_{\mathrm{KL}}$) or current-model entropy ($s_{\nv}^H$ / $\mathrm{EPIG}_H$)\\
Refit EPIG (this study) & Target-side hypothetical refits (plus 20-candidate CIFAR reference) & Refit mixture ($s_{\mi}$), current-model KL ($s_{\nv}$), current-model entropy ($s_{\nv}^H$) or null-refit KL\\
Independent-inner NMC & Likelihoods under outer parameter draws & Separate inner parameter draws \citep{rainforth2018}\\
PCE / outer-reuse NMC & Same likelihoods and sampled outcomes & Generating draw plus independent draws \citep{foster2020}, or all reused outer draws \citep{huan2013,poole2019}\\
\bottomrule
\end{tabularx}
\end{table}

\subsection{Statistical scope and compute environment}
\label{app:additional-protocol-details}
All confidence intervals are unadjusted; sample sizes for scratch CIFAR-10 (70 seeds), GeneDisco (60 seed blocks), and BOED (80 trajectories) were expanded from smaller initial pilots, and all diagnostic controls are exploratory.
All experiments ran on a single workstation with an NVIDIA RTX 4090 GPU and 128\,GB of RAM; neural refits ran in FP32 (TF32 disabled on MNIST), and numerical diagnostics and SIR ODE fits ran on CPU.

\subsection{Synthetic ranking diagnostics}
\label{app:ancillary}
\label{app:target-diagnostic}
The synthetic benchmark uses binary logistic regression on 16 random Fourier feature (RFF) pairs (33 weights) with a Gaussian prior, evaluated against a Laplace-centered Student-$t$ importance-sampling reference (verified against grid enumeration on a smaller model).
Candidate-side refits (\cref{tab:synthetic}) run 300 gradient steps across eight ensemble members or 64 consistent dropout masks over all 120 candidates on five seeds, scoring identical conditionals under both conventions.
The MLP rows intentionally change model class relative to the RFF reference; both ensembles are prior-anchored \citep{pearce2020}, and with the MLP backbone prior-anchoring regularization competes with the single hypothetical-label loss, showing that self-consistency alone cannot rescue a misspecified update.

\begin{table}[t]
\centering
\caption{\textbf{Mixture scoring improves reference-rank agreement for MLP dropout (five seeds); RFF gains are positive in all five seeds with intervals crossing zero, while anchored-MLP updates fail under both scores.}
Spearman correlation with numerical-reference candidate-side EPIG over 120 synthetic candidates (higher is better; mean $\pm$ SD over five seeds, with paired 95\% $t$ intervals on mixture minus naive).
Both conventions score identical 300-step refit predictions (eight ensemble members or 64 dropout masks); MLP rows change model class relative to the RFF reference.
Bold marks intervals excluding zero and, in those rows, the better arm.}
\label{tab:synthetic}
\begin{tabular}{lccc}
\toprule
Posterior/model & Mixture & Naive & Mixture $-$ naive\\
\midrule
RFF ensemble & $0.965\pm0.020$ & $0.949\pm0.030$ & $+0.016\,[-0.010, +0.041]$\\
RFF MC dropout & $0.948\pm0.018$ & $0.846\pm0.086$ & $+0.103\,[-0.013, +0.218]$\\
MLP MC dropout & $\boldsymbol{0.591\pm0.204}$ & $0.301\pm0.084$ & $\boldsymbol{+0.290\,[+0.098, +0.481]}$\\
Anchored MLP ensemble & $-0.214\pm0.167$ & $-0.026\pm0.154$ & $-0.188\,[-0.574, +0.199]$\\
\bottomrule
\end{tabular}

\end{table}

\subsection{Predictive-joint accuracy and training-budget-matched implicit updating}
\label{app:compute}
\label{app:joint-accuracy}
A natural question is whether spending the refitting budget on a larger current-posterior ensemble (implicit updating) outperforms hypothetical refits.
On the same five RFF seeds and 120 candidates as \cref{tab:synthetic}, eight-member candidate-side refits consume $8\times 1500 + 120\times 2\times 8\times 300 = 588{,}000$ training member-steps (optimization steps only, excluding forward-scoring cost), matching a 392-member current-posterior anchored ensemble trained for 1,500 steps each.
Growing the current ensemble from 8 to 392 members closes 79\% of the initial rank-correlation gap ($0.404\to 0.848$), though eight-member refits retain higher global rank correlation ($0.965$; paired gain $0.116$\ci{0.057} for mixture and $0.101$\ci{0.079} for naive, positive on all five seeds), while top-five selection overlap is unresolved ($0.80$ vs.\ $0.64$; difference $0.160$\ci{0.444}).
Because current ensembles amortize across the pool whereas candidate-side refits scale with pool size $|\mathcal X|$, this break-even point is specific to 120 candidates.

Across five fresh seeds, 120 candidates, and 64 targets ($\binom{64}{2}=2{,}016$ target pairs), \cref{tab:joint-accuracy} compares predictive-joint forward KL $\Kale{p_{\mathrm{ref}}}{Q}$ against a 200,000-sample SNIS reference (forming target--target pairs per member before averaging so cross-input dependence is retained).

\begin{table}[t]
\centering
\small
\caption{\textbf{Predictive accuracy and acquisition agreement order approximations differently: the 392-member ensemble has the lowest joint KL, whereas the eight-member refit mixture has the highest EPIG rank correlation.}
Means over five seeds, 120 candidates, and 64 targets against a 200,000-sample SNIS reference: candidate--target (C--T) and target--target (T--T) joint $\Kale{p_{\mathrm{ref}}}{Q}$ in nats (lower is better), Spearman rank correlation $\rho$ with reference EPIG (higher is better), and top-one reference-EPIG regret in nats (lower is better).
Bold marks the best value per column.}
\label{tab:joint-accuracy}
\begin{tabular}{lrrrr}
\toprule
Approximation & C--T KL $\downarrow$ & T--T KL $\downarrow$ & Rank $\rho\uparrow$ & Regret $\downarrow$ \\
\midrule
Ensemble (8) & 0.04359 & 0.02193 & 0.422 & 0.01046 \\
Ensemble (392) & \textbf{0.00200} & \textbf{0.00258} & 0.857 & \textbf{0.00125} \\
Ensemble (8), refit mixture & 0.03933 & 0.02200 & \textbf{0.961} & 0.00169 \\
Dropout (64 masks) & 0.01785 & 0.02030 & 0.656 & 0.00298 \\
Dropout, refit mixture & 0.01505 & 0.01870 & 0.944 & 0.00190 \\
\bottomrule
\end{tabular}

\end{table}

Hypothetical refits modestly lower candidate--target joint KL relative to their 8-member or 64-mask base model while leaving target--target pair KL unresolved.
Yet the 392-member current ensemble achieves roughly twentyfold lower candidate--target joint KL than the eight-member refit mixture ($0.00200$ vs.\ $0.03933$ nats) while trailing in EPIG rank correlation by $0.104$\ci{0.068} (top-one regret unresolved); for dropout, mixture beats naive by $0.152$\ci{0.034} in rank correlation with unresolved regret.

\FloatBarrier
\section{Targeted image active learning details}
\label{app:images}

\subsection{Image protocols, CIFAR-10 reference policies, and compute context}
\label{app:image-protocol}
\label{app:reference-context}
All image classifiers output ten class probabilities, draw 200 unlabeled target inputs per round from a disjoint 1,700-input target-class reservoir (labels unused; no-refit EPIG and candidate-side refits average over all 200, while target-side refits condition on a 20- or 50-target subset), and retrain from scratch on accumulated labels after each real acquisition.
Within each conditioning target and refit repeat, all ten hypothetical labels share initialization, minibatch order, and training/evaluation dropout masks.

\textbf{Custom MNIST.}
The CNN has two $3\times 3$ conv layers (32 and 64 channels, padding 1, ReLU, $2\times 2$ max pool), dropout ($p=0.3$), a 128-unit ReLU layer, dropout ($p=0.3$), and a ten-class linear head (16 consistent posterior masks; 600 Adam steps at $10^{-3}$ with minibatches of $\min(32,n)$; three 300-step warm-start refits per hypothetical label across 20 of the 200 targets, totaling $180{,}000$ hypothetical member-steps per round).
The noisy task starts from eight target-digit labels (three of five seeds omit at least one target class) plus 240 randomly labeled copies (12 each) of 20 fixed random-pixel images, acquiring 40 labels from 1,000 digits 0--4, 1,000 digits 5--9, and those 20 noise images (queried noise images carry fixed uniform random labels).
The clean task filters out the noise images after problem generation (keeping identical real-digit draws, reservoir, and 1,000 held-out test digits 0--4), starting from the eight digit labels alone over the 2,000-digit pool.

\textbf{Targeted CIFAR-10.}
A 256-unit ReLU/dropout head ($p=0.3$, 32 consistent masks, 600 Adam steps at $10^{-3}$) is trained on frozen 512-D features from ImageNet-pretrained \texttt{timm} \texttt{resnet18.a1\_in1k} (images scaled to $[0,1]$, bilinearly resized to $224\times 224$, ImageNet-normalized), starting from 20 balanced labels (two per class) and acquiring 80 labels from 49,980 ten-class candidates, evaluated on 1,300 held-out cats, deer, and dogs.
Target-side lookaheads condition on 50 of the 200 round targets using either four 50-step warm-start refits per label ($100{,}000$ member-steps/round) or one 600-step scratch head fit per label ($300{,}000$ member-steps/round; features stay frozen).
``Candidate refits (20)'' runs conventional candidate-side warm-start EPIG (four 50-step refits per hypothetical candidate label, $40{,}000$ member-steps/round, mixture-scored across all 200 targets) on 20 candidates randomly subsampled each round; comparing it with target-side refits reflects full-pool coverage and refit count together rather than per-candidate estimator accuracy alone.
Random, predictive entropy, BALD, and no-refit EPIG (all 200 targets) use zero hypothetical optimizer steps and are shared across both CIFAR blocks in \crefrange{tab:reference-context}{tab:reference-contrasts} (uniform random target-class expectations: $19.8/40$ noisy MNIST, $20.0/40$ clean MNIST, $\approx 24/80$ CIFAR).

\begin{table}[htbp]
\centering\scriptsize
\caption{\textbf{On CIFAR-10, refit mixture leads scratch refits and all shared baselines, while its difference with warm-start refit naive is unresolved (\cref{tab:reference-contrasts}).}
Means over ten seeds (or 70 for scratch mixture and naive): trapezoidal Average and endpoint Final accuracy (\%, $\uparrow$) over 0--80 acquisitions, target-class acquisitions made, and mean wall-clock seconds/round over seeds 0--9 (descriptive only; scratch mixture seeds 0--5 used a slower per-target path).
``Candidate refits (20)'' scores 20 random candidates/round; all other arms score the full pool.
Bold marks the best mean per refit block and metric column at printed precision (MNIST levels appear in \cref{tab:mnist-pairing-levels}).}
\label{tab:reference-context}
\begin{tabular}{lrrrrr}
\toprule
Policy & Seeds & Average & Final & Target labels & Seconds/round\\
\midrule
\multicolumn{6}{l}{\textit{CIFAR-10 warm-start refits: accuracy (\%), 0--80}}\\
Refit EPIG (mixture) & 10 & 67.703 & 72.600 & 54.1 & 17.1\\
Refit EPIG (naive) & 10 & \textbf{67.903} & \textbf{73.038} & 49.1 & 17.2\\
\multicolumn{6}{l}{\textit{CIFAR-10 scratch refits: accuracy (\%), 0--80}}\\
Refit EPIG (mixture) & 70 & \textbf{67.949} & \textbf{73.321} & 54.9 & 45.9\\
Refit EPIG (naive) & 70 & 65.817 & 69.555 & 40.7 & 21.0\\
\multicolumn{6}{l}{\textit{Shared baselines (zero refits or 20 candidates): accuracy (\%), 0--80}}\\
Random & 10 & 51.286 & 58.054 & 23.0 & 0.7\\
BALD & 10 & 50.389 & 55.192 & 29.3 & 1.1\\
Predictive entropy & 10 & 53.421 & 57.808 & 27.8 & 0.9\\
EPIG (no refits) & 10 & 56.564 & 62.723 & 47.0 & 21.3\\
Candidate refits (20) & 10 & 62.378 & 68.715 & 47.3 & 3.6\\
\bottomrule
\end{tabular}

\end{table}

\begin{table}[htbp]
\centering\scriptsize
\caption{\textbf{On CIFAR-10, mixture beats every zero-refit baseline, Candidate refits (20), and scratch refit naive, while warm-start refit naive is unresolved.}
Paired accuracy benefit (percentage points, positive favors mixture) on the 0--80 acquisition range of \cref{tab:reference-context}, with unadjusted 95\% paired $t$ intervals over 70 scratch naive/mixture seeds or the ten shared seeds (MNIST contrasts appear in \cref{tab:mnist-pairing-effects}).
Bold marks intervals excluding zero.}
\label{tab:reference-contrasts}
\begin{tabular}{llrr}
\toprule
Setting & Comparator & Average benefit & Final benefit\\
\midrule
CIFAR warm & Refit EPIG (naive) & $-$0.200 [$-$1.982, 1.581] & $-$0.438 [$-$1.590, 0.713]\\
CIFAR warm & Random & \textbf{16.417 [10.007, 22.827]} & \textbf{14.546 [9.268, 19.825]}\\
CIFAR warm & BALD & \textbf{17.314 [13.091, 21.538]} & \textbf{17.408 [14.598, 20.218]}\\
CIFAR warm & EPIG (no refits) & \textbf{11.139 [5.343, 16.936]} & \textbf{9.877 [4.540, 15.214]}\\
CIFAR warm & Candidate refits (20) & \textbf{5.325 [2.828, 7.823]} & \textbf{3.885 [1.471, 6.298]}\\
CIFAR warm & Predictive entropy & \textbf{14.283 [9.591, 18.975]} & \textbf{14.792 [10.791, 18.794]}\\
CIFAR scratch & Refit EPIG (naive) & \textbf{2.132 [1.187, 3.076]} & \textbf{3.766 [2.823, 4.709]}\\
CIFAR scratch & Random & \textbf{16.470 [10.780, 22.159]} & \textbf{15.123 [10.703, 19.543]}\\
CIFAR scratch & BALD & \textbf{17.367 [12.627, 22.107]} & \textbf{17.985 [15.588, 20.381]}\\
CIFAR scratch & EPIG (no refits) & \textbf{11.192 [5.567, 16.818]} & \textbf{10.454 [5.761, 15.147]}\\
CIFAR scratch & Candidate refits (20) & \textbf{5.378 [2.374, 8.382]} & \textbf{4.462 [1.989, 6.934]}\\
CIFAR scratch & Predictive entropy & \textbf{14.336 [9.803, 18.869]} & \textbf{15.369 [12.299, 18.440]}\\
\bottomrule
\end{tabular}

\end{table}
\FloatBarrier

\subsection{Shared initial fits and reference policies on custom MNIST}
\label{app:mnist-pairing}
On each MNIST task and seed, all five policies start from identical saved initial weights and predictions.
\crefrange{tab:mnist-pairing-levels}{tab:mnist-pairing-effects} report both test NLL and test accuracy on digits 0--4 across all five arms, including paired contrasts of refit naive against the three zero-refit baselines: mixture wins every metric against every comparator on all five seeds, whereas refit naive resolves no mean-NLL or mean-accuracy gain over random, BALD, or no-refit EPIG (resolving only at the 40-label endpoint against BALD on the noisy task).

\begin{table}[t]
\centering
\scriptsize
\setlength{\tabcolsep}{4pt}
\caption{\textbf{Mixture achieves the lowest NLL and highest accuracy on both custom MNIST tasks.}
Five-seed means from shared initial fits over 0--40 acquisitions on held-out digits 0--4 (NLL in nats, $\downarrow$; accuracy in \%, $\uparrow$; target digits acquired out of 40; paired intervals in \cref{tab:mnist-pairing-effects}).
Bold marks the best arm per task and column.}
\label{tab:mnist-pairing-levels}
\begin{tabular}{llrrrrr}
\toprule
 & & \multicolumn{2}{c}{NLL (nats, $\downarrow$)} & \multicolumn{2}{c}{Accuracy (\%, $\uparrow$)} & \\
\cmidrule(lr){3-4}\cmidrule(lr){5-6}
Task & Acquisition & Average & Final & Average & Final & Target labels\\
\midrule
With artificial noise & Refit EPIG (mixture) & \textbf{0.424} & \textbf{0.149} & \textbf{87.51} & \textbf{96.12} & 31.8\\
 & Refit EPIG (naive, current-marginal KL) & 0.810 & 0.472 & 76.93 & 85.84 & 20.0\\
 & Random & 1.182 & 0.662 & 69.86 & 80.48 & 19.8\\
 & BALD & 0.939 & 0.769 & 71.74 & 77.58 & 19.0\\
 & EPIG (no refits) & 0.842 & 0.621 & 74.20 & 79.88 & 20.2\\
\midrule
Without artificial noise & Refit EPIG (mixture) & \textbf{0.699} & \textbf{0.208} & \textbf{85.48} & \textbf{94.76} & 28.8\\
 & Refit EPIG (naive, current-marginal KL) & 1.164 & 0.681 & 76.32 & 83.84 & 20.8\\
 & Random & 1.732 & 0.968 & 70.17 & 77.18 & 22.4\\
 & BALD & 1.397 & 0.795 & 70.76 & 78.18 & 17.0\\
 & EPIG (no refits) & 1.275 & 0.951 & 72.33 & 77.50 & 17.8\\
\bottomrule
\end{tabular}

\end{table}

\begin{table}[t]
\centering
\scriptsize
\setlength{\tabcolsep}{3pt}
\caption{\textbf{Mixture beats every arm on both MNIST tasks, while refit naive resolves no average gain over zero-refit baselines.}
Paired NLL reduction (nats) and accuracy gain (percentage points, positive favoring the first named arm) over 0--40 acquisitions, with unadjusted 95\% $t$ intervals over five shared-initial-fit seeds (refit vs.\ zero-refit rows are not compute-matched).
Bold marks intervals excluding zero.}
\label{tab:mnist-pairing-effects}
\begin{tabular}{lllrr}
\toprule
Task & Benefit of & Metric & Average [95\% CI] & Final [95\% CI]\\
\midrule
With artificial noise & Mixture over naive & NLL (nats) & $\boldsymbol{+0.386\,[+0.142, +0.630]}$ & $\boldsymbol{+0.322\,[+0.175, +0.470]}$\\
 &  & Accuracy (pp) & $\boldsymbol{+10.58\,[+4.47, +16.69]}$ & $\boldsymbol{+10.28\,[+5.03, +15.53]}$\\
 & Mixture over random & NLL (nats) & $\boldsymbol{+0.758\,[+0.060, +1.456]}$ & $\boldsymbol{+0.513\,[+0.193, +0.833]}$\\
 &  & Accuracy (pp) & $\boldsymbol{+17.64\,[+9.01, +26.28]}$ & $\boldsymbol{+15.64\,[+7.51, +23.77]}$\\
 & Mixture over BALD & NLL (nats) & $\boldsymbol{+0.515\,[+0.325, +0.705]}$ & $\boldsymbol{+0.620\,[+0.325, +0.914]}$\\
 &  & Accuracy (pp) & $\boldsymbol{+15.77\,[+12.10, +19.44]}$ & $\boldsymbol{+18.54\,[+10.93, +26.15]}$\\
 & Mixture over no-refit EPIG & NLL (nats) & $\boldsymbol{+0.417\,[+0.154, +0.681]}$ & $\boldsymbol{+0.472\,[+0.179, +0.765]}$\\
 &  & Accuracy (pp) & $\boldsymbol{+13.30\,[+5.35, +21.25]}$ & $\boldsymbol{+16.24\,[+5.78, +26.70]}$\\
\addlinespace[3pt]
 & Naive over random & NLL (nats) & $+0.372\,[-0.377, +1.121]$ & $+0.191\,[-0.252, +0.633]$\\
 &  & Accuracy (pp) & $+7.06\,[-5.56, +19.68]$ & $+5.36\,[-7.26, +17.98]$\\
 & Naive over BALD & NLL (nats) & $+0.129\,[-0.121, +0.378]$ & $\boldsymbol{+0.297\,[+0.046, +0.549]}$\\
 &  & Accuracy (pp) & $+5.19\,[-0.28, +10.65]$ & $\boldsymbol{+8.26\,[+0.17, +16.35]}$\\
 & Naive over no-refit EPIG & NLL (nats) & $+0.032\,[-0.255, +0.318]$ & $+0.150\,[-0.091, +0.390]$\\
 &  & Accuracy (pp) & $+2.72\,[-5.11, +10.56]$ & $+5.96\,[-3.68, +15.60]$\\
\midrule
Without artificial noise & Mixture over naive & NLL (nats) & $\boldsymbol{+0.465\,[+0.055, +0.874]}$ & $\boldsymbol{+0.473\,[+0.034, +0.912]}$\\
 &  & Accuracy (pp) & $\boldsymbol{+9.16\,[+3.51, +14.81]}$ & $\boldsymbol{+10.92\,[+2.69, +19.15]}$\\
 & Mixture over random & NLL (nats) & $\boldsymbol{+1.033\,[+0.101, +1.965]}$ & $\boldsymbol{+0.760\,[+0.601, +0.920]}$\\
 &  & Accuracy (pp) & $\boldsymbol{+15.31\,[+9.89, +20.72]}$ & $\boldsymbol{+17.58\,[+11.30, +23.86]}$\\
 & Mixture over BALD & NLL (nats) & $\boldsymbol{+0.698\,[+0.403, +0.993]}$ & $\boldsymbol{+0.587\,[+0.326, +0.848]}$\\
 &  & Accuracy (pp) & $\boldsymbol{+14.72\,[+12.06, +17.37]}$ & $\boldsymbol{+16.58\,[+10.52, +22.64]}$\\
 & Mixture over no-refit EPIG & NLL (nats) & $\boldsymbol{+0.575\,[+0.321, +0.830]}$ & $\boldsymbol{+0.743\,[+0.464, +1.022]}$\\
 &  & Accuracy (pp) & $\boldsymbol{+13.14\,[+10.68, +15.61]}$ & $\boldsymbol{+17.26\,[+11.91, +22.61]}$\\
\addlinespace[3pt]
 & Naive over random & NLL (nats) & $+0.568\,[-0.500, +1.636]$ & $+0.287\,[-0.277, +0.851]$\\
 &  & Accuracy (pp) & $+6.15\,[-3.92, +16.21]$ & $+6.66\,[-5.64, +18.96]$\\
 & Naive over BALD & NLL (nats) & $+0.233\,[-0.419, +0.886]$ & $+0.114\,[-0.221, +0.448]$\\
 &  & Accuracy (pp) & $+5.56\,[-2.01, +13.13]$ & $+5.66\,[-3.80, +15.12]$\\
 & Naive over no-refit EPIG & NLL (nats) & $+0.111\,[-0.450, +0.671]$ & $+0.270\,[-0.114, +0.653]$\\
 &  & Accuracy (pp) & $+3.98\,[-1.33, +9.30]$ & $+6.34\,[-3.68, +16.36]$\\
\bottomrule
\end{tabular}

\end{table}

\subsection{Saved-state MNIST drift and selection}
\label{app:mnist-drift}
Across all 400 saved clean-MNIST decision states (five seeds $\times$ 40 rounds along both the mixture and naive policy histories), \cref{tab:mnist-drift} evaluates $s_{\mi}$, $s_{\nv}$, and $\Delta_{\mathrm{KL}}$ on identical pools and refits after verifying the KL gap identity \eqref{eq:identity} and reversal condition \eqref{eq:flip}.
Although pool-wide drift range exceeds the top-two $s_{\mi}$ gap in every state and $\Delta_{\mathrm{KL}}$ correlates positively with $s_{\mi}$ ($0.820/0.792$), drift is 1.5--2$\times$ as large on distractor digits 5--9 as on target digits 0--4, causing naive scoring to pick the pure drift maximizer in $\approx 89\%$ of states and agree with mixture in only $3/200$ and $2/200$ states (constructed-score loss reported; off-policy selections are counterfactual).

\begin{table}[t]
\centering\scriptsize
\caption{\textbf{On saved clean-MNIST states, naive scoring selects the drift maximizer in roughly nine of ten states and the mixture maximizer in 1--1.5\%.}
Means and exploratory, unadjusted 95\% $t$ intervals over five seed averages (40 rounds averaged per seed along the mixture-visited and naive-visited histories, which visit different states; untruncated proportion intervals).}
\label{tab:mnist-drift}
\begin{tabular}{lrr}
\toprule
Diagnostic & Mixture histories & Naive histories\\
\midrule
Naive / drift same choice (\%) & 89.5 [84.4, 94.6] & 89.0 [83.4, 94.6]\\
Naive / mixture same choice (\%) & 1.5 [$-$0.2, 3.2] & 1.0 [$-$0.7, 2.7]\\
Drift / mixture rank correlation & 0.820 [0.804, 0.837] & 0.792 [0.770, 0.814]\\
Mixture top-two gap (nats) & 0.005 [0.005, 0.006] & 0.006 [0.005, 0.007]\\
Drift range over candidates (nats) & 1.036 [0.778, 1.293] & 1.047 [0.756, 1.337]\\
Mixture-score loss of naive choice (nats) & 0.050 [0.044, 0.057] & 0.079 [0.062, 0.096]\\
Mixture target-digit choices (\%) & 72.0 [70.6, 73.4] & 76.0 [61.7, 90.3]\\
Naive target-digit choices (\%) & 34.5 [25.3, 43.7] & 52.0 [46.0, 58.0]\\
Drift target-digit choices (\%) & 30.5 [21.9, 39.1] & 51.5 [45.1, 57.9]\\
Mean drift at digits 0--4 (nats) & 0.074 [0.063, 0.084] & 0.101 [0.074, 0.128]\\
Mean drift at digits 5--9 (nats) & 0.153 [0.125, 0.181] & 0.151 [0.118, 0.185]\\
\bottomrule
\end{tabular}

\end{table}
\FloatBarrier

\subsection{CIFAR-10 refit EPIG: entropy versus KL scoring}
\label{app:refit-entropy}
\label{app:refit-entropy-diagnostics}
\begin{figure}[htbp]
\centering
\includegraphics[width=\linewidth]{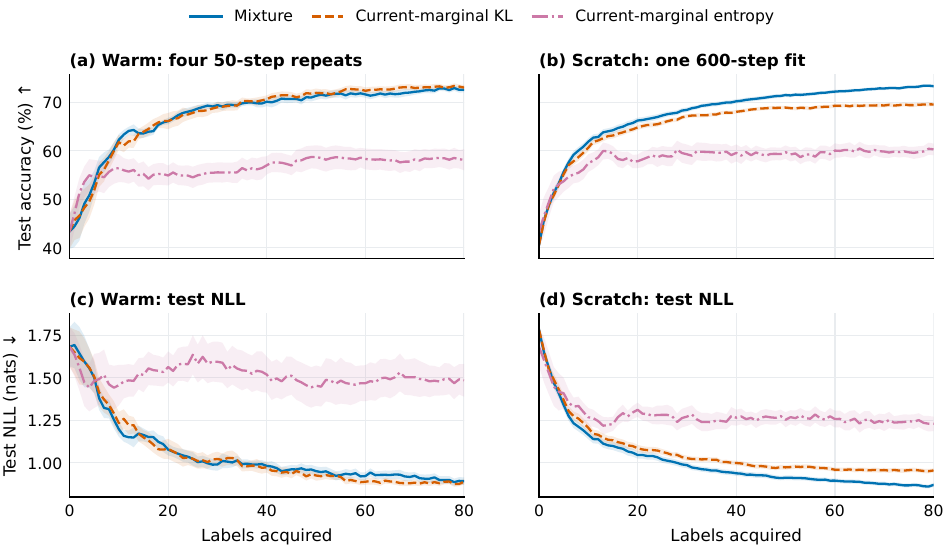}
\caption{\textbf{Current-marginal entropy reduction trails both KL scores under warm-start and scratch CIFAR-10 refits.}
Target-side CIFAR-10 refit EPIG evaluated on cats, deer, and dogs over 0--80 acquisitions after 20 initial labels (frozen ResNet18 features; mean $\pm1$ SE over ten seeds, or 70 for scratch mixture and current-marginal KL in b,d).
\textbf{(a,b)} \emph{Test accuracy (\%, $\uparrow$)} and \textbf{(c,d)} \emph{test NLL (nats, $\downarrow$)} for warm (four 50-step) and scratch (one 600-step) refits.}
\label{fig:refit-entropy-cifar}
\end{figure}

Under the CIFAR-10 protocol of \cref{app:image-protocol}, \cref{fig:refit-entropy-cifar} and \crefrange{tab:refit-entropy-levels}{tab:refit-entropy-effects} compare mixture MI, current-marginal KL, and unclipped current-marginal entropy reduction $s_{\nv}^{H}=s_{\mi}+\Delta_H$ \eqref{eq:entropy-offset} using exact ten-class sums (isolating the functional without quadrature approximation; warm and scratch recipes differ in both initialization and refit steps).
On all ten paired seeds under both recipes, $s_{\nv}^{H}$ trails both KL scores on mean and final accuracy (and on NLL in 9/10 or 10/10 seeds).

\begin{table}[htbp]
\centering\small
\caption{\textbf{Within each CIFAR-10 refit recipe, current-marginal entropy trails both KL scores on all four summaries.}
Means over 70 seeds (scratch mixture and current-marginal KL) or ten seeds (all other rows) over 0--80 acquisitions (paired intervals in \cref{tab:refit-entropy-effects} and \cref{tab:headline}).
Bold marks the best mean per block and column at printed precision.}
\label{tab:refit-entropy-levels}
\begin{tabular}{llrrrrr}
\toprule
 & & & \multicolumn{2}{c}{Accuracy (\%)} & \multicolumn{2}{c}{NLL (nats)}\\
Refit & Score & Seeds & Average & Final @ 80 & Average & Final @ 80\\
\midrule
Warm & Mixture & 10 & 67.70 & 72.60 & 1.046 & 0.891\\
Warm & Current-marginal KL & 10 & \textbf{67.90} & \textbf{73.04} & \textbf{1.035} & \textbf{0.889}\\
Warm & Current-marginal entropy & 10 & 56.53 & 58.15 & 1.512 & 1.485\\
Scratch & Mixture & 70 & \textbf{67.95} & \textbf{73.32} & \textbf{1.005} & \textbf{0.869}\\
Scratch & Current-marginal KL & 70 & 65.82 & 69.55 & 1.060 & 0.954\\
Scratch & Current-marginal entropy & 10 & 58.54 & 60.29 & 1.278 & 1.229\\
\bottomrule
\end{tabular}

\end{table}

\begin{table}[htbp]
\centering\small
\setlength{\tabcolsep}{3.5pt}
\caption{\textbf{Every CIFAR-10 entropy-minus-KL interval excludes zero in favor of KL scoring.}
Paired differences ($s_{\nv}^H$ minus each KL score under the same refit recipe; positive accuracy pp or negative NLL nats favors entropy) with unadjusted 95\% $t$ intervals over the ten shared seeds.
Bold marks intervals excluding zero.}
\label{tab:refit-entropy-effects}
\begin{tabular}{lllrr}
\toprule
Refit & Contrast & Metric & Average & Final @ 80\\
\midrule
Warm & Entropy $-$ Mixture & Accuracy & \textbf{$\boldsymbol{-}$11.17 [$\boldsymbol{-}$15.95, $\boldsymbol{-}$6.40]} & \textbf{$\boldsymbol{-}$14.45 [$\boldsymbol{-}$19.97, $\boldsymbol{-}$8.94]}\\
Warm & Entropy $-$ Mixture & NLL & \textbf{+0.467 [0.226, 0.708]} & \textbf{+0.594 [0.347, 0.841]}\\
Warm & Entropy $-$ Current KL & Accuracy & \textbf{$\boldsymbol{-}$11.37 [$\boldsymbol{-}$16.16, $\boldsymbol{-}$6.59]} & \textbf{$\boldsymbol{-}$14.89 [$\boldsymbol{-}$20.17, $\boldsymbol{-}$9.62]}\\
Warm & Entropy $-$ Current KL & NLL & \textbf{+0.477 [0.224, 0.730]} & \textbf{+0.597 [0.362, 0.831]}\\
Scratch & Entropy $-$ Mixture & Accuracy & \textbf{$\boldsymbol{-}$9.22 [$\boldsymbol{-}$12.36, $\boldsymbol{-}$6.07]} & \textbf{$\boldsymbol{-}$12.88 [$\boldsymbol{-}$15.64, $\boldsymbol{-}$10.13]}\\
Scratch & Entropy $-$ Mixture & NLL & \textbf{+0.266 [0.160, 0.373]} & \textbf{+0.351 [0.241, 0.460]}\\
Scratch & Entropy $-$ Current KL & Accuracy & \textbf{$\boldsymbol{-}$7.62 [$\boldsymbol{-}$11.07, $\boldsymbol{-}$4.18]} & \textbf{$\boldsymbol{-}$9.56 [$\boldsymbol{-}$13.31, $\boldsymbol{-}$5.82]}\\
Scratch & Entropy $-$ Current KL & NLL & \textbf{+0.224 [0.122, 0.327]} & \textbf{+0.285 [0.155, 0.414]}\\
\bottomrule
\end{tabular}

\end{table}

Two fixed-state diagnostics corroborate this functional mismatch.
On the synthetic predictive-joint setup of \cref{app:joint-accuracy} (five seeds, 120 candidates, verified on a second 200,000-draw bank), replacing mixture MI by unclipped $s_{\nv}^H$ cuts Spearman correlation with reference EPIG by $-0.443$\ci{0.141} (ensembles) and $-0.675$\ci{0.095} (dropout), though single-step top-one reference-MI loss is unresolved ($0.00039$\ci{0.00071} and $0.01026$\ci{0.01315} nats).
Similarly, across 15 saved warm-CIFAR states re-evaluated on CPU (50 targets and 2,048 random candidates per state across three seeds), $s_{\nv}^H$ rarely matches either KL score's top pick or top-20 set.

\subsection{Drift-only acquisition and a null-refit reference}
\label{app:cifar-drift}
Under the warm-start CIFAR-10 recipe (sharing mixture and current-KL trajectories with \cref{app:refit-entropy}), \cref{tab:refit-entropy-drift} adds two diagnostic controls: acquiring directly by the marginal drift $\Delta_{\mathrm{KL}}$ alone, and \emph{null-refit KL}.
Null-refit KL tests whether naive KL's drift merely reflects extra optimization steps on the observed training set rather than conditioning on a hypothetical label: it replaces the pre-update predictive $p_0$ inside expected KL with the average of four matched 50-step continuations trained on the observed labels alone (implemented via a zero-weight dummy example so minibatch size and random streams match the label-conditioned refits, adding 200 null refits to the 2,000 label-conditioned refits per round).
Acquiring by $\Delta_{\mathrm{KL}}$ alone beats random by $13.06$\ci{5.64} accuracy points (10/10 seeds) while trailing mixture by $3.36$\ci{2.01} points (mean NLL unresolved; final NLL favors mixture), confirming that warm-start drift carries target-aligned signal without matching information scoring; null-refit KL resolves no change against either KL score.

\begin{table}[htbp]
\centering\small
\setlength{\tabcolsep}{3.5pt}
\caption{\textbf{Drift-only acquisition beats random and trails mixture, while null-refit KL resolves no change.}
Paired CIFAR-10 warm-refit contrasts over 0--80 acquisitions (first minus second; positive accuracy pp or negative NLL nats favors first), with unadjusted 95\% $t$ intervals over ten seeds.
Bold marks intervals excluding zero.}
\label{tab:refit-entropy-drift}
\begin{tabular}{lllrr}
\toprule
Refit & Contrast & Metric & Average & Final @ 80\\
\midrule
Warm & Drift $-$ Random & Accuracy & \textbf{+13.06 [7.42, 18.70]} & \textbf{+8.12 [2.75, 13.50]}\\
Warm & Drift $-$ Random & NLL & \textbf{$\boldsymbol{-}$0.449 [$\boldsymbol{-}$0.671, $\boldsymbol{-}$0.226]} & \textbf{$\boldsymbol{-}$0.316 [$\boldsymbol{-}$0.519, $\boldsymbol{-}$0.113]}\\
Warm & Drift $-$ Mixture & Accuracy & \textbf{$\boldsymbol{-}$3.36 [$\boldsymbol{-}$5.37, $\boldsymbol{-}$1.35]} & \textbf{$\boldsymbol{-}$6.42 [$\boldsymbol{-}$8.60, $\boldsymbol{-}$4.25]}\\
Warm & Drift $-$ Mixture & NLL & +0.061 [$-$0.011, 0.133] & \textbf{+0.163 [0.097, 0.228]}\\
Warm & Null KL $-$ Current KL & Accuracy & $-$0.37 [$-$3.23, 2.48] & $-$0.15 [$-$2.07, 1.77]\\
Warm & Null KL $-$ Current KL & NLL & $-$0.006 [$-$0.106, 0.095] & +0.009 [$-$0.045, 0.063]\\
\bottomrule
\end{tabular}

\end{table}

\FloatBarrier
\section{Gene-screening details}
\label{app:gene}

\subsection{Lookahead construction and sample budget}
\label{app:gene-method}
Each GeneDisco fantasy dataset is generated from a sampled function of the current MC-dropout MLP (joint masks across genes) and warm-started from the current weights: ``High response + diversity'' selects 20 genes via DiscoBAX's noisy expected-maximum rule (following the released DiscoBAX implementation), while ``100 random genes'' conditions jointly on 100 random unlabeled genes in a single refit.
Every score uses $JK+M=400$ unit-variance Gaussian density components per candidate ($K=20$ joint-dropout means per refit): mixture KL uses $J=20$ refits with $M=0$ separate current-model density components (drawing an auxiliary current-model bank only to bracket the quadrature range), naive KL uses $J\in\{19,10\}$ refits against $M\in\{20,200\}$ current-model components, and unclipped naive entropy uses $J=19, M=20$; random streams are re-seeded per seed and round.
Top-1\% hit clusters are defined per assay by a fixed 20-component GMM on 20-D feature PCA.

\subsection{Numerical integration and the choice of score functional}
\label{app:gene-integration}
For gene $x$, $J=20$ refits with $K=20$ means define $q_{x,j}(z)=K^{-1}\sum_{k=1}^K\mathcal N(z;\mu_{jk}(x),1)$ and $\qbar_x(z)=J^{-1}\sum_{j=1}^J q_{x,j}(z)$.
For any unit-variance Gaussian mixture $g(z)=L^{-1}\sum_{\ell=1}^L\mathcal N(z;\mu_\ell,1)$, exact differential entropy is $-\int g(z)\log g(z)\,dz$, whereas the \emph{component-mean proxy} (used in the released DiscoBAX code) skips integrating over observation noise and evaluates $-\log g$ only at the predicted component means, $-L^{-1}\sum_{\ell=1}^L\log g(\mu_\ell)$.
\providecommand{\GDQuadRuns}{}\renewcommand{\GDQuadRuns}{2,400}
\providecommand{\GDQuadReplay}{}\renewcommand{\GDQuadReplay}{0}
\providecommand{\GDQuadMaxDiff}{}\renewcommand{\GDQuadMaxDiff}{$2.03\times10^{-9}$}
\providecommand{\GDQuadTopChanged}{}\renewcommand{\GDQuadTopChanged}{0}
\providecommand{\GDQuadMass}{}\renewcommand{\GDQuadMass}{$6.22\times10^{-15}$}
We integrate 1D mixtures with 128-node Gauss--Legendre quadrature; across all \GDQuadRuns{} equal-sample runs, doubling to 256 nodes shifts scores by at most \GDQuadMaxDiff{} nats and flips zero top-32 choices (whereas 512-draw antithetic Monte Carlo yields only $0.727/0.819$ repeat top-32 overlap on a 24-state pilot).
\cref{tab:gene-integration} shows on that 24-state fixed-bank pilot (400-component marginals for both $m_x$ and $\qbar_x$) that 256-node quadrature closely matches the component-mean proxy within both mixture MI and current-marginal entropy reduction $s_{\nv}^H$ \eqref{eq:entropy-offset}, whereas switching between expected KL $s_{\nv}$ (where $s_{\nv}-s_{\mi}\geq 0$ everywhere) and $s_{\nv}^H$ (where $s_{\nv}^H-s_{\mi}<0$ on $68.8\%$ and $57.7\%$ of candidates) substantially alters rankings.

\begin{table}[htbp]
\centering
\small
\setlength{\tabcolsep}{4pt}
\caption{\textbf{Changing the naive score functional alters gene rankings far more than replacing the component-mean proxy by quadrature.}
Descriptive 24-state fixed-bank pilot (400-component marginals; averaged within then across three seeds): Spearman correlation $\rho$ and shared top-32 fraction $O_{32}$ between 256-node quadrature (``integrated'') and component-mean evaluation (``proxy'').}
\label{tab:gene-integration}
\begin{tabular}{lrrrr}
\toprule
& \multicolumn{2}{c}{\begin{tabular}[b]{@{}c@{}}High response\\+ diversity\end{tabular}} & \multicolumn{2}{c}{\begin{tabular}[b]{@{}c@{}}100 random\\genes\end{tabular}} \\
\cmidrule(lr){2-3}\cmidrule(lr){4-5}
Comparison & $\rho$ & $O_{32}$ & $\rho$ & $O_{32}$ \\
\midrule
Mixture KL vs mixture proxy & $0.997$ & $0.979$ & $0.999$ & $0.979$ \\
Naive entropy vs current proxy & $0.997$ & $0.906$ & $0.997$ & $0.911$ \\
Naive KL vs naive entropy & $-0.065$ & $0.328$ & $0.196$ & $0.474$ \\
Mixture KL vs naive KL & $0.774$ & $0.552$ & $0.749$ & $0.711$ \\
\bottomrule
\end{tabular}

\end{table}

\subsection{Equal-sample gene-screening study: all outcomes}
\label{app:gene-matched}
\begin{figure}[htbp]
\centering
\includegraphics[width=\linewidth]{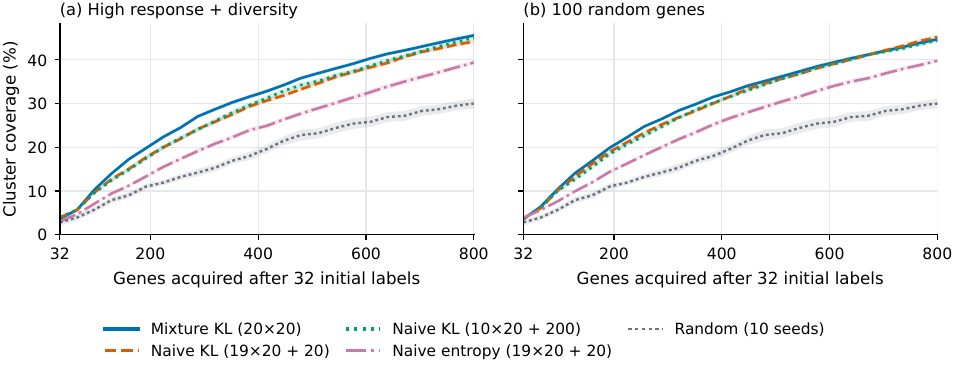}
\caption{\textbf{20-cluster coverage trajectories: naive entropy trails throughout while KL arms remain within roughly three percentage points.}
Mean coverage (\%, $\uparrow$, $\pm1$ SE over 60 five-assay seed blocks; dotted gray: ten-seed random baseline) at 400 samples/score; paired KL differences appear in \cref{fig:gene-curves}e,f.}
\label{fig:gene-coverage}
\end{figure}

\begin{figure}[htbp]
\centering
\includegraphics[width=\linewidth]{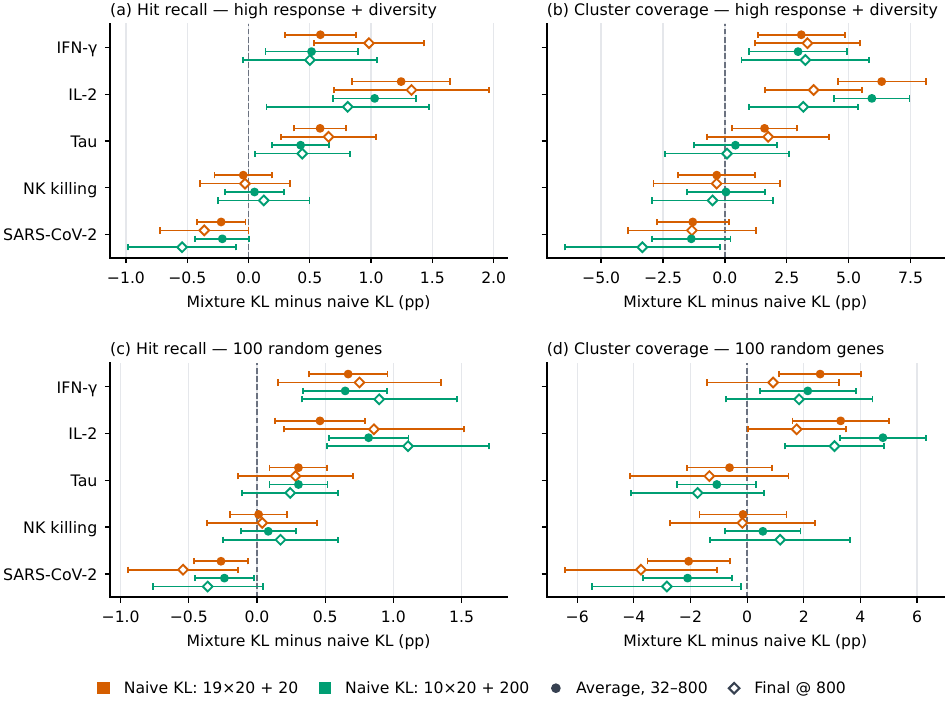}
\caption{\textbf{Per-assay naive-KL contrasts: gains concentrate on IL-2 and IFN-$\gamma$, while SARS-CoV-2 reverses.}
Mixture KL ($20\times20$) minus $19\times20+20$ (orange) or $10\times20+200$ (green) naive KL in percentage points (circles: Average, diamonds: Final; paired 95\% $t$ CIs over 60 seeds per assay; entropy contrasts in \crefrange{tab:gene-matched-discobax}{tab:gene-matched-epig}).}
\label{fig:gene-assays}
\end{figure}

\crefrange{tab:gene-matched-levels}{tab:gene-matched-effects} and \cref{fig:gene-coverage} report pooled 60-seed levels, contrasts, and coverage trajectories over 32--800 acquired genes at 400 density samples per score; \crefrange{tab:gene-matched-discobax}{tab:gene-matched-epig} and \cref{fig:gene-assays} give per-assay breakdowns.
Across the 25 rounds of the $19\times 20+20$ naive-KL runs, $\Delta_{\mathrm{KL}}$ correlates $+0.34$ (high-response/diversity) and $+0.30$ (random genes) with $s_{\mi}$, while naive and mixture share $34\%$ and $37\%$ of top-32 picks.
Every resolved contrast against mixture KL occurs on SARS-CoV-2 (\crefrange{tab:gene-matched-discobax}{tab:gene-matched-epig}), where 19-refit naive leads on mean recall under both constructions and on all four random-gene summaries, 10-refit naive leads on random-gene averages and both final coverages (plus diversity final recall), and naive entropy leads on random-gene recall.
NK killing and random-gene tau coverage show unresolved negative point estimates, while 10-refit beats 19-refit naive on final diversity recall by $0.25$\ci{0.23} points.

\begin{table}[htbp]
\centering
\scriptsize
\setlength{\tabcolsep}{4pt}
\caption{\textbf{Mixture KL achieves the highest average recall and coverage under both constructions, and naive entropy the lowest on every summary.}
Mean top-1\% hit recall and 20-cluster coverage (\%, $\uparrow$; 32--800 Average and 800-gene Final) over 60 seed blocks of five fixed assays at 400 density samples/score (paired intervals in \cref{tab:gene-matched-effects}).
Bold marks the highest mean per construction and column.}
\label{tab:gene-matched-levels}
\begin{tabular}{llrrrr}
\toprule
 & & \multicolumn{2}{c}{Hit recall (\%)} & \multicolumn{2}{c}{Cluster coverage (\%)}\\
\cmidrule(lr){3-4}\cmidrule(lr){5-6}
Construction & Scoring rule & Average & Final & Average & Final\\
\midrule
High response + diversity & Mixture KL, $20\times20$ & \textbf{5.00} & \textbf{8.50} & \textbf{30.35} & \textbf{45.58}\\
 & Naive KL, $19\times20+20$ & 4.57 & 7.98 & 28.47 & 44.18\\
 & Naive KL, $10\times20+200$ & 4.64 & 8.23 & 28.75 & 45.05\\
 & Naive entropy, $19\times20+20$ & 3.83 & 6.97 & 23.68 & 39.37\\
\midrule
100 random genes & Mixture KL, $20\times20$ & \textbf{4.95} & \textbf{8.45} & \textbf{29.95} & 44.70\\
 & Naive KL, $19\times20+20$ & 4.72 & 8.17 & 29.34 & \textbf{45.22}\\
 & Naive KL, $10\times20+200$ & 4.63 & 8.04 & 29.08 & 44.40\\
 & Naive entropy, $19\times20+20$ & 4.00 & 7.03 & 24.73 & 39.78\\
\bottomrule
\end{tabular}

\end{table}

\begin{table}[htbp]
\centering
\scriptsize
\setlength{\tabcolsep}{3.5pt}
\caption{\textbf{Mixture KL beats both naive-KL splits on recall, resolves four of eight naive-KL coverage contrasts, and beats naive entropy on every contrast.}
Paired differences (percentage points, positive favoring the first arm; $J\times20+M$ denotes $J$ refits $\times 20$ plus $M$ current samples) with unadjusted 95\% $t$ intervals over 60 five-assay seed blocks.
Bold marks intervals excluding zero.}
\label{tab:gene-matched-effects}
\begin{tabular}{llrr}
\toprule
Contrast & Outcome & Average, 32--800 & Final @ 800\\
\midrule
\multicolumn{4}{l}{\textit{High response + diversity}}\\
Mixture KL $-$ naive KL ($19\times20+20$) & Hit recall & $\boldsymbol{+0.43\,[+0.30, +0.56]}$ & $\boldsymbol{+0.51\,[+0.30, +0.73]}$\\
 & Cluster coverage & $\boldsymbol{+1.88\,[+1.12, +2.63]}$ & $\boldsymbol{+1.40\,[+0.45, +2.35]}$\\
\addlinespace[2pt]
Mixture KL $-$ naive KL ($10\times20+200$) & Hit recall & $\boldsymbol{+0.36\,[+0.23, +0.49]}$ & $\boldsymbol{+0.27\,[+0.08, +0.45]}$\\
 & Cluster coverage & $\boldsymbol{+1.60\,[+0.84, +2.36]}$ & $+0.53\,[-0.54, +1.60]$\\
\addlinespace[2pt]
Naive KL ($19\times20+20$) $-$ naive KL ($10\times20+200$) & Hit recall & $-0.07\,[-0.21, +0.07]$ & $\boldsymbol{-0.25\,[-0.47, -0.02]}$\\
 & Cluster coverage & $-0.28\,[-1.14, +0.58]$ & $-0.87\,[-2.12, +0.38]$\\
\addlinespace[2pt]
Mixture KL $-$ naive entropy ($19\times20+20$) & Hit recall & $\boldsymbol{+1.17\,[+1.00, +1.34]}$ & $\boldsymbol{+1.53\,[+1.26, +1.81]}$\\
 & Cluster coverage & $\boldsymbol{+6.67\,[+5.78, +7.56]}$ & $\boldsymbol{+6.22\,[+4.97, +7.46]}$\\
\addlinespace[2pt]
Naive KL $-$ naive entropy (both $19\times20+20$) & Hit recall & $\boldsymbol{+0.74\,[+0.55, +0.93]}$ & $\boldsymbol{+1.02\,[+0.71, +1.33]}$\\
 & Cluster coverage & $\boldsymbol{+4.80\,[+3.72, +5.87]}$ & $\boldsymbol{+4.82\,[+3.42, +6.21]}$\\
\addlinespace[4pt]
\multicolumn{4}{l}{\textit{100 random genes}}\\
Mixture KL $-$ naive KL ($19\times20+20$) & Hit recall & $\boldsymbol{+0.24\,[+0.12, +0.35]}$ & $\boldsymbol{+0.28\,[+0.06, +0.50]}$\\
 & Cluster coverage & $+0.61\,[-0.05, +1.27]$ & $-0.52\,[-1.57, +0.53]$\\
\addlinespace[2pt]
Mixture KL $-$ naive KL ($10\times20+200$) & Hit recall & $\boldsymbol{+0.32\,[+0.21, +0.43]}$ & $\boldsymbol{+0.41\,[+0.21, +0.61]}$\\
 & Cluster coverage & $\boldsymbol{+0.86\,[+0.16, +1.56]}$ & $+0.30\,[-0.71, +1.31]$\\
\addlinespace[2pt]
Naive KL ($19\times20+20$) $-$ naive KL ($10\times20+200$) & Hit recall & $+0.09\,[-0.02, +0.19]$ & $+0.13\,[-0.08, +0.34]$\\
 & Cluster coverage & $+0.25\,[-0.38, +0.88]$ & $+0.82\,[-0.26, +1.89]$\\
\addlinespace[2pt]
Mixture KL $-$ naive entropy ($19\times20+20$) & Hit recall & $\boldsymbol{+0.96\,[+0.81, +1.10]}$ & $\boldsymbol{+1.42\,[+1.15, +1.69]}$\\
 & Cluster coverage & $\boldsymbol{+5.22\,[+4.46, +5.98]}$ & $\boldsymbol{+4.92\,[+3.81, +6.02]}$\\
\addlinespace[2pt]
Naive KL $-$ naive entropy (both $19\times20+20$) & Hit recall & $\boldsymbol{+0.72\,[+0.56, +0.88]}$ & $\boldsymbol{+1.14\,[+0.86, +1.42]}$\\
 & Cluster coverage & $\boldsymbol{+4.61\,[+3.72, +5.50]}$ & $\boldsymbol{+5.43\,[+4.15, +6.71]}$\\
\bottomrule
\end{tabular}

\end{table}

\begin{table}[htbp]
\centering
\scriptsize
\caption{\textbf{High-response/diversity per-assay contrasts: mixture KL gains recall on IFN-$\gamma$, IL-2, and tau, and reverses on SARS-CoV-2.}
Mixture KL ($20\times20$) minus each 400-sample naive arm (percentage points, positive favors mixture; mean over unadjusted paired 95\% $t$ CI across 60 seeds per assay).
Bold marks intervals excluding zero.}
\label{tab:gene-matched-discobax}
\setlength{\tabcolsep}{2pt}
\begin{tabular}{llrrrrrr}
\toprule
 & & \multicolumn{2}{c}{$-$ naive KL, $19\times20+20$} & \multicolumn{2}{c}{$-$ naive KL, $10\times20+200$} & \multicolumn{2}{c}{$-$ naive entropy, $19\times20+20$}\\
\cmidrule(lr){3-4}\cmidrule(lr){5-6}\cmidrule(lr){7-8}
Assay & Outcome & Average & Final & Average & Final & Average & Final\\
\midrule
IFN-$\gamma$ & Recall & \begin{tabular}[t]{@{}r@{}}$\boldsymbol{+0.59}$\\[-1pt]$\boldsymbol{[+0.30, +0.88]}$\end{tabular} & \begin{tabular}[t]{@{}r@{}}$\boldsymbol{+0.98}$\\[-1pt]$\boldsymbol{[+0.53, +1.43]}$\end{tabular} & \begin{tabular}[t]{@{}r@{}}$\boldsymbol{+0.51}$\\[-1pt]$\boldsymbol{[+0.14, +0.89]}$\end{tabular} & \begin{tabular}[t]{@{}r@{}}$+0.50$\\[-1pt]$[-0.04, +1.05]$\end{tabular} & \begin{tabular}[t]{@{}r@{}}$\boldsymbol{+1.62}$\\[-1pt]$\boldsymbol{[+1.24, +2.00]}$\end{tabular} & \begin{tabular}[t]{@{}r@{}}$\boldsymbol{+2.55}$\\[-1pt]$\boldsymbol{[+1.93, +3.18]}$\end{tabular}\\
 & Coverage & \begin{tabular}[t]{@{}r@{}}$\boldsymbol{+3.09}$\\[-1pt]$\boldsymbol{[+1.34, +4.84]}$\end{tabular} & \begin{tabular}[t]{@{}r@{}}$\boldsymbol{+3.33}$\\[-1pt]$\boldsymbol{[+1.21, +5.46]}$\end{tabular} & \begin{tabular}[t]{@{}r@{}}$\boldsymbol{+2.95}$\\[-1pt]$\boldsymbol{[+0.98, +4.93]}$\end{tabular} & \begin{tabular}[t]{@{}r@{}}$\boldsymbol{+3.25}$\\[-1pt]$\boldsymbol{[+0.67, +5.83]}$\end{tabular} & \begin{tabular}[t]{@{}r@{}}$\boldsymbol{+8.45}$\\[-1pt]$\boldsymbol{[+6.34, +10.56]}$\end{tabular} & \begin{tabular}[t]{@{}r@{}}$\boldsymbol{+9.75}$\\[-1pt]$\boldsymbol{[+6.76, +12.74]}$\end{tabular}\\
\addlinespace[2pt]
IL-2 & Recall & \begin{tabular}[t]{@{}r@{}}$\boldsymbol{+1.24}$\\[-1pt]$\boldsymbol{[+0.84, +1.65]}$\end{tabular} & \begin{tabular}[t]{@{}r@{}}$\boldsymbol{+1.33}$\\[-1pt]$\boldsymbol{[+0.70, +1.96]}$\end{tabular} & \begin{tabular}[t]{@{}r@{}}$\boldsymbol{+1.03}$\\[-1pt]$\boldsymbol{[+0.69, +1.37]}$\end{tabular} & \begin{tabular}[t]{@{}r@{}}$\boldsymbol{+0.81}$\\[-1pt]$\boldsymbol{[+0.15, +1.47]}$\end{tabular} & \begin{tabular}[t]{@{}r@{}}$\boldsymbol{+3.59}$\\[-1pt]$\boldsymbol{[+3.07, +4.10]}$\end{tabular} & \begin{tabular}[t]{@{}r@{}}$\boldsymbol{+4.62}$\\[-1pt]$\boldsymbol{[+3.70, +5.55]}$\end{tabular}\\
 & Coverage & \begin{tabular}[t]{@{}r@{}}$\boldsymbol{+6.33}$\\[-1pt]$\boldsymbol{[+4.56, +8.11]}$\end{tabular} & \begin{tabular}[t]{@{}r@{}}$\boldsymbol{+3.58}$\\[-1pt]$\boldsymbol{[+1.62, +5.55]}$\end{tabular} & \begin{tabular}[t]{@{}r@{}}$\boldsymbol{+5.94}$\\[-1pt]$\boldsymbol{[+4.42, +7.46]}$\end{tabular} & \begin{tabular}[t]{@{}r@{}}$\boldsymbol{+3.17}$\\[-1pt]$\boldsymbol{[+0.96, +5.37]}$\end{tabular} & \begin{tabular}[t]{@{}r@{}}$\boldsymbol{+19.00}$\\[-1pt]$\boldsymbol{[+16.73, +21.28]}$\end{tabular} & \begin{tabular}[t]{@{}r@{}}$\boldsymbol{+14.17}$\\[-1pt]$\boldsymbol{[+11.20, +17.13]}$\end{tabular}\\
\addlinespace[2pt]
Tau & Recall & \begin{tabular}[t]{@{}r@{}}$\boldsymbol{+0.58}$\\[-1pt]$\boldsymbol{[+0.37, +0.80]}$\end{tabular} & \begin{tabular}[t]{@{}r@{}}$\boldsymbol{+0.65}$\\[-1pt]$\boldsymbol{[+0.26, +1.04]}$\end{tabular} & \begin{tabular}[t]{@{}r@{}}$\boldsymbol{+0.43}$\\[-1pt]$\boldsymbol{[+0.19, +0.66]}$\end{tabular} & \begin{tabular}[t]{@{}r@{}}$\boldsymbol{+0.44}$\\[-1pt]$\boldsymbol{[+0.05, +0.83]}$\end{tabular} & \begin{tabular}[t]{@{}r@{}}$\boldsymbol{+0.52}$\\[-1pt]$\boldsymbol{[+0.27, +0.76]}$\end{tabular} & \begin{tabular}[t]{@{}r@{}}$\boldsymbol{+0.55}$\\[-1pt]$\boldsymbol{[+0.10, +0.99]}$\end{tabular}\\
 & Coverage & \begin{tabular}[t]{@{}r@{}}$\boldsymbol{+1.60}$\\[-1pt]$\boldsymbol{[+0.29, +2.91]}$\end{tabular} & \begin{tabular}[t]{@{}r@{}}$+1.75$\\[-1pt]$[-0.72, +4.22]$\end{tabular} & \begin{tabular}[t]{@{}r@{}}$+0.43$\\[-1pt]$[-1.26, +2.11]$\end{tabular} & \begin{tabular}[t]{@{}r@{}}$+0.08$\\[-1pt]$[-2.43, +2.59]$\end{tabular} & \begin{tabular}[t]{@{}r@{}}$\boldsymbol{+3.59}$\\[-1pt]$\boldsymbol{[+2.07, +5.11]}$\end{tabular} & \begin{tabular}[t]{@{}r@{}}$\boldsymbol{+4.75}$\\[-1pt]$\boldsymbol{[+2.23, +7.27]}$\end{tabular}\\
\addlinespace[2pt]
NK killing & Recall & \begin{tabular}[t]{@{}r@{}}$-0.04$\\[-1pt]$[-0.28, +0.19]$\end{tabular} & \begin{tabular}[t]{@{}r@{}}$-0.03$\\[-1pt]$[-0.40, +0.34]$\end{tabular} & \begin{tabular}[t]{@{}r@{}}$+0.05$\\[-1pt]$[-0.19, +0.29]$\end{tabular} & \begin{tabular}[t]{@{}r@{}}$+0.12$\\[-1pt]$[-0.25, +0.50]$\end{tabular} & \begin{tabular}[t]{@{}r@{}}$\boldsymbol{+0.29}$\\[-1pt]$\boldsymbol{[+0.01, +0.56]}$\end{tabular} & \begin{tabular}[t]{@{}r@{}}$+0.34$\\[-1pt]$[-0.11, +0.80]$\end{tabular}\\
 & Coverage & \begin{tabular}[t]{@{}r@{}}$-0.33$\\[-1pt]$[-1.89, +1.23]$\end{tabular} & \begin{tabular}[t]{@{}r@{}}$-0.33$\\[-1pt]$[-2.88, +2.22]$\end{tabular} & \begin{tabular}[t]{@{}r@{}}$+0.04$\\[-1pt]$[-1.53, +1.62]$\end{tabular} & \begin{tabular}[t]{@{}r@{}}$-0.50$\\[-1pt]$[-2.93, +1.93]$\end{tabular} & \begin{tabular}[t]{@{}r@{}}$\boldsymbol{+2.04}$\\[-1pt]$\boldsymbol{[+0.13, +3.94]}$\end{tabular} & \begin{tabular}[t]{@{}r@{}}$+1.17$\\[-1pt]$[-1.65, +3.98]$\end{tabular}\\
\addlinespace[2pt]
SARS-CoV-2 & Recall & \begin{tabular}[t]{@{}r@{}}$\boldsymbol{-0.22}$\\[-1pt]$\boldsymbol{[-0.42, -0.03]}$\end{tabular} & \begin{tabular}[t]{@{}r@{}}$-0.36$\\[-1pt]$[-0.72, +0.00]$\end{tabular} & \begin{tabular}[t]{@{}r@{}}$-0.21$\\[-1pt]$[-0.43, +0.01]$\end{tabular} & \begin{tabular}[t]{@{}r@{}}$\boldsymbol{-0.54}$\\[-1pt]$\boldsymbol{[-0.98, -0.10]}$\end{tabular} & \begin{tabular}[t]{@{}r@{}}$-0.16$\\[-1pt]$[-0.38, +0.06]$\end{tabular} & \begin{tabular}[t]{@{}r@{}}$-0.40$\\[-1pt]$[-0.83, +0.02]$\end{tabular}\\
 & Coverage & \begin{tabular}[t]{@{}r@{}}$-1.30$\\[-1pt]$[-2.75, +0.15]$\end{tabular} & \begin{tabular}[t]{@{}r@{}}$-1.33$\\[-1pt]$[-3.93, +1.26]$\end{tabular} & \begin{tabular}[t]{@{}r@{}}$-1.36$\\[-1pt]$[-2.94, +0.22]$\end{tabular} & \begin{tabular}[t]{@{}r@{}}$\boldsymbol{-3.33}$\\[-1pt]$\boldsymbol{[-6.47, -0.20]}$\end{tabular} & \begin{tabular}[t]{@{}r@{}}$+0.30$\\[-1pt]$[-1.25, +1.84]$\end{tabular} & \begin{tabular}[t]{@{}r@{}}$+1.25$\\[-1pt]$[-1.52, +4.02]$\end{tabular}\\
\bottomrule
\end{tabular}

\end{table}

\begin{table}[htbp]
\centering
\scriptsize
\caption{\textbf{100-random-gene per-assay contrasts: mixture KL gains on IFN-$\gamma$, IL-2, and tau recall, and reverses on SARS-CoV-2.}
Conventions follow \cref{tab:gene-matched-discobax}.}
\label{tab:gene-matched-epig}
\setlength{\tabcolsep}{2pt}
\begin{tabular}{llrrrrrr}
\toprule
 & & \multicolumn{2}{c}{$-$ naive KL, $19\times20+20$} & \multicolumn{2}{c}{$-$ naive KL, $10\times20+200$} & \multicolumn{2}{c}{$-$ naive entropy, $19\times20+20$}\\
\cmidrule(lr){3-4}\cmidrule(lr){5-6}\cmidrule(lr){7-8}
Assay & Outcome & Average & Final & Average & Final & Average & Final\\
\midrule
IFN-$\gamma$ & Recall & \begin{tabular}[t]{@{}r@{}}$\boldsymbol{+0.67}$\\[-1pt]$\boldsymbol{[+0.38, +0.96]}$\end{tabular} & \begin{tabular}[t]{@{}r@{}}$\boldsymbol{+0.75}$\\[-1pt]$\boldsymbol{[+0.15, +1.35]}$\end{tabular} & \begin{tabular}[t]{@{}r@{}}$\boldsymbol{+0.65}$\\[-1pt]$\boldsymbol{[+0.34, +0.95]}$\end{tabular} & \begin{tabular}[t]{@{}r@{}}$\boldsymbol{+0.90}$\\[-1pt]$\boldsymbol{[+0.33, +1.46]}$\end{tabular} & \begin{tabular}[t]{@{}r@{}}$\boldsymbol{+1.58}$\\[-1pt]$\boldsymbol{[+1.24, +1.93]}$\end{tabular} & \begin{tabular}[t]{@{}r@{}}$\boldsymbol{+2.56}$\\[-1pt]$\boldsymbol{[+1.85, +3.28]}$\end{tabular}\\
 & Coverage & \begin{tabular}[t]{@{}r@{}}$\boldsymbol{+2.58}$\\[-1pt]$\boldsymbol{[+1.13, +4.03]}$\end{tabular} & \begin{tabular}[t]{@{}r@{}}$+0.92$\\[-1pt]$[-1.42, +3.25]$\end{tabular} & \begin{tabular}[t]{@{}r@{}}$\boldsymbol{+2.14}$\\[-1pt]$\boldsymbol{[+0.44, +3.84]}$\end{tabular} & \begin{tabular}[t]{@{}r@{}}$+1.83$\\[-1pt]$[-0.76, +4.43]$\end{tabular} & \begin{tabular}[t]{@{}r@{}}$\boldsymbol{+7.14}$\\[-1pt]$\boldsymbol{[+5.43, +8.86]}$\end{tabular} & \begin{tabular}[t]{@{}r@{}}$\boldsymbol{+8.67}$\\[-1pt]$\boldsymbol{[+5.81, +11.52]}$\end{tabular}\\
\addlinespace[2pt]
IL-2 & Recall & \begin{tabular}[t]{@{}r@{}}$\boldsymbol{+0.46}$\\[-1pt]$\boldsymbol{[+0.13, +0.79]}$\end{tabular} & \begin{tabular}[t]{@{}r@{}}$\boldsymbol{+0.86}$\\[-1pt]$\boldsymbol{[+0.20, +1.52]}$\end{tabular} & \begin{tabular}[t]{@{}r@{}}$\boldsymbol{+0.82}$\\[-1pt]$\boldsymbol{[+0.53, +1.11]}$\end{tabular} & \begin{tabular}[t]{@{}r@{}}$\boldsymbol{+1.11}$\\[-1pt]$\boldsymbol{[+0.51, +1.70]}$\end{tabular} & \begin{tabular}[t]{@{}r@{}}$\boldsymbol{+2.68}$\\[-1pt]$\boldsymbol{[+2.24, +3.11]}$\end{tabular} & \begin{tabular}[t]{@{}r@{}}$\boldsymbol{+4.08}$\\[-1pt]$\boldsymbol{[+3.25, +4.90]}$\end{tabular}\\
 & Coverage & \begin{tabular}[t]{@{}r@{}}$\boldsymbol{+3.30}$\\[-1pt]$\boldsymbol{[+1.60, +5.00]}$\end{tabular} & \begin{tabular}[t]{@{}r@{}}$\boldsymbol{+1.75}$\\[-1pt]$\boldsymbol{[+0.02, +3.48]}$\end{tabular} & \begin{tabular}[t]{@{}r@{}}$\boldsymbol{+4.79}$\\[-1pt]$\boldsymbol{[+3.28, +6.30]}$\end{tabular} & \begin{tabular}[t]{@{}r@{}}$\boldsymbol{+3.08}$\\[-1pt]$\boldsymbol{[+1.33, +4.83]}$\end{tabular} & \begin{tabular}[t]{@{}r@{}}$\boldsymbol{+15.49}$\\[-1pt]$\boldsymbol{[+12.96, +18.01]}$\end{tabular} & \begin{tabular}[t]{@{}r@{}}$\boldsymbol{+13.08}$\\[-1pt]$\boldsymbol{[+9.74, +16.42]}$\end{tabular}\\
\addlinespace[2pt]
Tau & Recall & \begin{tabular}[t]{@{}r@{}}$\boldsymbol{+0.30}$\\[-1pt]$\boldsymbol{[+0.09, +0.52]}$\end{tabular} & \begin{tabular}[t]{@{}r@{}}$+0.28$\\[-1pt]$[-0.14, +0.71]$\end{tabular} & \begin{tabular}[t]{@{}r@{}}$\boldsymbol{+0.30}$\\[-1pt]$\boldsymbol{[+0.09, +0.52]}$\end{tabular} & \begin{tabular}[t]{@{}r@{}}$+0.24$\\[-1pt]$[-0.11, +0.59]$\end{tabular} & \begin{tabular}[t]{@{}r@{}}$\boldsymbol{+0.48}$\\[-1pt]$\boldsymbol{[+0.22, +0.74]}$\end{tabular} & \begin{tabular}[t]{@{}r@{}}$\boldsymbol{+0.55}$\\[-1pt]$\boldsymbol{[+0.16, +0.93]}$\end{tabular}\\
 & Coverage & \begin{tabular}[t]{@{}r@{}}$-0.62$\\[-1pt]$[-2.13, +0.88]$\end{tabular} & \begin{tabular}[t]{@{}r@{}}$-1.33$\\[-1pt]$[-4.13, +1.46]$\end{tabular} & \begin{tabular}[t]{@{}r@{}}$-1.07$\\[-1pt]$[-2.47, +0.33]$\end{tabular} & \begin{tabular}[t]{@{}r@{}}$-1.75$\\[-1pt]$[-4.10, +0.60]$\end{tabular} & \begin{tabular}[t]{@{}r@{}}$\boldsymbol{+2.14}$\\[-1pt]$\boldsymbol{[+0.72, +3.55]}$\end{tabular} & \begin{tabular}[t]{@{}r@{}}$+1.75$\\[-1pt]$[-0.58, +4.08]$\end{tabular}\\
\addlinespace[2pt]
NK killing & Recall & \begin{tabular}[t]{@{}r@{}}$+0.01$\\[-1pt]$[-0.20, +0.22]$\end{tabular} & \begin{tabular}[t]{@{}r@{}}$+0.04$\\[-1pt]$[-0.37, +0.44]$\end{tabular} & \begin{tabular}[t]{@{}r@{}}$+0.08$\\[-1pt]$[-0.12, +0.28]$\end{tabular} & \begin{tabular}[t]{@{}r@{}}$+0.17$\\[-1pt]$[-0.25, +0.59]$\end{tabular} & \begin{tabular}[t]{@{}r@{}}$\boldsymbol{+0.29}$\\[-1pt]$\boldsymbol{[+0.05, +0.53]}$\end{tabular} & \begin{tabular}[t]{@{}r@{}}$+0.31$\\[-1pt]$[-0.10, +0.72]$\end{tabular}\\
 & Coverage & \begin{tabular}[t]{@{}r@{}}$-0.15$\\[-1pt]$[-1.68, +1.39]$\end{tabular} & \begin{tabular}[t]{@{}r@{}}$-0.17$\\[-1pt]$[-2.72, +2.38]$\end{tabular} & \begin{tabular}[t]{@{}r@{}}$+0.56$\\[-1pt]$[-0.77, +1.89]$\end{tabular} & \begin{tabular}[t]{@{}r@{}}$+1.17$\\[-1pt]$[-1.30, +3.63]$\end{tabular} & \begin{tabular}[t]{@{}r@{}}$\boldsymbol{+2.31}$\\[-1pt]$\boldsymbol{[+0.88, +3.75]}$\end{tabular} & \begin{tabular}[t]{@{}r@{}}$+1.17$\\[-1pt]$[-1.19, +3.53]$\end{tabular}\\
\addlinespace[2pt]
SARS-CoV-2 & Recall & \begin{tabular}[t]{@{}r@{}}$\boldsymbol{-0.26}$\\[-1pt]$\boldsymbol{[-0.46, -0.07]}$\end{tabular} & \begin{tabular}[t]{@{}r@{}}$\boldsymbol{-0.54}$\\[-1pt]$\boldsymbol{[-0.95, -0.14]}$\end{tabular} & \begin{tabular}[t]{@{}r@{}}$\boldsymbol{-0.24}$\\[-1pt]$\boldsymbol{[-0.45, -0.02]}$\end{tabular} & \begin{tabular}[t]{@{}r@{}}$-0.36$\\[-1pt]$[-0.76, +0.04]$\end{tabular} & \begin{tabular}[t]{@{}r@{}}$\boldsymbol{-0.25}$\\[-1pt]$\boldsymbol{[-0.44, -0.06]}$\end{tabular} & \begin{tabular}[t]{@{}r@{}}$\boldsymbol{-0.40}$\\[-1pt]$\boldsymbol{[-0.78, -0.03]}$\end{tabular}\\
 & Coverage & \begin{tabular}[t]{@{}r@{}}$\boldsymbol{-2.07}$\\[-1pt]$\boldsymbol{[-3.52, -0.61]}$\end{tabular} & \begin{tabular}[t]{@{}r@{}}$\boldsymbol{-3.75}$\\[-1pt]$\boldsymbol{[-6.44, -1.06]}$\end{tabular} & \begin{tabular}[t]{@{}r@{}}$\boldsymbol{-2.10}$\\[-1pt]$\boldsymbol{[-3.67, -0.53]}$\end{tabular} & \begin{tabular}[t]{@{}r@{}}$\boldsymbol{-2.83}$\\[-1pt]$\boldsymbol{[-5.46, -0.20]}$\end{tabular} & \begin{tabular}[t]{@{}r@{}}$-0.99$\\[-1pt]$[-2.36, +0.37]$\end{tabular} & \begin{tabular}[t]{@{}r@{}}$-0.08$\\[-1pt]$[-2.53, +2.36]$\end{tabular}\\
\bottomrule
\end{tabular}

\end{table}

\subsection{Fixed-refit and released-rule controls}
\label{app:gene-control}
\label{app:gene-context}
\cref{tab:gene-control} isolates the marginal convention on GeneDisco by giving naive KL all 20 refits plus 400 extra current-model samples ($800$ vs.\ $400$ samples/score; 20 seed blocks, reusing the equal-sample mixture trajectories on half the blocks).
Over 20 blocks, mixture KL still leads in mean recall under both constructions (and final random-gene recall), while coverage contrasts remain unresolved.

In a separate ten-block single-stream loop (advancing one RNG stream per arm rather than re-seeding per round) with high-response/diversity refits, \cref{tab:gene-context} compares mixture KL against random acquisition, the 800-sample naive-KL control, and the released DiscoBAX scoring rule (which chains refits, draws independent per-gene masks, uses the last refit as its reference marginal, and applies the component-mean entropy proxy, making this a full-recipe comparison).
Mixture KL beats random on all four summaries and beats released DiscoBAX on mean recall, with the remaining contrasts unresolved.

\begin{table}[htbp]
\centering
\scriptsize
\setlength{\tabcolsep}{3.5pt}
\caption{\textbf{Against an 800-sample naive-KL control ($20\times20$ refits plus 400 current samples), mixture KL ($20\times20$) leads in 20-block mean recall, while coverage is unresolved.}
Paired percentage-point differences (positive favors mixture; unadjusted 95\% $t$ CIs over 20 five-assay seed blocks).
Bold marks intervals excluding zero.}
\label{tab:gene-control}
\begin{tabular}{lrrrr}
\toprule
 & \multicolumn{2}{c}{Hit recall} & \multicolumn{2}{c}{Cluster coverage}\\
\cmidrule(lr){2-3}\cmidrule(lr){4-5}
Refit construction & Average & Final & Average & Final\\
\midrule
High response + diversity & $\boldsymbol{+0.17\,[+0.03, +0.32]}$ & $+0.33\,[-0.03, +0.70]$ & $+0.24\,[-0.63, +1.11]$ & $+0.40\,[-1.95, +2.75]$\\
100 random genes & $\boldsymbol{+0.29\,[+0.07, +0.51]}$ & $\boldsymbol{+0.50\,[+0.11, +0.88]}$ & $+0.85\,[-0.23, +1.94]$ & $+0.60\,[-0.72, +1.92]$\\
\bottomrule
\end{tabular}

\end{table}

\begin{table}[htbp]
\centering
\scriptsize
\setlength{\tabcolsep}{3.5pt}
\caption{\textbf{Mixture KL beats random acquisition on all outcomes and released DiscoBAX on mean recall over ten five-assay seed blocks.}
Single-stream high-response/diversity loop (levels in \%, $\uparrow$; paired mixture-minus-comparator differences in percentage points with unadjusted 95\% $t$ CIs over ten blocks).
Bold marks best column levels and intervals excluding zero.}
\label{tab:gene-context}
\begin{tabular}{lrrrr}
\toprule
 & \multicolumn{2}{c}{Hit recall (\%)} & \multicolumn{2}{c}{Cluster coverage (\%)}\\
\cmidrule(lr){2-3}\cmidrule(lr){4-5}
Policy & Average & Final & Average & Final\\
\midrule
Random acquisition & 2.75 & 4.99 & 18.61 & 30.00\\
Released DiscoBAX rule & 4.13 & 7.42 & 26.37 & 41.30\\
Naive KL, $20\times20+400$ & 4.89 & \textbf{8.77} & \textbf{30.14} & \textbf{46.60}\\
Mixture KL, $20\times20$ & \textbf{5.02} & 8.62 & 29.64 & 45.10\\
\bottomrule
\end{tabular}

\medskip

\begin{tabular}{llrr}
\toprule
Mixture KL minus & Outcome & Average & Final\\
\midrule
Random acquisition & Hit recall & $\boldsymbol{+2.27\,[+1.71, +2.82]}$ & $\boldsymbol{+3.63\,[+2.65, +4.61]}$\\
 & Cluster coverage & $\boldsymbol{+11.03\,[+8.08, +13.98]}$ & $\boldsymbol{+15.10\,[+10.87, +19.33]}$\\
\addlinespace[2pt]
Released DiscoBAX rule & Hit recall & $\boldsymbol{+0.89\,[+0.04, +1.73]}$ & $+1.20\,[-0.12, +2.51]$\\
 & Cluster coverage & $+3.27\,[-0.88, +7.43]$ & $+3.80\,[-1.39, +8.99]$\\
\addlinespace[2pt]
Naive KL, $20\times20+400$ & Hit recall & $+0.13\,[-0.34, +0.60]$ & $-0.15\,[-0.60, +0.30]$\\
 & Cluster coverage & $-0.49\,[-2.98, +2.00]$ & $-1.50\,[-3.84, +0.84]$\\
\bottomrule
\end{tabular}

\end{table}

\FloatBarrier
\section{Bayesian experimental-design details}
\label{app:boed}

\subsection{Models, Laplace posterior, and one-step diagnostic}
Source location places two sources $\theta_k\sim\mathcal N(0,I_2)$ over a $15\times 15$ design grid in $[-3,3]^2$ (225 designs) with observation mean $\log[0.1+\sum_{k=1}^2(10^{-4}+\|\theta_k-\xi\|^2)^{-1}]$ and Gaussian noise SD $0.5$.
Pharmacokinetics (PK) draws independent coordinates $(\log k_a,\log k_e,\log V)\sim\mathcal N((0,\log 0.1,\log 20),\,0.05 I_3)$ over 100 log-spaced times $t\in[0.05,24]$ with concentration
\begin{equation}
 f(t)=\frac{400k_a}{V(k_a-k_e)}(e^{-k_et}-e^{-k_at}),
 \qquad Y\mid\theta,t\sim\mathcal N(f(t),\,0.01f(t)^2+0.1).
\end{equation}
SIR has population $500$, two initially infected individuals, $\log\beta\sim\mathcal N(\log 0.5,0.5^2)$, $\log\gamma\sim\mathcal N(\log 0.1,0.5^2)$, and observations $\log(I(t)+1)+\mathcal N(0,0.2^2)$ at 100 times $t\in[1,100]$, integrating log-susceptible and log-infected fractions per draw with an adaptive Runge--Kutta solver.

\textbf{Laplace posterior.}\label{app:laplace}
Each Laplace fit selects the lowest negative log-posterior across 16 Adam runs (learning rate $0.05$; 300 steps on location/PK, 100 on SIR; anchored ensembles use the same step counts) initialized from the prior mean plus 15 prior draws, avoiding symmetry saddle points at the location prior mean.
Precision eigenvalues at the MAP are floored at the isotropic prior precision so no direction exceeds prior width.

\textbf{Estimator gap and one-step diagnostic.}
For outer bank $A=\{\theta_n\}_{n=1}^N$ with $q_n(y)=\pof{y\given\theta_n,\xi}$ and $\qbar_A=N^{-1}\sum_n q_n$, a shared inner marginal $m_B$ satisfies
\begin{equation}
 \E{y_{1:N}\mid A,B}{\widehat U_\nv-\widehat U_\mi}
 =\frac1N\sum_n\int q_n(y)\log\frac{\qbar_A(y)}{m_B(y)}\,dy
 =\Kale{\qbar_A}{m_B},
\end{equation}
and per-observation i.i.d.\ banks $B_n$ give $\E{B}{\Kale{\qbar_A}{m_B}}$ conditional on $A$ (realized differences can still be negative).
Independent-bank PCE replaces one inner draw by $q_n$, whereas outer-contrast PCE shares the summand marginal law of $\widehat U_\mi$ with different cross-summand dependence (and leave-one-out reuse excludes $q_n$; \citealp[Eq.~13]{poole2019}).
Against an $N_{\mathrm{ref}}=8{,}000$ outer-reuse numerical reference (cross-checked against independent-inner $N=M=1{,}000$, correlating $0.991/0.964/0.980$ within $\leq 0.090$ nats on location/PK/SIR), one-step comparisons at $N=200$ outer draws over 20 repetitions show naive rank correlation dropping sharply at small inner banks $M\in\{5,20\}$ (e.g.\ $0.234$\ci{0.125} vs.\ $0.947$\ci{0.007} for mixture on SIR at $M=20$, regret $0.227$ vs.\ $0.008$) and recovering by $M=100$ ($0.920$), while PCE stays close to mixture throughout.

\subsection{Total posterior-draw budgets}
\label{app:boed-draw-budget}
\begin{figure}[htbp]
\centering
\includegraphics[width=\linewidth]{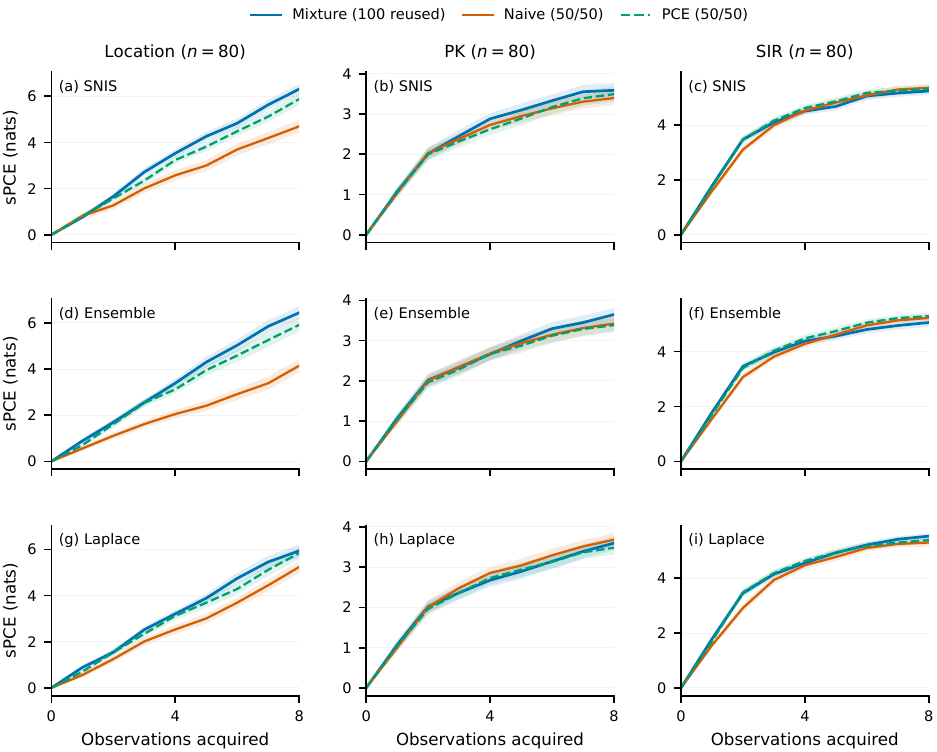}
\caption{\textbf{All posterior approximations at $B=100$ draws, 50/50 allocation.}
Mean sPCE (nats, $\uparrow$, $\pm1$ SE over 80 trajectories; 100,000-draw bank) for \textbf{(a--c)} \emph{SNIS}, \textbf{(d--f)} \emph{anchored ensembles} (also in \cref{fig:boed}), and \textbf{(g--i)} \emph{Laplace}: mixture reuses 100 draws; naive and PCE split $50+50$ (PCE denominator 51; 80/20 contrasts appear in \cref{tab:boed-draw100}).}
\label{fig:boed-draw100-all}
\end{figure}

At total draw budget $B\in\{100,200\}$ per round across 80 paired trajectories per model (reusing the 20 location/PK and ten SIR equal-denominator environments and extending to 80 under the identical prior/noise draw rule), mixture reuses all $N=B$ outer draws ($B$-component denominator), whereas independent-bank naive and PCE split $B$ 50/50 ($N=B/2$, denominators $B/2$ and $B/2+1$) or 80/20 ($N=0.8B$, denominators $0.2B$ and $0.2B+1$; \crefrange{tab:boed-draw100}{tab:boed-draw200}, \cref{fig:boed-draw100-all}).
SNIS resamples both banks from one shared 5,000-proposal weighted posterior per round ($B$ counts returned draws including repeats, not ESS), anchored ensembles fit $B$ members in total, and Laplace draws both banks from one fitted Gaussian.
Matching $B$ equalizes posterior draws rather than wall time or FLOPs: mixture evaluates $B^2$ cheap closed-form Gaussian likelihoods per candidate versus $N(B-N)$ or $N(B-N+1)$, while SNIS proposals (5,000) and Laplace MAP/Hessian fits are fixed per round and ensemble training scales linearly with $B$.

\textbf{Allocation sensitivity and evaluation-bank ceiling.}
Across all 36 within-method 80/20-minus-50/50 mean-sPCE contrasts, only two resolve, both favoring 50/50 naive on SIR: $0.177$\ci{0.119} nats for ensembles at $B=100$, and $0.108$\ci{0.096} nats for SNIS at $B=200$ (at step 8 for $B=100$, PK/ensemble PCE favors 80/20 by $0.299$\ci{0.253}).
Sequential PCE uses one fixed 100,000-draw contrastive bank across all policies, capping realized values at $\log(100001)\approx 11.513$ nats and omitting evaluation-bank variance from CIs; across both budgets, ten prefixes on two location trajectories approach this ceiling, qualifying close location comparisons near the cap.

\begin{table}[htbp]
\centering
\small
\setlength{\tabcolsep}{3.5pt}
\caption{\textbf{At $B=100$ posterior draws, mixture beats 50/50 naive on source location across all three posteriors and on Laplace SIR, while 38/48 PK and SIR contrasts include zero (one SIR endpoint favors 80/20 PCE).}
Paired sPCE differences (mixture minus comparator, nats, $\uparrow$; 0--8 Average and Final @ 8; unadjusted 95\% $t$ CIs over 80 trajectories conditioned on the 100,000-draw evaluation bank).
Bold marks intervals excluding zero.}
\label{tab:boed-draw100}
\begin{tabular}{llrr}
\toprule
Posterior & Comparison & Average, 0--8 & Final @ 8\\
\midrule
\multicolumn{4}{l}{\textit{Location ($n=80$)}}\\
SNIS & Mix $-$ Naive 50/50 & \textbf{+0.830 [+0.465, +1.195]} & \textbf{+1.614 [+1.018, +2.209]}\\
 & Mix $-$ PCE 50/50 & \textbf{+0.279 [+0.039, +0.519]} & +0.432 [$-$0.084, +0.947]\\
 & Mix $-$ Naive 80/20 & \textbf{+0.880 [+0.523, +1.237]} & \textbf{+1.523 [+0.900, +2.146]}\\
 & Mix $-$ PCE 80/20 & +0.082 [$-$0.168, +0.333] & +0.329 [$-$0.215, +0.873]\\
Ensemble & Mix $-$ Naive 50/50 & \textbf{+1.350 [+1.004, +1.697]} & \textbf{+2.294 [+1.681, +2.908]}\\
 & Mix $-$ PCE 50/50 & +0.274 [$-$0.114, +0.662] & +0.524 [$-$0.127, +1.174]\\
 & Mix $-$ Naive 80/20 & \textbf{+1.007 [+0.653, +1.361]} & \textbf{+1.985 [+1.418, +2.551]}\\
 & Mix $-$ PCE 80/20 & \textbf{+0.329 [+0.058, +0.601]} & \textbf{+0.781 [+0.243, +1.320]}\\
Laplace & Mix $-$ Naive 50/50 & \textbf{+0.638 [+0.307, +0.968]} & \textbf{+0.700 [+0.025, +1.375]}\\
 & Mix $-$ PCE 50/50 & +0.188 [$-$0.080, +0.456] & +0.099 [$-$0.451, +0.648]\\
 & Mix $-$ Naive 80/20 & \textbf{+0.506 [+0.149, +0.862]} & +0.637 [$-$0.034, +1.309]\\
 & Mix $-$ PCE 80/20 & \textbf{+0.264 [+0.017, +0.511]} & +0.277 [$-$0.170, +0.724]\\
\addlinespace
\multicolumn{4}{l}{\textit{PK ($n=80$)}}\\
SNIS & Mix $-$ Naive 50/50 & +0.116 [$-$0.030, +0.262] & +0.191 [$-$0.117, +0.499]\\
 & Mix $-$ PCE 50/50 & \textbf{+0.126 [+0.011, +0.240]} & +0.093 [$-$0.174, +0.361]\\
 & Mix $-$ Naive 80/20 & +0.085 [$-$0.025, +0.194] & $-$0.040 [$-$0.295, +0.216]\\
 & Mix $-$ PCE 80/20 & +0.101 [$-$0.013, +0.215] & +0.045 [$-$0.185, +0.275]\\
Ensemble & Mix $-$ Naive 50/50 & +0.063 [$-$0.042, +0.168] & \textbf{+0.225 [+0.043, +0.407]}\\
 & Mix $-$ PCE 50/50 & +0.089 [$-$0.027, +0.205] & \textbf{+0.264 [+0.062, +0.466]}\\
 & Mix $-$ Naive 80/20 & +0.067 [$-$0.040, +0.173] & +0.155 [$-$0.069, +0.379]\\
 & Mix $-$ PCE 80/20 & +0.018 [$-$0.064, +0.101] & $-$0.035 [$-$0.224, +0.154]\\
Laplace & Mix $-$ Naive 50/50 & $-$0.086 [$-$0.195, +0.022] & $-$0.087 [$-$0.308, +0.134]\\
 & Mix $-$ PCE 50/50 & +0.010 [$-$0.105, +0.124] & +0.114 [$-$0.106, +0.335]\\
 & Mix $-$ Naive 80/20 & $-$0.032 [$-$0.153, +0.089] & +0.060 [$-$0.196, +0.315]\\
 & Mix $-$ PCE 80/20 & $-$0.021 [$-$0.134, +0.091] & +0.081 [$-$0.154, +0.316]\\
\addlinespace
\multicolumn{4}{l}{\textit{SIR ($n=80$)}}\\
SNIS & Mix $-$ Naive 50/50 & +0.036 [$-$0.080, +0.153] & $-$0.116 [$-$0.330, +0.097]\\
 & Mix $-$ PCE 50/50 & $-$0.069 [$-$0.180, +0.043] & $-$0.083 [$-$0.328, +0.161]\\
 & Mix $-$ Naive 80/20 & \textbf{+0.139 [+0.009, +0.269]} & +0.051 [$-$0.187, +0.289]\\
 & Mix $-$ PCE 80/20 & $-$0.049 [$-$0.128, +0.029] & \textbf{$\boldsymbol{-}$0.203 [$\boldsymbol{-}$0.403, $\boldsymbol{-}$0.004]}\\
Ensemble & Mix $-$ Naive 50/50 & +0.051 [$-$0.083, +0.185] & $-$0.171 [$-$0.431, +0.089]\\
 & Mix $-$ PCE 50/50 & $-$0.104 [$-$0.212, +0.004] & $-$0.233 [$-$0.490, +0.024]\\
 & Mix $-$ Naive 80/20 & \textbf{+0.228 [+0.082, +0.373]} & +0.034 [$-$0.250, +0.317]\\
 & Mix $-$ PCE 80/20 & $-$0.061 [$-$0.161, +0.039] & $-$0.184 [$-$0.440, +0.071]\\
Laplace & Mix $-$ Naive 50/50 & \textbf{+0.203 [+0.082, +0.323]} & +0.232 [$-$0.007, +0.471]\\
 & Mix $-$ PCE 50/50 & +0.021 [$-$0.069, +0.110] & +0.143 [$-$0.057, +0.343]\\
 & Mix $-$ Naive 80/20 & \textbf{+0.317 [+0.181, +0.453]} & +0.129 [$-$0.017, +0.276]\\
 & Mix $-$ PCE 80/20 & \textbf{+0.076 [+0.000, +0.152]} & \textbf{+0.199 [+0.002, +0.396]}\\
\bottomrule
\end{tabular}

\end{table}

\begin{table}[htbp]
\centering
\small
\setlength{\tabcolsep}{3.5pt}
\caption{\textbf{At $B=200$ posterior draws, 13 contrasts favor mixture (including all three 50/50 location naive rows), four PK/Laplace rows favor 80/20 naive or PCE, and 55/72 include zero.}
Conventions follow \cref{tab:boed-draw100} ($50/50$: 100 outer + 100 extra draws; $80/20$: 160 + 40; PCE denominators 101 and 41 vs.\ 200 reused).}
\label{tab:boed-draw200}
\begin{tabular}{llrr}
\toprule
Posterior & Comparison & Average, 0--8 & Final @ 8\\
\midrule
\multicolumn{4}{l}{\textit{Location ($n=80$)}}\\
SNIS & Mix $-$ Naive 50/50 & \textbf{+0.481 [+0.141, +0.822]} & \textbf{+0.655 [+0.100, +1.209]}\\
 & Mix $-$ PCE 50/50 & +0.036 [$-$0.238, +0.309] & $-$0.148 [$-$0.615, +0.320]\\
 & Mix $-$ Naive 80/20 & \textbf{+0.516 [+0.246, +0.786]} & \textbf{+0.740 [+0.215, +1.266]}\\
 & Mix $-$ PCE 80/20 & $-$0.012 [$-$0.280, +0.256] & $-$0.212 [$-$0.693, +0.270]\\
Ensemble & Mix $-$ Naive 50/50 & \textbf{+0.544 [+0.250, +0.838]} & \textbf{+0.565 [+0.067, +1.062]}\\
 & Mix $-$ PCE 50/50 & +0.036 [$-$0.230, +0.302] & $-$0.122 [$-$0.694, +0.449]\\
 & Mix $-$ Naive 80/20 & \textbf{+0.402 [+0.044, +0.760]} & +0.590 [$-$0.008, +1.188]\\
 & Mix $-$ PCE 80/20 & +0.011 [$-$0.267, +0.289] & $-$0.119 [$-$0.599, +0.360]\\
Laplace & Mix $-$ Naive 50/50 & \textbf{+0.361 [+0.122, +0.600]} & +0.390 [$-$0.114, +0.895]\\
 & Mix $-$ PCE 50/50 & $-$0.129 [$-$0.445, +0.187] & $-$0.388 [$-$1.007, +0.232]\\
 & Mix $-$ Naive 80/20 & +0.213 [$-$0.079, +0.505] & +0.072 [$-$0.466, +0.611]\\
 & Mix $-$ PCE 80/20 & $-$0.012 [$-$0.275, +0.251] & $-$0.198 [$-$0.709, +0.313]\\
\addlinespace
\multicolumn{4}{l}{\textit{PK ($n=80$)}}\\
SNIS & Mix $-$ Naive 50/50 & +0.084 [$-$0.022, +0.190] & +0.147 [$-$0.055, +0.349]\\
 & Mix $-$ PCE 50/50 & +0.013 [$-$0.092, +0.118] & +0.121 [$-$0.089, +0.331]\\
 & Mix $-$ Naive 80/20 & +0.086 [$-$0.015, +0.186] & +0.160 [$-$0.091, +0.410]\\
 & Mix $-$ PCE 80/20 & +0.088 [$-$0.005, +0.182] & \textbf{+0.226 [+0.028, +0.425]}\\
Ensemble & Mix $-$ Naive 50/50 & +0.007 [$-$0.089, +0.104] & $-$0.121 [$-$0.320, +0.078]\\
 & Mix $-$ PCE 50/50 & $-$0.006 [$-$0.106, +0.095] & $-$0.149 [$-$0.369, +0.070]\\
 & Mix $-$ Naive 80/20 & +0.017 [$-$0.079, +0.113] & +0.052 [$-$0.167, +0.272]\\
 & Mix $-$ PCE 80/20 & +0.019 [$-$0.066, +0.104] & $-$0.068 [$-$0.265, +0.129]\\
Laplace & Mix $-$ Naive 50/50 & $-$0.085 [$-$0.212, +0.041] & $-$0.250 [$-$0.551, +0.050]\\
 & Mix $-$ PCE 50/50 & $-$0.084 [$-$0.212, +0.043] & $-$0.248 [$-$0.548, +0.052]\\
 & Mix $-$ Naive 80/20 & \textbf{$\boldsymbol{-}$0.168 [$\boldsymbol{-}$0.306, $\boldsymbol{-}$0.031]} & \textbf{$\boldsymbol{-}$0.337 [$\boldsymbol{-}$0.629, $\boldsymbol{-}$0.045]}\\
 & Mix $-$ PCE 80/20 & \textbf{$\boldsymbol{-}$0.130 [$\boldsymbol{-}$0.258, $\boldsymbol{-}$0.002]} & \textbf{$\boldsymbol{-}$0.293 [$\boldsymbol{-}$0.572, $\boldsymbol{-}$0.014]}\\
\addlinespace
\multicolumn{4}{l}{\textit{SIR ($n=80$)}}\\
SNIS & Mix $-$ Naive 50/50 & +0.073 [$-$0.002, +0.148] & \textbf{+0.197 [+0.015, +0.380]}\\
 & Mix $-$ PCE 50/50 & +0.059 [$-$0.019, +0.138] & +0.202 [$-$0.007, +0.410]\\
 & Mix $-$ Naive 80/20 & \textbf{+0.181 [+0.074, +0.288]} & \textbf{+0.202 [+0.020, +0.383]}\\
 & Mix $-$ PCE 80/20 & $-$0.015 [$-$0.100, +0.070] & +0.028 [$-$0.132, +0.189]\\
Ensemble & Mix $-$ Naive 50/50 & +0.077 [$-$0.035, +0.189] & +0.002 [$-$0.210, +0.214]\\
 & Mix $-$ PCE 50/50 & +0.023 [$-$0.073, +0.118] & $-$0.041 [$-$0.220, +0.138]\\
 & Mix $-$ Naive 80/20 & \textbf{+0.197 [+0.070, +0.324]} & +0.032 [$-$0.173, +0.236]\\
 & Mix $-$ PCE 80/20 & +0.030 [$-$0.083, +0.143] & +0.107 [$-$0.141, +0.355]\\
Laplace & Mix $-$ Naive 50/50 & +0.049 [$-$0.025, +0.124] & +0.072 [$-$0.084, +0.229]\\
 & Mix $-$ PCE 50/50 & +0.020 [$-$0.051, +0.092] & +0.108 [$-$0.064, +0.279]\\
 & Mix $-$ Naive 80/20 & +0.071 [$-$0.029, +0.171] & $-$0.037 [$-$0.207, +0.134]\\
 & Mix $-$ PCE 80/20 & +0.031 [$-$0.054, +0.116] & +0.144 [$-$0.066, +0.354]\\
\bottomrule
\end{tabular}

\end{table}

\FloatBarrier

\subsection{Equal-denominator controls and solver validation}
\label{app:boed-denominator}
To separate denominator size from bank reuse, \cref{tab:boed} fixes $N=100$ outer draws for every adaptive policy (20 location/PK and ten SIR trajectories; here SNIS forms an independent 5,000-proposal pool per bank) and compares mixture reuse (100 components) against 100-component (Naive100, PCE100) and 20-component (Naive20, PCE20) independent marginals, pairing outer-draw and observation-noise RNG streams across 20- and 100-component naive arms.
At matched 100-component denominators, 34 of 36 mixture contrasts are unresolved, including all 18 averages (step-8 exceptions: $+1.154$\ci{1.132} nats for location/SNIS vs.\ Naive100 and $-0.354$\ci{0.336} for PK/Laplace vs.\ PCE100; step-8 mean sNMC--sPCE gaps stay below $0.004$ nats on SIR and reach $0.618$--$0.846$ on location).
Against 20-component naive marginals, mixture resolves mean gains on location/ensemble ($0.649$\ci{0.641}), SIR/SNIS ($0.611$\ci{0.414}), and SIR/ensemble ($0.825$\ci{0.431}), while against PCE20 only SIR/Laplace resolves ($0.242$\ci{0.149} mean; $0.692$\ci{0.670} final).
Raising naive's marginal from 20 to 100 components recovers nearly the full gap ($0.592$, $0.538$, and $0.846$ nats), whereas within PCE the $20\to 100$ increase resolves only on SIR/Laplace ($0.258$\ci{0.177}).

\textbf{SIR numerical validation.}
All 170 adaptive SIR trajectories produce finite score vectors at every decision, and tightening ODE solver tolerances 100-fold preserves 879 of 880 design choices across the 110 baseline trajectories (one near-tied fourth-step Laplace naive pick flips, shifting mean paired effects by $<0.001$ nats on Laplace and $<10^{-9}$ on SNIS and ensembles).

\begin{table}[htbp]
\centering
\scriptsize
\setlength{\tabcolsep}{3pt}
\caption{\textbf{At matched 100-component denominators 34/36 mixture contrasts include zero (including all 18 averages), whereas against 20-component naive marginals mixture resolves mean sPCE gains on location/ensemble and SIR/SNIS and ensemble.}
Paired adaptive sPCE contrasts in nats ($N=100$ outer draws throughout; numbers denote denominator component counts; positive favors first policy; unadjusted 95\% $t$ CIs over 20 location/PK or ten SIR trajectories conditioned on the 100,000-draw bank).
Within each posterior block, the rule separates 100-component (Naive100, PCE100) from 20-component (Naive20, PCE20) controls.
Bold marks intervals excluding zero.}
\label{tab:boed}
\begin{tabular}{llrr}
\toprule
Posterior & Contrast & Average, 0--8 & Final, 8\\
\midrule
\multicolumn{4}{l}{\textit{Location ($n=20$)}}\\
SNIS & Mixture 100 $-$ Naive 100 & +0.506 [$-$0.128, +1.141] & \textbf{+1.154 [+0.022, +2.285]}\\
 & Mixture 100 $-$ PCE 100 & $-$0.076 [$-$0.430, +0.278] & +0.207 [$-$0.839, +1.253]\\
\cmidrule(l){2-4}
 & Mixture 100 $-$ Naive 20 & +0.084 [$-$0.834, +1.002] & +0.543 [$-$1.259, +2.345]\\
 & Mixture 100 $-$ PCE 20 & $-$0.533 [$-$1.112, +0.046] & $-$0.253 [$-$1.323, +0.817]\\
 & Naive 100 $-$ Naive 20 & $-$0.422 [$-$1.410, +0.566] & $-$0.610 [$-$2.303, +1.082]\\
\addlinespace[4pt]
Ensemble & Mixture 100 $-$ Naive 100 & +0.057 [$-$0.537, +0.650] & $-$0.351 [$-$1.378, +0.676]\\
 & Mixture 100 $-$ PCE 100 & $-$0.124 [$-$0.442, +0.195] & $-$0.199 [$-$0.870, +0.472]\\
\cmidrule(l){2-4}
 & Mixture 100 $-$ Naive 20 & \textbf{+0.649 [+0.008, +1.289]} & +1.032 [$-$0.076, +2.140]\\
 & Mixture 100 $-$ PCE 20 & +0.149 [$-$0.689, +0.988] & +0.026 [$-$1.226, +1.277]\\
 & Naive 100 $-$ Naive 20 & \textbf{+0.592 [+0.041, +1.144]} & \textbf{+1.383 [+0.572, +2.194]}\\
\addlinespace[4pt]
Laplace & Mixture 100 $-$ Naive 100 & +0.296 [$-$0.235, +0.826] & +0.530 [$-$0.368, +1.429]\\
 & Mixture 100 $-$ PCE 100 & +0.070 [$-$0.383, +0.524] & $-$0.034 [$-$1.074, +1.007]\\
\cmidrule(l){2-4}
 & Mixture 100 $-$ Naive 20 & +0.501 [$-$0.125, +1.127] & +0.236 [$-$1.075, +1.547]\\
 & Mixture 100 $-$ PCE 20 & +0.199 [$-$0.445, +0.844] & +0.077 [$-$1.017, +1.171]\\
 & Naive 100 $-$ Naive 20 & +0.205 [$-$0.420, +0.830] & $-$0.294 [$-$1.463, +0.875]\\
\addlinespace
\multicolumn{4}{l}{\textit{Pharmacokinetic ($n=20$)}}\\
SNIS & Mixture 100 $-$ Naive 100 & +0.060 [$-$0.147, +0.268] & $-$0.032 [$-$0.454, +0.389]\\
 & Mixture 100 $-$ PCE 100 & $-$0.070 [$-$0.256, +0.117] & $-$0.253 [$-$0.624, +0.118]\\
\cmidrule(l){2-4}
 & Mixture 100 $-$ Naive 20 & $-$0.002 [$-$0.216, +0.213] & $-$0.185 [$-$0.696, +0.327]\\
 & Mixture 100 $-$ PCE 20 & +0.010 [$-$0.216, +0.236] & $-$0.068 [$-$0.456, +0.320]\\
 & Naive 100 $-$ Naive 20 & $-$0.062 [$-$0.237, +0.113] & $-$0.153 [$-$0.476, +0.170]\\
\addlinespace[4pt]
Ensemble & Mixture 100 $-$ Naive 100 & 0.000 [$-$0.097, +0.097] & $-$0.092 [$-$0.314, +0.129]\\
 & Mixture 100 $-$ PCE 100 & $-$0.006 [$-$0.104, +0.092] & $-$0.067 [$-$0.309, +0.175]\\
\cmidrule(l){2-4}
 & Mixture 100 $-$ Naive 20 & $-$0.041 [$-$0.145, +0.063] & $-$0.258 [$-$0.608, +0.092]\\
 & Mixture 100 $-$ PCE 20 & +0.056 [$-$0.021, +0.134] & $-$0.024 [$-$0.348, +0.299]\\
 & Naive 100 $-$ Naive 20 & $-$0.041 [$-$0.190, +0.107] & $-$0.166 [$-$0.560, +0.229]\\
\addlinespace[4pt]
Laplace & Mixture 100 $-$ Naive 100 & $-$0.026 [$-$0.126, +0.075] & $-$0.288 [$-$0.608, +0.032]\\
 & Mixture 100 $-$ PCE 100 & $-$0.045 [$-$0.143, +0.052] & \textbf{$\boldsymbol{-}$0.354 [$\boldsymbol{-}$0.690, $\boldsymbol{-}$0.018]}\\
\cmidrule(l){2-4}
 & Mixture 100 $-$ Naive 20 & $-$0.028 [$-$0.148, +0.092] & $-$0.146 [$-$0.521, +0.228]\\
 & Mixture 100 $-$ PCE 20 & $-$0.027 [$-$0.151, +0.097] & $-$0.094 [$-$0.539, +0.351]\\
 & Naive 100 $-$ Naive 20 & $-$0.002 [$-$0.108, +0.104] & +0.142 [$-$0.107, +0.390]\\
\addlinespace
\multicolumn{4}{l}{\textit{SIR ($n=10$)}}\\
SNIS & Mixture 100 $-$ Naive 100 & +0.073 [$-$0.070, +0.217] & +0.484 [$-$0.010, +0.978]\\
 & Mixture 100 $-$ PCE 100 & +0.049 [$-$0.142, +0.241] & +0.343 [$-$0.197, +0.883]\\
\cmidrule(l){2-4}
 & Mixture 100 $-$ Naive 20 & \textbf{+0.611 [+0.197, +1.025]} & \textbf{+0.576 [+0.014, +1.138]}\\
 & Mixture 100 $-$ PCE 20 & +0.083 [$-$0.162, +0.328] & +0.163 [$-$0.202, +0.528]\\
 & Naive 100 $-$ Naive 20 & \textbf{+0.538 [+0.186, +0.890]} & +0.092 [$-$0.229, +0.412]\\
\addlinespace[4pt]
Ensemble & Mixture 100 $-$ Naive 100 & $-$0.021 [$-$0.261, +0.220] & $-$0.004 [$-$0.527, +0.520]\\
 & Mixture 100 $-$ PCE 100 & 0.000 [$-$0.271, +0.272] & +0.168 [$-$0.344, +0.681]\\
\cmidrule(l){2-4}
 & Mixture 100 $-$ Naive 20 & \textbf{+0.825 [+0.395, +1.256]} & \textbf{+0.925 [+0.220, +1.631]}\\
 & Mixture 100 $-$ PCE 20 & +0.024 [$-$0.348, +0.395] & +0.041 [$-$0.783, +0.865]\\
 & Naive 100 $-$ Naive 20 & \textbf{+0.846 [+0.336, +1.356]} & \textbf{+0.929 [+0.182, +1.675]}\\
\addlinespace[4pt]
Laplace & Mixture 100 $-$ Naive 100 & $-$0.017 [$-$0.157, +0.124] & +0.006 [$-$0.297, +0.309]\\
 & Mixture 100 $-$ PCE 100 & $-$0.017 [$-$0.158, +0.124] & $-$0.013 [$-$0.315, +0.288]\\
\cmidrule(l){2-4}
 & Mixture 100 $-$ Naive 20 & +0.305 [$-$0.075, +0.685] & 0.000 [$-$0.644, +0.644]\\
 & Mixture 100 $-$ PCE 20 & \textbf{+0.242 [+0.093, +0.390]} & \textbf{+0.692 [+0.023, +1.362]}\\
 & Naive 100 $-$ Naive 20 & +0.321 [$-$0.114, +0.757] & $-$0.006 [$-$0.707, +0.696]\\
\bottomrule
\end{tabular}

\end{table}
\end{document}